\documentclass[aos]{imsart}

\usepackage{enumitem}
\usepackage{amsmath, amsthm, amsfonts,amssymb}
\usepackage{bm}
\usepackage{mathtools}
\usepackage{hyperref}
\hypersetup{colorlinks,linkcolor={blue},citecolor={blue},urlcolor={red}}  
\usepackage{fancyhdr}
\usepackage{graphicx, color}
\usepackage{epstopdf}
\usepackage{float}
\usepackage{hyperref,mathabx}
\usepackage{graphicx}
\usepackage{amsmath}
\usepackage{amsfonts}
\usepackage{amssymb}
\usepackage{amsthm}
\usepackage{bm,bbm}
\usepackage{mathrsfs}
\usepackage{dsfont}
\usepackage{booktabs}
\usepackage{tabularx}
\usepackage{subcaption}
\usepackage{epsfig,rotating,algorithm,algpseudocode}

\newcommand{\norm}[1]{\left\lVert#1\right\rVert}
\newcommand{\Second}{\textup{I}\!\textup{I}}

\theoremstyle{plain}
\newtheorem{thm}{Theorem}[section]

\newtheorem{lem}[thm]{Lemma}
\newtheorem{assu}[thm]{Assumption}

\newtheorem{defn}[thm]{Definition}

\theoremstyle{remark}
\newtheorem{rem}[thm]{Remark}

\newcommand{\sfc}{\mathsf{c}}

\newcommand{\ab}{\mathbf{a}}
\newcommand{\sks}{\mathfrak{s}}
\newcommand{\dist}{\operatorname{dist}}
\newcommand{\ub}{\mathbf{u}}

\newcommand{\hclean}{h^{\operatorname{Clean}}}
\newcommand{\near}{\mathrm{near}}
\newcommand{\OO}{\mathrm{O}}
\newcommand{\oo}{\mathrm{o}}
\newcommand{\rF}{\mathrm{F}}
\newcommand{\rg}{\mathrm{g}}
\newcommand{\rJ}{\mathrm{J}}
\newcommand{\rd}{\mathrm{d}}
\newcommand{\zb}{\mathbf{z}}
\newcommand{\calM}{\mathcal{M}}
\newcommand{\SNR}{\mathsf{SNR}}

\newcommand{\nb}{\mathbf{n}}

\newcommand{\rO}{\mathrm{O}}
\newcommand{\Tb}{\mathbf{T}}
\newcommand{\Ab}{\mathbf{A}}

\newcommand{\fb}{\mathbf{f}}
\newcommand{\yb}{\mathbf{y}}

\newcommand{\xb}{\mathbf{x}}

\newcommand{\sr}{\mathsf{r}}

\newcommand{\bB}{\mathbf{B}}

\newcommand{\sK}{\mathsf{K}}
\newcommand{\bK}{\mathbf{K}}

\newcommand{\sn}{\mathsf{n}}
\newcommand{\si}{\mathsf{i}}
\newcommand{\clean}{\operatorname{clean}}

\numberwithin{equation}{section}

\begin{document}

\begin{frontmatter}

\title{Manifold-Based Alignment and Integration of Multi-Batch High-Dimensional Noisy Data: A Diffusion Perspective}
\runtitle{MAMBA}

\begin{aug}
\author[A]{\fnms{Xiucai}~\snm{Ding}\ead[label=e1]{xcading@ucdavis.edu}} \and
\author[B]{\fnms{Chao}~\snm{Shen}\ead[label=e2]{chaoshen.duke@gmail.com}} \and
\author[C]{\fnms{Hau-Tieng}~\snm{Wu}\ead[label=e3]{hw3635@nyu.edu}\orcid{0000-0002-0253-3156}}

\address[A]{Department of Statistics and Data Science, University of California, Davis \printead[presep={ ,\ }]{e1}}
\address[B]{Amazon \printead[presep={ ,\ }]{e2}}
\address[C]{Courant Institute of Mathematical Sciences, New York University, New York, 10012, NY, USA \printead[presep={ ,\ }]{e3}}
\end{aug}

\begin{abstract} 
We study the problem of aligning and integrating multiple independently sampled, unpaired high-dimensional datasets that share a common latent manifold structure but are affected by batch-specific geometric distortions, sampling variation, and noise. We develop a unified mathematical framework that formally characterizes batch effects arising from these sources of heterogeneity. We propose a diffusion-based multibatch alignment algorithm, {termed {\em Manifold-based Alignment and Multi-batch Biological data Analysis} (MAMBA)},  that constructs affinities  across different batches,  applies batch-size weighting, and normalizes the resulting matrix into a Markov transition matrix. The spectral embedding of this cross-batch transition matrix provides a unified low-dimensional representation for integration and batch-specific embeddings for alignment. Our theoretical analysis reveals how geometric distortion affects cross-batch diffusion. Under weak geometric distortion, diffusion aggregates information across batches at the same latent location. Under more general distortions, aggregation occurs around batch-specific nearest points, which need not correspond to the same latent location. In particular, cross-batch diffusion can preserve latent correspondence even when the batch embeddings are far apart. We further establish finite-sample error bounds and quantify the robustness of the proposed method to heterogeneous, correlated high-dimensional noise.Numerical simulations show that the proposed method mitigates scale and rotation batch effects, recovers cross-batch correspondence, and improves downstream spectral clustering by borrowing structure across batches. An application to single-cell RNA sequencing data further demonstrates the competitive performance of our method.
\end{abstract}

\end{frontmatter}


\vspace{-12pt}
\section{Introduction}
Modern high-dimensional datasets are often collected in multiple batches under different experimental or measurement conditions. Such differences can introduce systematic variation that obscures the underlying structure of interest. We begin with the following commonly used definitions:
%
%
\begin{quote}
{\em \normalsize a batch is a group of samples that were processed together or under similar experimental conditions}, 
\end{quote}
and 
\begin{quote}
{\em \normalsize a batch effect is systematic variation in measured data caused by differences in how, when, where, or by whom samples were processed, rather than by the biological difference being studied.} 
\end{quote}
%
Upon these definitions, the implicit assumption is that different batches represent the same underlying population or latent phenomenon of interest, while the collected data, or ``observed coordinates'', is affected by batch-specific experimental conditions, measurement platforms, acquisition protocols, sampling mechanisms, and noise levels. 
This issue appears in almost all scientific areas. In single-cell genomics, measurements are collected across laboratories, donors, protocols, or sequencing technologies, and often contain strong nonbiological variation \cite{tran2020benchmark,Luecken2022Benchmarking}; in multi-site medical imaging, scanner, site, and protocol effects can obscure biological or clinical signals \cite{imageharmonization2023,combatimaging2022,chand2025comparison}; and in multi-view or multi-sensor learning, different views may encode the same latent object through heterogeneous feature representations \cite{xu2013survey,zhao2017multiview}. As a result, direct comparison or direct pooling of the observed data may confound meaningful latent structure with nuisance batch effects.

In this paper, we study this problem from a diffusion-based geometric perspective. Suppose that we independently observe $\sK$ batches of point clouds $\mathcal{B}_{\ell}:=\{\yb_i^\ell\}_{i=1}^{n_\ell}\subset \mathbb{R}^p, \ 1\leq \ell\leq \sK,$ generated according to \vspace*{-3pt}
\begin{equation}
\small \yb_i^\ell=\xb_i^\ell+\bm{\zeta}_i^\ell,
\qquad 1\leq i\leq n_\ell,\quad 1\leq \ell\leq \sK\,, \vspace*{-3pt}
\label{eq_datamodel}
\end{equation}
where $\xb_i^\ell$ denotes the clean signal in batch $\ell$, and $\bm{\zeta}_i^\ell$ denotes a batch-specific noise. The clean samples are assumed to arise from a shared latent manifold model, while each batch may observe this common latent structure through a different geometric representation.

Our goal is to construct a common low-dimensional representation that facilitates joint analysis of all batches (integration) and meaningful comparisons of observations across batches (alignment). A fundamental challenge is that, even in the absence of noise, observations that are close in the ambient space need not correspond to the same latent location because of batch-specific geometric distortions. This difficulty is further compounded by the absence of paired observations, differences in sampling distributions and batch sizes, and heterogeneous high-dimensional noise.
This problem is closely related to manifold learning, diffusion geometry, multiview learning, manifold alignment, and batch-effect correction. We review these related directions next.

\vspace*{-6pt}
\subsection{Some existing related works}
\label{sec_literaturereview}

The problem considered in this paper is connected to several lines of work. The first is manifold learning and diffusion geometry. Diffusion maps \cite{coifman2006diffusion} construct a kernel graph on a point cloud, normalize it into a Markov transition matrix, and use the leading nontrivial eigenvectors to obtain low-dimensional coordinates that preserve the intrinsic diffusion geometry. 
However, standard diffusion-map constructions are usually applied to a single point cloud. If multiple batches are simply pooled together, the resulting graph may preserve the observed batch effects rather than recover the shared latent geometry.

A second related direction is multiview learning and manifold alignment. Classical manifold-alignment methods aim to embed different datasets into a common space while preserving within-dataset geometry and, when available, cross-dataset correspondences. For example, the method of \cite{Wang2009ManifoldAlignment} learns a common low-dimensional representation for two datasets  by preserving neighborhood structure within each dataset while encouraging the learned embeddings to be aligned. In biological applications, MAGAN~\cite{Amodio2018MAGAN} uses
a generative-adversarial framework to align manifolds across
different measurement modalities. More recently, \cite{ding2025kernel} studies the joint embedding of two noisy,
high-dimensional datasets, focusing on recovering shared structure
without considering batch effects. In a related multiview setting, \cite{ding2026generalized} study diffusion-based integration of multiple views of the same (paired) observations, whereas our batches are independently sampled without known correspondences. In general,  the problem
of aligning multiple independently sampled datasets in the
presence of heterogeneous batch effects and high-dimensional
noise remains less understood.


A third related direction is batch-effect correction and data integration in single-cell genomics. Classical batch-correction methods such as ComBat \cite{Johnson2007ComBat} use empirical Bayes location-scale adjustment to remove batch effects in high-throughput genomic measurements. For single-cell RNA sequencing data, mutual nearest-neighbor
correction~\cite{Haghverdi2018MNN}, Scanorama~\cite{Hie2024ScanoramaProtocol},
and Seurat~3~\cite{Stuart2019Seurat3} use cross-batch matches to
guide integration. Other approaches include Harmony~\cite{Korsunsky2019Harmony},
which iteratively adjusts low-dimensional embeddings, and
LIGER~\cite{Welch2019LIGER}, which separates shared and
batch-specific factors through matrix factorization. More recently, \cite{CaoMa2025MoDaH} formulates batch correction under a Gaussian mixture model with batch- and cluster-specific mean shifts and establishes minimax optimal rates for batch correction. Despite these advances, integrating datasets across different
sequencing technologies, unequal cell-type compositions, and
multiple batches remains challenging~\cite{tran2020benchmark,Luecken2022Benchmarking}.


Overall, despite the extensive literature on manifold learning, manifold alignment, and batch-effect correction, several important issues remain less understood. In particular, many existing methods do not directly address independent multi-batch point clouds with unequal batch sizes, unknown correspondences, and high-dimensional noise. Moreover, the effects of geometric distortion and sampling
heterogeneity on cross-batch alignment remain insufficiently
understood, particularly in the presence of high-dimensional noise.
%
These limitations motivate the diffusion-based framework developed in this paper, which constructs the integration operator using only cross-batch affinities and provides theoretical guarantees for its population limit, finite-sample behavior, and robustness to high-dimensional noise.

\vspace{-12pt}
\begin{figure}[!ht]
\centering
    \includegraphics[width=13.8cm, height=6cm]{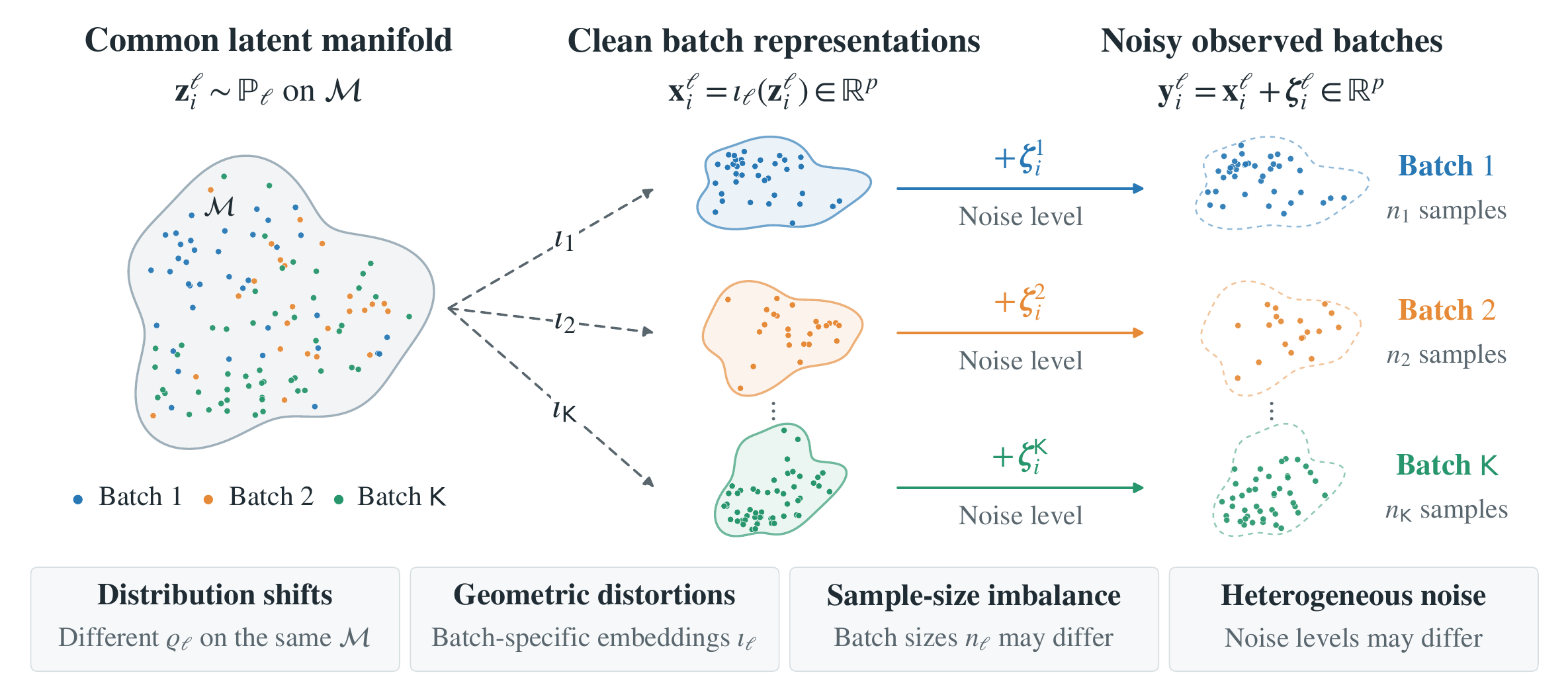}
    \vspace{-5pt}
    \caption{\small Illustration of the shared manifold model and the four sources of batch effect in Definition~\ref{defn_batcheffect}. For each batch $\ell=1,\ldots,\mathsf{K}$, latent samples $\mathbf{z}_i^\ell$ are drawn independently from a batch-specific distribution $\mathbb{P}_\ell$, with density $\varrho_\ell$, on the common manifold $\mathcal{M}$. Blue, orange, and green distinguish the representative batches $1$, $2$, and $\mathsf{K}$; their different concentrations on $\mathcal{M}$ illustrate distribution shifts. Batch-specific embeddings $\iota_\ell$ map the latent samples to clean ambient representations $\mathbf{x}_i^\ell=\iota_\ell(\mathbf{z}_i^\ell)\in\mathbb{R}^p$, illustrating geometric distortions. Adding noise $\boldsymbol{\zeta}_i^\ell$ yields the observed samples $\mathbf{y}_i^\ell=\mathbf{x}_i^\ell+\boldsymbol{\zeta}_i^\ell$. Different point counts and noise spreads illustrate sample-size imbalance and heterogeneous noise levels, respectively. In the right column, dashed outlines indicate the corresponding clean embedded manifolds; noisy observations need not lie on these manifolds. The geometry, sample sizes, and noise levels are schematic, and some peripheral noisy points in batches $2$ and $\mathsf{K}$ are omitted for visual clarity.}
    \label{fig:inclu}
\label{fig:manmade} \vspace*{-25pt}
\end{figure}

\subsection{An overview of our method and contribution}

We first develop a statistical framework to model independently sampled batches, followed by developing an algorithm for aligning and integrating. In Section~\ref{sec_modelandoperator}, we formulate a shared latent manifold model that accommodates geometric distortions through batch-specific observation maps, differences in sampling distributions and sample sizes, and heterogeneous, correlated noise. This framework provides a precise mathematical formulation of the batch effects considered in this paper; see Definition~\ref{defn_batcheffect}. To the best of our knowledge, it is among the first frameworks to formalize various sources of batch heterogeneity explicitly and rigorously within a unified geometric and statistical model. Figure~\ref{fig:manmade} illustrates the model and these batch heterogeneity.

\begin{figure}[!ht]
\centering
\vspace*{-8pt}
\includegraphics[width=\textwidth]{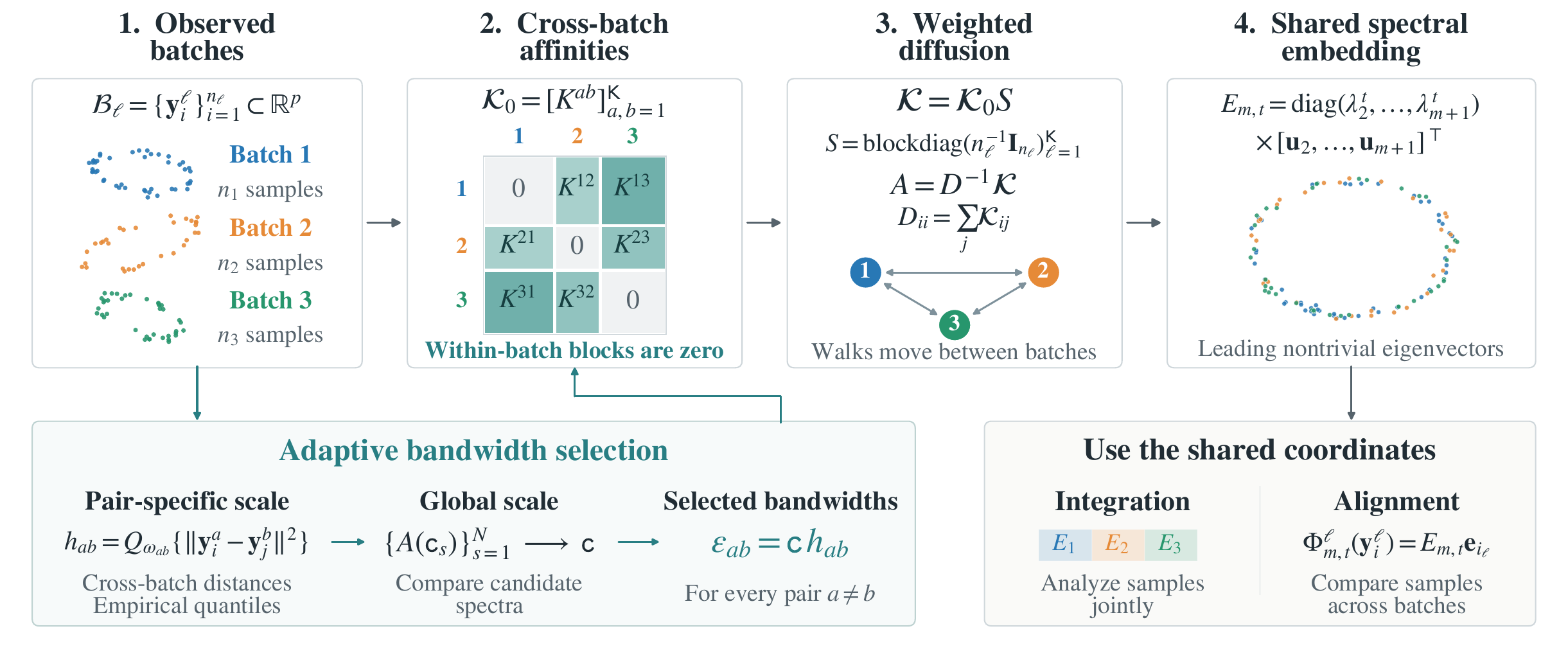}
\vspace{-20pt}
\caption{\small Schematic of MAMBA.
Independent, unpaired batches are compared through cross-batch kernel affinities,
while all within-batch affinity blocks are set to zero. Adaptive bandwidths combine
pair-specific empirical distance quantiles with a common scalar selected by comparing
the spectra of candidate transition matrices. The resulting affinity matrix is
weighted by the reciprocals of destination-batch sample sizes and row-normalized into a Markov
transition matrix, so each step moves between batches. Its leading nontrivial
eigenvectors provide shared diffusion coordinates for joint integration and
cross-batch alignment. Colors identify batches throughout. Three batches and a
two-dimensional shared geometry are shown for illustration; the construction
applies to any number of batches $\mathsf{K}\geq2$ and a chosen embedding dimension $m$.}
\label{fig:cross_batch_diffusion_algorithm}
\vspace*{-17pt}
\end{figure}

Building on the manifold model, in Section~\ref{sec_proposedalgorithm}, we first introduce the population cross-batch diffusion operator in Definition~\ref{defn_HCDM}, based on the kernel affinities in \eqref{eq_ijkernel}.
We then present {\em MAMBA (Manifold-based Alignment and Multi-batch Biological data Analysis)} as an empirical implementation of this operator. Unlike standard diffusion maps applied to pooled observations, MAMBA constructs affinities exclusively across different batches. Consequently, each diffusion step moves from one batch to another, and observations within the same batch interact indirectly through other batches. We further account for unequal batch sizes by weighting each batch according to the reciprocal of its sample size. The resulting spectral embedding provides a common coordinate system for both integration and alignment, without requiring paired observations, known correspondences, or a fixed reference batch. We also develop a data-driven procedure for selecting the kernel bandwidths that accommodates differences in geometry and noise levels across batch pairs. Figure~\ref{fig:cross_batch_diffusion_algorithm} summarizes the overall workflow of MAMBA.  


A central theoretical contribution of this paper is to characterize how geometric distortion affects cross-batch diffusion. Under weak geometric distortion, Theorem~\ref{thm_bias_hmvl} shows that, to leading order, diffusion aggregates information across batches at the same latent location, with weights determined by the sampling densities and bandwidths. Under more general geometric distortions, Theorem~\ref{thm_bias_hmvl2} reveals a different mechanism: diffusion aggregates information around the nearest points on the other embedded manifolds, which need not correspond to the same latent location.
An important implication is that preserving latent correspondence
does not require the batch embeddings to be close in the ambient
space. Even when the embeddings are far apart, cross-batch diffusion
preserves latent correspondence to leading order whenever the
nearest points represent the same latent location.

Beyond this population-level characterization, we establish statistical guarantees for MAMBA. Theorem~\ref{thm_varianceanalysis} quantifies the finite-sample error of the empirical diffusion operator in terms of the batch sizes and bandwidths, without requiring the batch embeddings to be close to one another. Under heterogeneous, correlated high-dimensional noise, Theorem~\ref{thm_robustnesshmvl} establishes the robustness of the transition matrix by bounding its deviation from its noise-free counterpart. Finally, Theorem~\ref{thm_bandwidth} provides theoretical support for the pair-specific bandwidth selection by quantifying how accurately the empirical quantiles of noisy cross-batch distances capture the underlying signal scale.

Extensive simulations and real-data analyses show that MAMBA compares favorably with existing methods. In Section~\ref{sec_manifoldlearningsimu}, we show that MAMBA corrects for differences in scale and rotation across batches and recovers cross-batch correspondences more accurately than several competing methods. The results in Section~\ref{sec_spectrallcuteringsimu} further demonstrate that MAMBA improves clustering within each batch by leveraging structural information shared across batches. Finally, in Section~\ref{sec_real}, we apply MAMBA to real single-cell RNA sequencing data and demonstrate its ability to recover cell types accurately on a human pancreas benchmark comprising nine batches across six sequencing technologies. 


The rest of the paper is organized as follows. Section~\ref{sec_modelandoperator} presents the shared latent manifold model and the corresponding definition of batch effect. Section~\ref{sec_proposedalgorithm} introduces the cross-batch diffusion operator and MAMBA.  Section~\ref{sec_clean} analyzes the population and empirical operators in the clean-data setting. Section~\ref{sec_noisy} establishes robustness results for high-dimensional noisy observations. Section~\ref{sec_numerical} presents numerical simulations, and Section~\ref{sec_real} reports real-data applications. Technical proofs and additional details are deferred to the supplementary file.

In summary, our main contributions are as follows.
\begin{itemize}
\item \emph{Statistical modeling.} We provide a unified mathematical framework for characterizing batch effects arising from distribution shifts, geometric distortions, sample size imbalance, and heterogeneous noise.

\item \emph{Methodology.} We develop MAMBA for joint integration and alignment of independently sampled datasets without requiring paired observations, known correspondences, or a reference batch.

\item \emph{Statistical theory.} We characterize how geometric distortion affects the statistical target of cross-batch diffusion, establish finite-sample error bounds, and quantify robustness to heterogeneous, correlated high-dimensional noise.

\item \emph{Empirical evidence.} We demonstrate the effectiveness of MAMBA through extensive simulations and real-data applications to single-cell genomics.
\end{itemize}

\vspace{-2pt}

\paragraph*{Notations} 
{\small For deterministic positive sequences $\{a_n\}$ and $\{b_n\},$ we write $a_n=\OO(b_n)$ if $a_n \leq C b_n$ for some positive constant $C>0.$ If both $a_n=\OO(b_n)$ and $b_n=\OO(a_n),$ we write $a_n \asymp b_n.$ We write $a_n=\oo(b_n)$ if $a_n \leq c_n b_n$ for some positive sequence $c_n \to 0.$ For a vector $\mathbf{a} = (a_1,\ldots,a_n)^\top \in \mathbb{R}^{n}$, we define its $\ell_p$ norm as $\| \mathbf{a} \|_p = \big(\sum_{i=1}^n |a_i|^p\big)^{1/p}$.  For a matrix $ \mathbf{A}=(a_{ij})\in \mathbb{R}^{n\times n}$,  we define its Frobenius norm as $\| \bold{A}\|_{\mathrm{F}} = \sqrt{ \sum_{i=1}^{n}\sum_{j=1}^{n} a^2_{ij}}$, and its operator norm as $\| \bold{A} \| =\sup_{\|\bold{x}\|_2\le 1}\|\bold{A}\bold{x}\|_2 $. For any integer $n>0$, we denote the set $[n]=\{1,2,\ldots,n\}$. A random vector $\mathbf{g}$ is said to be sub-Gaussian if $\mathbb{E} \exp(\mathbf{a}^\top \mathbf{g}) \leq \exp\left( \| \mathbf{a} \|_2^2/2 \right)$, for any deterministic vector $\mathbf{a}.$ Throughout, $C,C_1,C_2,\ldots$ are universal constants independent of $n$, and can vary from line to line. Moreover, we denote $\mathbb{R}_+$ as the set of positive real numbers, $C(\iota(\mathcal{M}))$ as the space of continuous functions on $\iota(\mathcal{M})$, $L^{\infty}(\iota(\mathcal{M}))$ as the space of essentially bounded functions on $\iota(\mathcal{M}).$
%
To simplify our probabilistic statements, we adopt the notion of stochastic domination, widely used in modern random matrix theory \cite{MR3699468} to concisely express bounds of the form ``$\mathsf{X}^{(n)}$ is bounded with high probability by $\mathsf{Y}^{(n)}$ up to small powers of $n$." Let
	$\mathsf{X}=\big\{\mathsf{X}^{(n)}(u):  n \in \mathbb{N}, \ u \in \mathsf{U}^{(n)}\big\}$ and  $\mathsf{Y}=\big\{\mathsf{Y}^{(n)}(u):  n \in \mathbb{N}, \ u \in \mathsf{U}^{(n)}\big\}$
	be two families of nonnegative random variables indexed by $n\in \mathbb{N}$ and a possibly $n$-dependent parameter set $\mathsf{U}^{(n)}$. We say that $\mathsf{X}$ is {\em stochastically dominated} by $\mathsf{Y}$, uniformly in $u$, if for every small $\upsilon>0$ and large $ D>0$, there exists $n_0(\upsilon, D)\in \mathbb{N}$ such that $\sup_{u \in \mathsf{U}^{(n)}} \mathbb{P} \Big( \mathsf{X}^{(n)}(u)>n^{\upsilon}\mathsf{Y}^{(n)}(u) \Big) \leq n^{- D}$, for all $n \geq  n_0(\upsilon, D)$. An $n$-dependent event $\Omega \equiv \Omega(n)$ is said to hold {\em with high probability}, if for any large $D>1$, there exists $n_0=n_0(D)>0$ so that $\mathbb{P}(\Omega) \geq 1-n^{-D}$ for all $n \geq n_0.$  When no ambiguity arises, we use the standard notation $\mathsf{X}=\OO_{\prec}(\mathsf{Y})$, $\mathsf{X} \prec \mathsf{Y}$, or $\mathsf{Y}\succ \mathsf{X}$ to denote stochastic domination.  }

\vspace*{-1pt}

\section{Multi-batch manifold model and batch effects}
\label{sec_modelandoperator}
We begin with a shared latent manifold model for independently sampled batches. Within this framework, we characterize batch effects through differences in observation maps (i.e., geometric distortions), sampling distributions, sample sizes, and noise structures. 
\vspace{-5pt}
\begin{assu}[The shared manifold model]\label{assu_model} Suppose $\mathcal{M}$ is a $d$-dimensional closed and connected Riemannian manifold with metric $\mathrm{g}$. 
Fix $\sK \geq 2$. For $\ell=1,\ldots, \sK$, we consider independent random vectors $X_\ell: (\Omega, \mathcal{F}, \mathrm{P}) \rightarrow \mathcal{M}$ and consider $\iota_\ell:\mathcal{M}\rightarrow \mathbb{R}^{p}$ so that $\iota_\ell$ is diffeomorphic from $\mathcal{M}$ to its range. 
Denote  $\mathsf{X}_\ell=\iota_\ell\circ X_\ell \in \mathbb{R}^p$.
Endow $\iota_\ell(\mathcal{M})$ with an induced metric, denoted as $\mathrm{g}_\ell$, from the ambient space.
Let $\mathbb{P}_\ell:=(X_\ell)_*\mathrm{P}$  be the induced measures of $X_\ell$ on $\mathcal{M}$ and $\mathsf{P}_\ell:=(\mathsf{X}_\ell)_*\mathrm{P}$  be the induced measures of $\mathsf{X}_\ell$ on $\iota_\ell(\mathcal{M})$.
\end{assu} 
\vspace*{-5pt}

Note that there are $\sK$ induced measures, $\mathbb{P}_1,\ldots,\mathbb{P}_{\sK}$ on the {\em shared} manifold $\mathcal{M}$. This setup is less discussed in the traditional manifold learning literature. The closest, but still different, one is the time-varying metric setup discussed in \cite{marshall2018time}. The shared manifold $\mathcal{M}$ is latent in nature and not accessible to us. We can only access the system via $\mathsf{X}_\ell$, whose range is supported on $\iota_\ell(\mathcal{M})\subset \mathbb{R}^{p}$, where we sample the data. We impose the following assumption about the sampling scheme.

\vspace{-5pt}
\begin{assu}[Density assumption]\label{assu_density}
For  all $1 \leq \ell \leq \sK,$ we assume $\mathbb{P}_\ell$ is absolutely continuous with respect to the volume measure $\mathrm{d} V$ on $\mathcal{M}$. By the  Radon–Nikodym theorem, we can find a density function $\varrho_\ell:\mathcal{M}\to \mathbb{R}_+$ satisfying \vspace*{-3pt}
\begin{equation}\label{ew_densitydefinition}
\small \frac{\mathrm{d} \mathbb{P}_\ell}{\mathrm{d} V}=\varrho_\ell, \vspace*{-3pt}
\end{equation}
almost everywhere. Moreover, for all $1 \leq \ell \leq \sK,$ we assume there exists some small universal constant $0<\delta_0<1$ so that for all $z \in \mathcal{M},$ \vspace*{-3pt}
\begin{equation}\label{eq_densityproperty}
\delta_0 \leq \varrho_\ell(z) \leq \delta_0^{-1}. \vspace*{-3pt}
\end{equation}
When $\varrho_\ell$ is constant, $X_\ell$ is called uniform; otherwise non-uniform.
\end{assu}
\vspace{-5pt}

For each $\ell=1,\ldots,\sK$, the diffeomorphism $\iota_\ell$ together with the absolute continuity of $\mathbb{P}_{\ell}$ ensures the existence of a unique density function $\theta_\ell:\iota_\ell(\mathcal{M})\to \mathbb{R}_+$ such that \vspace*{-3pt}
\begin{equation}\label{ew_densitydefinition}
\small \frac{\mathrm{d} \mathsf{P}_\ell}{\mathrm{d} V_\ell}=\theta_\ell,   \vspace*{-3pt}
\end{equation} 
where $\mathrm{d} V_\ell$ denotes the Riemannian volume density associated with the induced metric $\rg_\ell$ on $\iota_\ell(\mathcal{M})$.
Since $\mathsf{P}_\ell={\iota_\ell}_*\mathbb{P}_\ell$, with the coordinate $x^1,\ldots,x^d$ and $y^1,\ldots,y^d$ on $\mathcal{M}$ and $\iota_\ell(\mathcal{M})$ respectively, by a direct calculation, for $y=\iota_\ell(x)$, we have \vspace*{-3pt}
\begin{align}
\small \theta_\ell(y)=\varrho_\ell(\iota_\ell^{-1}(y))\left|\det(D\iota^{-1}_\ell(y))\right|\sqrt{\det G(\iota_\ell^{-1}(y))}/\sqrt{\det G_{\ell}(y)}\,, \vspace*{-4pt} \label{relationship between sampling functions}
\end{align}
where $G=[g_{ij}]_{i,j=1}^d$ and $G_\ell=[g_{\ell,ij}]_{i,j=1}^d$ are the components of $\mathrm{g}$ and $\mathrm{g}_\ell$ respectively, and $D\iota^{-1}_\ell$ is associated with the coordinates. 
\vspace{-5pt}

\begin{assu}[Sampling assumption]\label{assu_sampling}
For each $1 \leq \ell \leq \sK,$ we sample  $n_\ell\in \mathbb{N}$ i.i.d. points from $\mathsf X_\ell$, and denote the clean point clouds as $\mathcal{C}_\ell=\{\xb_i^\ell\}_{i=1}^{n_\ell}$, where $\xb_i^\ell:=\iota_\ell(\mathbf{z}_i^\ell)$ and $\mathbf{z}_i^\ell\in \mathcal{M}$ is i.i.d. sampled from $X_\ell$. We further assume that the samples are drawn independently across batches.
\end{assu} 
\vspace{-5pt}

%

In practice, observations are inevitably contaminated by noise. We therefore introduce the following assumption to model heterogeneous, correlated noise, using a formulation commonly adopted in high-dimensional data analysis \cite{KotekalGao2023Correlation,ZhouChen2025Deflated,Wainwright2019HighDimensionalStatistics,
BaiSilverstein2010RandomMatrices,
Vershynin2018HighDimensionalProbability,ding2021spiked,Dobriban2017Sharp}.

\vspace*{-3pt}
\begin{assu}[Noise assumption]\label{assu_noiseassumption}
For each $1\leq \ell\leq \sK$, suppose that the point cloud $\mathcal{C}_\ell$ is contaminated by additive noise, yielding the observed point cloud
$\mathcal{B}_\ell:=\{\yb_i^\ell\}_{i=1}^{n_\ell} $ according to  (\ref{eq_datamodel}).
Assume that the noise vectors admit the representation $\bm{\zeta}_i^\ell=\Sigma_\ell^{1/2}\bm{\xi}_i^\ell,$
where $\Sigma_\ell$ is a positive definite matrix whose eigenvalues are uniformly bounded away from zero and infinity. The random vectors $\{\bm{\xi}_i^\ell\}$ are mutually independent, independent of the clean samples $\{\xb_i^\ell\},$ centered, and sub-Gaussian, with independent coordinates satisfying $\operatorname{Cov}(\bm{\xi}_i^\ell)=\sigma_\ell^2\mathbf{I}_p, \ 1\leq \ell\leq \sK,$ for some $\sigma_\ell\equiv \sigma_\ell(n)> 0$ such that the coordinates of $\bm{\xi}_i^\ell/\sigma_\ell$ have uniformly bounded sub-Gaussian norm. Consequently,
$\operatorname{Cov}(\bm{\zeta}_i^\ell)=\sigma_\ell^2\Sigma_\ell$,
where $\Sigma_\ell$ describes the covariance structure of the noise and $\sigma_\ell$ controls its overall scale.
\end{assu} 
\vspace{-5pt}

We use $\mathcal{B}_{\ell}$ to model the $\ell$-th batch, and usually we call $\{\mathcal{B}_\ell\}_{\ell=1}^{\sK}$ the whole database. 
With the above four assumptions, we rigorously formulate how the proposed model captures some commonly encountered batch effects as illustrated in Figure \ref{fig:inclu}.  


\vspace{-5pt}

\begin{defn}[Batch effect under the shared manifold model]\label{defn_batcheffect}
The {\em batch effects} across $\mathcal{B}_\ell,\ 1 \leq \ell \leq \sK$ are quantified 
in Assumptions \ref{assu_model}--\ref{assu_noiseassumption} through the following factors:
\begin{itemize}
\item \textbf{Distribution shifts:} the sampling densities $\varrho_\ell$ in Assumption \ref{assu_density} describe how data are distributed over the common manifold $\calM$ in each batch. 

\item \textbf{Geometric distortions:} the embeddings $\iota_\ell$  in Assumption \ref{assu_model}  model the different observation or sensing processes. 

\item \textbf{Sample size imbalance:} the batch sizes $n_\ell$ in Assumption \ref{assu_sampling} model the numbers of observations collected in different batches.

\item \textbf{Heterogeneous noise:} the covariance matrices $\Sigma_\ell$ and noise levels $\sigma_\ell$ in Assumption~\ref{assu_noiseassumption} capture batch-specific differences in noise dependence and magnitude, respectively.

\end{itemize}
\end{defn}

\vspace{-5pt}

We briefly discuss how Definition~\ref{defn_batcheffect} captures various types of batch effects commonly encountered in practice. Further discussion can be found in Remark~\ref{rem_model} of the supplement. First, the distribution shifts capture the heterogeneity in sampling mechanisms, meaning that certain regions of $\calM$ may be over- or under-represented in different batches even when the underlying geometric structure is shared. This models different experimental conditions, sample composition, reagent lots, operators, instrument aging, protocols, environment, etc.

Second, the geometric distortions encode batch-specific geometric transformations, such as local stretching, compression, or nonlinear warping of the manifold, leading to discrepancies in the observed ambient representations while preserving the intrinsic manifold structure. This models nonlinear measurement transformations like scaling, saturation, instrument-specific response, etc, and different calibration like amplification, cell viability, dissociation, selection effects, staining intensity, etc. To quantify such geometric discrepancy between batches, we compare their representations of the same latent point. Specifically, for $z\in\mathcal M$ and $1\le i\ne j\le\mathsf K$, we define \vspace*{-3pt}
\begin{equation}\label{eq_geometricdistribtionmath}
\small \mathbf u_{ij}(z):=\iota_i(z)-\iota_j(z). \vspace*{-3pt}
\end{equation}
The norm $\|\mathbf u_{ij}(z)\|_2$ measures the separation between the two batch-specific representations at the same latent location in the common ambient space. We impose no smallness condition on this discrepancy and the subsequent analysis considers both weak and general geometric distortion. We emphasize that this comparison is used only in our theoretical analysis. MAMBA itself operates directly on the observed data and requires neither knowledge of the latent locations nor correspondences across batches.

%

In addition, the batch sizes may differ significantly from batch to batch. This models the common experimental design, resource discrepancy, sample allocation, etc. Finally,  the noise characteristics may also vary substantially across batches, both in magnitude and in correlation structure, which model the inevitable noise due to sequencing depth, imaging quality, instrument performance, etc.

%

\vspace*{-1pt}

\section{Cross-batch diffusion for alignment and integration}\label{sec_proposedalgorithm}

\subsection{Population cross-batch diffusion}
\vspace{-6pt}
To motivate MAMBA algorithm developed later in Section \ref{sec_embeddingalgorithm}, we first introduce diffusion operators on the shared manifold described in Assumption~\ref{assu_model}. Denote $K: \mathbb{R} \rightarrow \mathbb{R}_+ \cup \{0\}$ to be the chosen positive kernel functions.  For notational simplicity, for $1 \leq i \neq j \leq \sK$ and $z, z' \in \mathcal{M},$ for some bandwidths $\epsilon_{ij}=\epsilon_{ji},$ we denote the kernel $\widetilde{K}^{ij}$ as \vspace{-3pt}
\begin{equation}\label{eq_ijkernel}
\small \widetilde{K}^{ij}(z,z'):=K\left(\|\iota_i(z)-\iota_j(z') \|_{\mathbb{R}^p}^2/\epsilon_{ij} \right).   
\end{equation}
For $1 \leq j \leq \sK$ and any function $f_j \in C(\iota_j(\mathcal{M})),$ we define $\widetilde{f}_j \in C(\mathcal{M})$ according to 
\begin{equation}\label{eq_reduceiotatoM}
\small \widetilde{f}_j=f_j \circ \iota_j \in  C(\mathcal{M}).  \vspace*{-3pt}
\end{equation}
Then we define the operator $\pi_{ij}: C(\mathcal{M}) \rightarrow C(\mathcal{M})$ so that for all $\widetilde{f}_j$ in (\ref{eq_reduceiotatoM}) and $z \in \mathcal{M}$ 
\begin{equation}\label{eq_piijdefinition}
\small [\pi_{ij} \widetilde{f}_j](z):=\frac{\mathbb{E}_j[\widetilde{K}^{ij}(z,X_j)f_j(\mathsf{X}_j)]}{\sum_{k \neq i}\mathbb{E}_k[\widetilde{K}^{ik}(z, X_k)]}\equiv \frac{\int_{\mathcal{M}} \widetilde{K}^{ij}(z,z') \widetilde{f}_j(z')  \mathrm{d} \mathbb{P}_j(z')}{\sum_{k \neq i} \int_{\mathcal{M}} \widetilde{K}^{ik}(z,z')  \mathrm{d} \mathbb{P}_k(z')}. 
\end{equation}
We now define a diffusion operator on the product space as follows. 
\vspace{-5pt}
\begin{defn}\label{defn_HCDM} We define the operator $\Pi\equiv \Pi(\sK): C(\mathcal{M}) \times \cdots \times C(\mathcal{M}) \rightarrow C(\mathcal{M}) \times \cdots \times C(\mathcal{M})$ such that for $\widetilde{\fb}(\bm{z})=(\widetilde{f}_1(z_1), \cdots, \widetilde{f}_\sK(z_\sK))$, $\bm{z}=(z_1, z_2, \cdots, z_\sK) \in \mathcal{M}^{\otimes \sK}$ 
\begin{equation*}
\small [\Pi \widetilde{\fb}]_i(\bm{z})=\sum_{j \neq i} \pi_{ij} \widetilde{f}_j(z_i), \ \ 1 \leq i \leq \sK,  \vspace{-3pt}
\end{equation*}
where $[\Pi \widetilde{\fb}]_i$ is the $i$-th component of $\Pi \widetilde{\fb}.$ In other words, for $\bm{z} \in \mathcal{M}^{\otimes \sK},$ $[\Pi \widetilde{\fb}]_i(\bm{z})=\sum_{j \neq i} \pi_{ij} \widetilde{f}_j(z_i) \in \mathbb{R},$  where $\pi_{ij}$ is defined in (\ref{eq_piijdefinition}). 
\end{defn}
\vspace{-5pt}

 Denote the $\sK \times \sK$ matrix whose entries are operators that
\begin{equation}\label{eq_BiGTmatrix}
\small \Tb:=
\begin{pmatrix}
0 & \pi_{12} & \pi_{13} &\cdots& \pi_{1 \sK} \\
\pi_{21} & 0 & \pi_{23} & \cdots & \pi_{2 \sK} \\
\vdots &  \vdots & \vdots&  \vdots & \vdots \\
\pi_{\sK 1} &  \pi_{\sK 2}&  \pi_{\sK 3} & \cdots& 0
\end{pmatrix}.
\end{equation}
We can then write $\Pi \widetilde{\fb}=\mathbf{T} \widetilde{\fb}. $


\subsection{Proposed algorithm:{{ Manifold-based Alignment and Multi-batch Biological data Analysis} (MAMBA)}}\label{sec_embeddingalgorithm}
\vspace{-3pt}
Based on the proposed multi-batch manifold model, we develop an embedding algorithm, MAMBA (see Figure \ref{fig:cross_batch_diffusion_algorithm}), based on an empirical approximation of the cross-batch diffusion operator introduced in Definition~\ref{defn_HCDM} {given $\sK$ batches}. For notational simplicity, we denote the total number of samples from $\sK$ batches by \vspace{-3pt}
\begin{equation}\label{eq_defnn}
\small \sn = \sum_{\ell=1}^{\sK} n_{\ell}\,. \vspace*{-3pt}
\end{equation}
%
For $1 \leq \ell_1 \neq \ell_2 \leq \sK$, denote the bandwidth parameters as $\epsilon_{\ell_1,\ell_2}>0$ selected according to Algorithm \ref{al_bandwidthselection}, and construct a sequence of kernel affinity matrices $\bK^{\ell_1,\ell_2} \in \mathbb{R}^{n_{\ell_1} \times n_{\ell_2}}$ as \vspace*{-3pt}
\begin{equation} \label{eq_kernelaffinitymatrix}  \small \bK^{\ell_1, \ell_2}(i,j)=K \left(\|\yb_i^{\ell_1}-\yb_j^{\ell_2} \|_2^2/\epsilon_{\ell_1, \ell_2} \right), \ 1 \leq i \leq n_{\ell_1} \ \text{and} \ 1 \leq j \leq n_{\ell_2}.  \vspace*{-3pt}
\end{equation}
Construct an integrated kernel affinity matrix $\mathbf{\mathcal{K}} \in \mathbb{R}^{\sn \times \sn}$ across the $\sK$ batches as follows. First, establish a symmetric matrix
\begin{equation}\label{eq_largekernelmatrix}
\small \mathcal{K}_0:=
\begin{pmatrix}
\mathbf{0}_{n_1 \times n_1} & \bK^{12} & \bK^{13} & \cdots & \bK^{1 \sK} \\
\bK^{21} & \mathbf{0}_{n_2 \times n_2} & \bK^{23} & \cdots & \bK^{2 \sK}\\ 
\bK^{31} & \bK^{32} & \mathbf{0}_{n_3 \times n_3} &  \cdots & \bK^{3 \sK}\\
\vdots & \vdots & \vdots & \cdots & \vdots \\
\bK^{\sK 1} & \bK^{\sK 2} & \bK^{\sK 3} & \cdots &  \mathbf{0}_{n_\sK \times n_\sK}
\end{pmatrix}. 
\end{equation}
To address the potential imbalance in the batch sizes $n_{\ell}, 1 \leq \ell \leq \sK,$ we consider a weighted version of $\mathcal{K}_0$ in \eqref{eq_largekernelmatrix} as follows \vspace{-3pt}
\begin{equation}\label{eq_mathcalkprime}
\small \mathcal{K}:=
\mathcal{K}_0 \mathcal{S}, \  \ \ \text{where} \  \
\mathcal{S}:=\operatorname{diag}\left(
n_1^{-1}\mathbf{I}_{n_1},
\ldots,
n_{\sK}^{-1}\mathbf{I}_{n_{\sK}}
\right).  \vspace{-3pt} 
\end{equation}
Next, construct a diagonal matrix $\mathcal{D} \in \mathbb{R}^{\sn \times \sn}$ that \vspace{-3pt} 
\begin{equation}\label{eq_diagonalffinity1}
\small \mathcal{D}(i,i)=\sum_{j=1}^{\sn} \mathcal{K}(i,j)\,, \vspace{-3pt} 
\end{equation}
which leads to a transition matrix defined as \vspace*{-3pt}
\begin{equation}\label{eq_nomralizedsetting}
\small \mathcal{A}=\mathcal{D}^{-1} \mathcal{K}. \vspace*{-3pt}
\end{equation}
The connection between this matrix construction and the operator in Definition~\ref{defn_HCDM} follows by replacing the batchwise integrals in \eqref{eq_piijdefinition} by sample averages. For example, for a fixed source point $z\in\mathcal M$, the numerator contribution from batch $j$ is approximated by \vspace{-3pt} 
\[
\small \int_{\mathcal M}
\widetilde K^{ij}(z,z')\widetilde f_j(z')
\varrho_j(z')\,\mathrm dV(z') \approx
\frac{1}{n_j}\sum_{b=1}^{n_j}
K\!\left(
\|\iota_i(z)-\mathbf x_b^j\|_2^2/\epsilon_{ij}
\right)f_j(\mathbf x_b^j).  \vspace{-3pt} 
\]
Taking $f_j\equiv1$ gives the corresponding denominator contribution. Since each integral is taken with respect to the probability distribution of its target batch, the empirical replacement uses the batchwise average $n_j^{-1}\sum_{b=1}^{n_j}$ rather than an average over the pooled dataset. This accounts for the destination-batch weighting by $\mathcal S$ in \eqref{eq_mathcalkprime}. 

Note that $\mathcal{A}$ is a row-stochastic and non-lazy transition matrix. It describes a random walk on the whole observations $\yb_i^{\ell}, 1 \leq i \leq n_\ell, 1 \leq \ell \leq \sK$ with the one-step transition probability \vspace{-3pt} 
\begin{equation}\label{eq_probability}
 \small \mathbb{P}(\yb_i^{\ell_1}, \yb_j^{\ell_2})= \frac{n_{\ell_2}^{-1}\bK^{\ell_1 \ell_2}(i,j)}{\mathcal{D}(\si,\si)}, \ \ \si=\sum_{j=1}^{\ell_1-1} n_j+i, \ \ \ell_1 \neq \ell_2.  \vspace{-3pt} 
\end{equation}
The non-lazy property forces the random walk to hop between different batches (transitions within each batch are forbidden). 

\vspace{-5pt} 

\begin{rem}
The weighting by $\mathcal{S}$ in \eqref{eq_mathcalkprime} accounts for differences
in sample sizes across batches. When $\sK=2$, the batch-size weights cancel under row normalization,
since each observation can only transition to the other batch.
When $\sK\geq 3$, however, each observation can transition to
multiple other batches. In this case, the weighting in (\ref{eq_mathcalkprime})
ensures that the contribution of each batch is determined by
its average affinity with the observation rather than its total
affinity. In particular, two batches with the same average affinity
receive the same total transition probability, regardless of their
sample sizes. We compare this approach with kernel density estimation-based normalization in Remark~\ref{rem_KDE} of the supplement.
\end{rem}

\vspace*{-5pt}

Our alignment and integration will rely on the eigenvalues and eigenvectors of $\mathcal{A}.$ Denote its eigenvalues by $1=\lambda_1 \geq \lambda_2 \geq \cdots \geq \lambda_{\sn}$ and the associated eigenvectors by $\ub_i \in \mathbb{R}^{\sn}$ for $i=1,2,\ldots,\sn$. Given an embedding dimension $m\in \mathbb{N}$ and some $t \geq 0,$ consider  
\begin{equation}\label{eq_integration}
\small E_{m,t}=\operatorname{diag}\left( \lambda_2^t, \cdots, \lambda_{m+1}^t \right)[\ub_2, \cdots, \ub_{m+1}]^\top \in \mathbb{R}^{m \times \sn}. 
\end{equation} 
The constructed new database, $E_{m,t}$, can be used as a unified representation of the $\sK$ batches $\{\mathcal{B}_\ell\}_{1 \leq \ell \leq \sK}$ for various downstream analyses. 

One specific downstream analysis of interest is alignment. Denote by $\bm{e}_j \in \mathbb{R}^{\sn}$ the unit vector with the $j$-th entry $1$. For $1 \leq \ell \leq \sK,$  denote \vspace*{-3pt}
\begin{equation}\label{eq_embedding}
 \Phi_{m,t}^{\ell}: \yb_j^\ell \rightarrow E_{m,t} \bm{e}_{j+\sum_{k=1}^{\ell-1} n_k} \in \mathbb{R}^m, \ 1 \leq j \leq n_\ell. \vspace*{-3pt} 
\end{equation}
Based on (\ref{eq_embedding}), we can quantify the similarity of different samples from different batches using the \emph{diffusion distance} that for $1 \leq \ell_1, \ell_2 \leq \sK, 1 \leq i \leq n_{\ell_1}, 1 \leq j \leq n_{\ell_2},$ \vspace*{-3pt}
\begin{equation}\label{eq_diffusiondistance}
\small \dist(\yb_i^{\ell_1}, \yb_j^{\ell_2})=\left\| \Phi_{m,t}^{\ell_1}(\yb_i^{\ell_1})-\Phi_{m,t}^{\ell_2}(\yb_j^{\ell_2}) \right\|_{\mathbb{R}^m}.  \vspace*{-3pt}
\end{equation} 
The shared embedding provides a common coordinate system in which
observations from different batches can be directly compared using
the diffusion distance in \eqref{eq_diffusiondistance}.

In general, the choice of $t$ and $m$ in (\ref{eq_integration}) depends on the specific downstream task. To keep the algorithm automatic, we follow standard practice in diffusion geometry and fix $t=1$. For selecting $m$, we extend the elbow method that is classically used in PCA via scree plots by adaptively incorporating the eigenvalue ratios of $\{\lambda_i\}$, as discussed in \cite{ding2026generalized}.

\subsection{Bandwidth selection}\label{sec_bandwidthselection} \vspace*{-4pt}
A key component of the construction in (\ref{eq_kernelaffinitymatrix}) is the bandwidth selection procedure in Algorithm \ref{al_bandwidthselection}, which is designed to recover the underlying geometric structure of the cross-batch clean samples $\{\xb_i^{\ell_1}\} \cup \{\xb_j^{\ell_2}\} $ from the noisy observations $\{\yb_i^{\ell_1}\} \cup \{\yb_j^{\ell_2}\} $. Following the general idea of multiview learning \cite{ding2026generalized}, we decompose $\epsilon_{\ell_1,\ell_2} := \sfc h_{\ell_1,\ell_2}$ as in (\ref{eq_finalbandwidthform}) into a cross-batch term $h_{\ell_1,\ell_2}$ and a global scaling factor $\sfc$. We explain the rationale behind these parameter choices in Remark~\ref{rmk_parameter} of the supplement.

The construction of $h_{\ell_1, \ell_2}$ is inspired by \cite{ding2025kernel,9927456}, where it is introduced as a data-adaptive local scale parameter. Specifically, $h_{\ell_1, \ell_2}$ is chosen as  the $\omega_{\ell_1, \ell_2}$-percentile of the empirical cumulative distribution of the pairwise squared distances between the $\ell_1$-th batch and $\ell_2$-th batch, with $\omega_{\ell_1,\ell_2}$ a tunable hyperparameter. Theoretically, any fixed $\omega_{\ell_1, \ell_2}\in(0,1)$ yields the same asymptotic behavior. Practically, to reduce tuning and improve stability, we recommend the resampling strategy of \cite{9927456}. In this way, $h_{\ell_1, \ell_2}$ captures the geometry and alignment of each pair of noisy point clouds $\{\yb_i^{\ell_1}\} \cup \{\yb_j^{\ell_2}\}.$

The global scaling factor $\mathsf{c}$ controls the overall bandwidth
across all batch pairs and its order is theoretically linked to the underlying geometric structure and sampling scheme. As discussed in Section~\ref{sec_robustnessofalgorithms}, its choice affects
the robustness of the transition matrix to high-dimensional noise.
Motivated by this observation, we select $\mathsf{c}$ by comparing
the spectra of the transition matrices over a grid of candidate values.
Specifically, we favor values of $\mathsf{c}$ for which the corresponding
spectrum remains close to those obtained under many other candidate
values. Algorithm~\ref{al_bandwidthselection} summarizes the procedure.

\vspace*{-5pt}
 
\begin{algorithm}[!ht]
	\caption{The bandwidth selection procedure} \label{al_bandwidthselection}
	\begin{algorithmic}
		\State {\bf Input:} Observed samples $\mathcal{B}_\ell, 1 \leq \ell \leq \sK,$ and some sequence of percentiles $\omega_{\ell_1, \ell_2}=\omega_{\ell_2, \ell_1} \in (0,1),  1 \leq  \ell_1 \neq \ell_2  \leq \sK,$ chosen according to Appendix \ref{appendix_cchosen} of the supplement.  
	\vspace{3pt}	
	
\State {\bf Cross-batch structure extraction}		
		\State  For $1 \leq \ell_1 \neq \ell_2 \leq \sK,$ we choose $h_{\ell_1, \ell_2}$ to be the smallest value satisfying that \vspace*{-3pt}
\begin{equation}\label{VMVL_bandwidth}
{\small \mu_{\ell_1, \ell_2}(h_{\ell_1, \ell_2}) \geq \omega_{\ell_1, \ell_2}, } \vspace*{-3pt}
\end{equation}
where $\mu_{\ell_1, \ell_2}(x)$ is the empirical cumulative distribution function of $\left\{\| \yb^{\ell_1}_i-\yb^{\ell_2}_j \|_2^2\right\}_{1 \leq i \leq n_{\ell_1}, 1 \leq  j \leq n_{\ell_2}}.$ 	
	\vspace{3pt}	
	
\State {\bf Global scaling factor construction}	
		\State 1. Given a positive integer $N$, choose a grid of candidate global scaling factors
$0<\sfc_1<\sfc_2<\cdots<\sfc_N.$ For each grid point $\sfc_a$, $1\leq a\leq N$, and each pair of batches $1\leq \ell_1\neq \ell_2\leq \sK$, define the corresponding bandwidth by $\epsilon_{\ell_1,\ell_2}(a)=\sfc_a h_{\ell_1,\ell_2}.$ Using these bandwidths, we construct the transition matrix $\mathcal{A}_a$ as in
\eqref{eq_nomralizedsetting}. Thus, the grid produces a sequence of transition matrices
$\mathcal{A}_1,\mathcal{A}_2,\ldots,\mathcal{A}_N,$
one for each candidate global scale.
		\State 2. For $1 \leq a \leq N,$ let the eigenvalues of  $\mathcal{A}_a$ be $\{\lambda_k(a)\}.$ For $1 \leq a \neq a' \leq N,$ we construct the distance measurement between $\mathcal{A}_a$ and $\mathcal{A}_{a'}$ as follows \vspace*{-3pt}  
		\begin{equation}		 
\small \mathsf{d}_{a, a'}=\sum_{k=2}^{\sn} (\lambda_k(a)-\lambda_k(a'))^2.  \label{eq_spectraldistance} \vspace*{-3pt}
		\end{equation}
\State 3. For $1 \leq a \leq N$ and some $\delta$ selected in Appendix \ref{appendix_cchosen}, we denote $S(a) \equiv S(a,\delta):=\allowbreak  \{ 1 \leq a' \neq a \leq N| \mathsf{d}_{a,a'}<\delta \},$
and its cardinality as $|S(a)|.$  Let $\alpha:=\max\{\arg \max_{1 \leq a \leq N} |S(a)|\},$ and choose  \vspace*{-3pt}
\begin{equation}\label{eq_cchosen}
\sfc=\sfc_\alpha.  \vspace*{-3pt}
\end{equation}
		\State {\bf Output:}  The bandwidths $\epsilon_{\ell_1, \ell_2}$ for $1 \leq  \ell_1 \neq \ell_2  \leq \sK$ are chosen as follows \vspace*{-3pt}
		\begin{equation}\label{eq_finalbandwidthform}
		\epsilon_{\ell_1, \ell_2}=\sfc h_{\ell_1, \ell_2}.  \vspace*{-3pt}
		\end{equation}
	\end{algorithmic} 
\end{algorithm}

\vspace*{-13pt}
  
\section{Asymptotic analysis for clean datasets}\label{sec_clean} We study the theoretical properties of MAMBA in the absence of noise. We first characterize how geometric distortion and sampling heterogeneity affect the cross-batch diffusion operator in Definition~\ref{defn_HCDM}. In particular, we distinguish between weak and general geometric distortions, which lead to different cross-batch correspondence. We then quantify the finite-sample error of the empirical operator.


\subsection{Geometric setup and assumptions}  \vspace*{-8pt}
In this section, we introduce the geometric notation and regularity conditions needed for the clean-data analysis. We follow standard conventions in Riemannian geometry; see \cite{Lee2018Riemannian,boothby1986introduction,do1992riemannian} for background.

Recall from Assumption \ref{assu_model} that $(\mathcal M,\rg)$ is a smooth, closed, connected
$d$-dimensional Riemannian manifold.  We write $\rd_\rg$, $\rd V$,
$\nabla$, and $\Delta=\operatorname{div}_g\nabla$ for its geodesic
distance, volume measure, covariant derivative, and Laplace-Beltrami
operator, respectively. Moreover, for a scalar function $f$ on $\calM$, $\nabla f$ also denotes
its gradient.  The tangent space at $z \in \calM$ is denoted as $T_z\mathcal M$, the exponential map is denoted by $\exp_z$, and $r_{\mathrm{inj}}>0$
is the injectivity radius. Unless otherwise specified, all $C^r(\mathcal M)$ norms are defined with respect to the reference metric $\rg$. More specifically, for $f\in C^r(\mathcal M)$, define \vspace*{-5pt}
\begin{equation}\label{eq_norm}
\small \|f\|_{C^r(\mathcal M)}
:=
\sum_{k=0}^{r}
\sup_{z\in\mathcal M}
\left\|\nabla_{\rg}^{\,k}f(z)\right\|_{\rg},\vspace*{-3pt}
\end{equation}
where $\nabla_{\rg}^{\,k}f$ denotes the $k$-th covariant derivative with respect to the reference metric $\rg.$
Recall Assumption~\ref{assu_model}. For each batch $1\le j\le\mathsf K$, let $\rg_j$ denote the metric on $\mathcal M$ induced by the embedding $\iota_j$; that is, for any $z\in\mathcal M$ and tangent vectors $v,w\in T_z\mathcal M$, we have \vspace*{-2pt}
\begin{equation}\label{eq_bracketdefinition}
\small (\rg_j)_z(v,w)
:=
\left\langle \rd\iota_j(z)v,\ \rd\iota_j(z)w\right\rangle_{\mathbb R^p}, \vspace*{-2pt}
\end{equation}
where $\rd\iota_j(z):T_z\mathcal M\to\mathbb R^p$ is the differential of $\iota_j$ at $z$, and $\langle\cdot,\cdot\rangle_{\mathbb R^p}$ denotes the Euclidean inner product. With these notations, we can rewrite (\ref{ew_densitydefinition}) and (\ref{relationship between sampling functions}) as \vspace*{-5pt}
\begin{equation}\label{eq_gs_induced_geometry}
\small  \rJ_j:=\frac{\rd V_j}{\rd V}, \ \ \theta_j:=\frac{\varrho_j}{\rJ_j}, \vspace*{-3pt}
\end{equation}
where $\rd V_j$ is the Riemannian volume of $(\mathcal M,\rg_j)$.  Thus $\varrho_j$ is the sampling density relative to $\rd V$, whereas
$\theta_j$ is the density relative to $\rd V_j$. In a $\rg$-orthonormal basis $\{e_a\}_{a=1}^d$ of $T_z\mathcal M$,
$\rJ_j(z)=\det[\langle \rd\iota_j(e_a),\rd\iota_j(e_b)\rangle]_{a,b}^{1/2}$.
We use $\nabla_j$, $\Delta_j$, and $\langle\cdot,\cdot\rangle_j$ for the corresponding objects associated with $\rg_j$. In general, $\rg_j$ and its associated quantities are different from those of $\rg.$ If $\iota_j$ is an isometric embedding of $(\mathcal M,\rg)$, then $\rg_j=\rg$, $\rJ_j=1$,
$\theta_j=\varrho_j$, and $\Delta_j=\Delta$.
Let $\Second_j$ and $\mathsf{s}_j$ be the second fundamental form of $\iota_j(\mathcal M)$ and the scalar curvature of $\rg_j$, respectively. The  traces and norms of $\Second_j$ are taken in a $\rg_j$-orthonormal tangent frame, using the Euclidean inner product in the normal space. With the above convention,  we define \vspace*{-3pt}
\begin{equation}\label{eq_gs_curvature}
\small w_j:=\frac{\mathsf{s}_j}{3}
 -\frac{1}{12}\left(
     \|\operatorname{tr}\Second_j\|_2^2
     +2\|\Second_j\|_\rF^2\right). \vspace*{-3pt}
\end{equation}
With this sign convention, $-w_j$ appears in the within-batch kernel expansion that uses the positive argument $\|\iota_j(z)-\iota_j(z')\|_2^2/\epsilon$ (cf. \eqref{eq_a2_zero_offset_induced}).

The following assumption specifies the regularity conditions on the batch-specific embeddings and sampling densities, which characterize geometric distortions and distribution shifts, respectively as in Figure \ref{fig:inclu}.

\vspace*{-5pt}
\begin{assu}[Geometric regularity]
\label{assu_gs_regularity}
For the embeddings $\iota_j:\mathcal M\to\mathbb R^p$ in Assumption \ref{assu_model}, there are universal constants
$0<c_\iota\le C_\iota<\infty$ and $\tau_0>0$ such that, for every
$1 \leq j \leq \sK$, $z,z'\in\mathcal M$, and $v\in T_z\mathcal M$, \vspace*{-1pt}
\begin{equation}\label{eq_gs_regular_embeddings}
 \small \|\iota_j(z)-\iota_j(z')\|_2\ge c_\iota \rd_g(z,z'),
 \qquad \|\rd\iota_j(v)\|_2\le C_\iota\|v\|_\rg,
 \qquad \operatorname{reach}(\iota_j(\mathcal M))\ge\tau_0.
\end{equation}
Recall (\ref{eq_norm}). The densities in Assumption \ref{assu_density} satisfy $\varrho_j\in C^4(\mathcal M)$ and for some fixed $C_\varrho<\infty$ \vspace*{-13pt}
\begin{equation}\label{eq_gs_regular_densities}
\small \max_{1\le j\le\mathsf K}
            \|\varrho_j\|_{C^4(\mathcal M)}\le C_\varrho.
\end{equation} \vspace*{-5pt}
\end{assu}

\begin{rem} \vspace*{-12pt}
This assumption allows the batches to have different geometries and sampling distributions, while excluding excessively distorted or irregular configurations. First, the first two inequalities in (\ref{eq_gs_regular_embeddings}) control how {geometric distortion depends on the embedding}. The lower bound \cite[Proposition~6.1]{Niyogi2008Homology} ensures that points far apart on the latent manifold cannot become arbitrarily close in the observed representation, while the upper bound on $\rd\iota_j$ prevents excessive stretching. These conditions do not require $\iota_j$ to preserve distances exactly, {modeling batch-specific geometric distortions}. They also give that 
$c_\iota^{2}\rg\preceq \rg_j\preceq C_\iota^{2}\rg$ and $c_\iota^d\le \rJ_j\le C_\iota^d.$
Second,  the reach condition ensures that every ambient point at distance less than $\tau_0$ from $\iota_j(\mathcal M)$ has a unique nearest point on that embedded manifold \cite{Federer1959Curvature}, and it bounds the second fundamental form, $\|\Second_j(v,v)\|_2\le\|v\|_2^2/\tau_0$ \cite[Proposition 6.1]{Niyogi2008Homology}. Geometrically, 
{the reach of a manifold measures how far you can move away from the manifold before nearest-point projection ceases to be unique, and} the assumption prevents excessively sharp bending and distant portions of the manifold from approaching each other too closely. 
Third, the $C^4$ bound for the density function  controls how rapidly the densities vary and provides the derivative bounds needed for the bias expansion.
\end{rem}

\vspace*{-5pt}

Since MAMBA relies on cross-batch affinities, we next impose regularity conditions governing {the distortion among them}. 
Recall the kernel in (\ref{eq_ijkernel}).  For $i\ne j$ and  $z, z' \in\mathcal M$, denote { \vspace*{-15pt}
\begin{equation}\label{eq_gs_cross_distance}
{\small  D^{ij}_{z}(z'):=\|\iota_i(z)-\iota_j(z')\|_2^2,
 \qquad
 \widetilde K^{ij}(z,z')
 :=K\!\left(D_{z}^{ij}(z')/\epsilon_{ij}\right).} \vspace*{-2pt}
\end{equation}}
{In general, $\iota_i(z)$  need not lie on $\iota_j(\mathcal{M})$ and may live on the normal direction of $\iota_j(z')$. To quantify this relationship,}
at points $z$ where $D^{ij}_{z}$ has a unique global minimizer, we define \vspace*{-2pt}
{
\begin{equation}\label{eq_gs_nearest_geometry}
 \bar z^{ij}(z):=\operatorname*{arg\,min}_{z'\in\mathcal M}D^{ij}_{z}(z')\in \mathcal{M}. \vspace*{-3pt}
\end{equation} 
Thus, $\iota_j(\bar z^{ij}(z))$ is the point on
$\iota_j(\mathcal{M})$ closest to $\iota_i(z)$.
The latent point $\bar z^{ij}(z)$ need not coincide with $z$. Moreover, the displacement
$\iota_i(z)-\iota_j(\bar z^{ij}(z))$
is normal to $\iota_j(\mathcal{M})$ at
$\iota_j(\bar z^{ij}(z)).$} {We choose $\mathrm{g}$-normal coordinates $\bm{\xi}$ centered at
$\bar z^{ij}(z)$ and express the squared-distance function in these
coordinates as \vspace*{-3pt}
\begin{equation}\label{eq_operatorij}
{\small \mathcal{D}_z^{ij}(\bm{\xi})
:=
D_z^{ij}\!\left(\exp_{\bar z^{ij}(z)}\bm{\xi}\right).} \vspace*{-3pt}
\end{equation}
Furthermore, for $a_1,\ldots,a_4\in\{1,\ldots,d\},$  we define $H^{ij}(z)=(H^{ij}_{a_1a_2}(z)), \ E^{ij}(z)=(E^{ij}_{a_1a_2a_3}(z))$ and $G^{ij}(z)=(G^{ij}_{a_1a_2a_3a_4}(z))$ as follows \vspace*{-3pt}
%
%
%
%
%
\begin{equation}\label{eq_gs_distance_coefficients}
\small H^{ij}_{a_1a_2}(z):=\frac12\partial_{a_1,a_2}\mathcal D^{ij}_z(0), \
E^{ij}_{a_1a_2a_3}(z):=\frac12\partial_{a_1,a_2,a_3}\mathcal D^{ij}_z(0), \
G^{ij}_{a_1a_2a_3a_4}(z):=\frac12\partial_{a_1,a_2,a_3,a_4}\mathcal D^{ij}_z(0)\,, \vspace*{-3pt}
\end{equation}
where all derivatives are evaluated at $\bm\xi=0$, corresponding to the nearest point $\bar z^{ij}(z)$. These coefficients describe the quadratic, cubic, and quartic
terms of the squared-distance function near its minimum.} 

\vspace*{-8pt}

%
%
%
\begin{assu}[Cross-batch localization]
\label{assu_gs_localization}
For every pair of distinct batches $1\le i\ne j\le\sK$ and every $z\in\mathcal M$, assume that $D^{ij}_{z}$ has a unique global minimizer $\bar z^{ij}(z)$ and that $\mathsf{c}_1\mathbf I_d\preceq H^{ij}(z)\preceq\mathsf{c}_2\mathbf I_d,$
where $0<\mathsf{c}_1\le\mathsf{c}_2<\infty$ are constants independent of $i,j,z$.

Let $\mathcal B_R(0):=\{\bm v\in\mathbb R^d:\|\bm v\|_2<R\}$ be the open Euclidean ball of radius $R$ centered at the origin. For some fixed $R>0$, there exists a $C^5$ coordinate map $\Phi \equiv \Phi^{ij}_{z}: \mathcal B_R(0)\to U\subset \mathcal{M}$, which is a diffeomorphism onto a neighborhood $U$ of $\bar z\equiv\bar z^{ij}(z)$, such that \vspace*{-2pt}
\begin{equation}\label{eq_gs_morse_localization}
\Phi(0)=\bar z,
\quad
D^{ij}_{z}(\Phi(\bm v))
=\|\bm v\|_2^2+{D^{ij}_{z}(\bar z^{ij}(z))},
\quad \bm v\in\mathcal B_R(0). \vspace*{-2pt}
\end{equation}
In the coordinates, the squared-distance function has a quadratic form around its minimizer.

Moreover, for some fixed $c_0>0$, $D^{ij}_{z}(z')\ge {D^{ij}_{z}(\bar z^{ij}(z))}
+c_0$ for all $z'\in\mathcal M\setminus U. $
This inequality separates the minimum from the values outside $U$. Each neighborhood $U$ is contained in the $\rg$-normal coordinate neighborhood of radius $r_{\mathrm{inj}}/2$ centered at $\bar z$. Moreover, the chart read in normal coordinates, $\widehat\Phi:=\exp_{\bar z}^{-1}\circ\Phi$, satisfies $\|\widehat\Phi\|_{C^5(\mathcal{B}_R(0))}\le L$. The constants $R$, $c_0$, and $L$ are independent of $i,j,z$.
\end{assu}

\vspace*{-17pt}
\begin{rem}
Assumption \ref{assu_gs_localization} describes a regular nearest-point configuration between batches. First, {when we compare the $i$-th and $j$-th batches,} the unique minimizer $\bar z^{ij}(z)$ means that the source point $\iota_i(z)$ has exactly one closest point on the target manifold $\iota_j(\mathcal M)$. This closest point need not correspond to the same latent location $z$. The bounds on $H^{ij}(z)$, which is one-half of the Hessian of the squared-distance function at its minimum, ensure that the minimum is neither flat nor excessively sharp: the squared distance increases at a controlled quadratic rate in every local direction. Second, the coordinate map $\Phi$ in (\ref{eq_gs_morse_localization}) expresses this local behavior in a particularly simple form. In these coordinates, the squared distance equals its minimum value ${D^{ij}_{z}(\bar z^{ij}(z))}$ plus $\|\bm v\|_2^2$. This does not require the manifold to be flat or the embeddings to be linear; the coordinate transformation absorbs the local nonlinear geometry.  


We point out these conditions are relatively mild in a regular nearest-point regime. 
Here is a typical example that these conditions hold. When the source point $\iota_i(z)$ stays in a tubular neighborhood of the target manifold $\iota_j(\mathcal M)$ whose tubular radius is uniformly smaller than its reach, the uniqueness of nearest-point projection is guaranteed. Under the preceding geometric regularity conditions in Assumption \ref{assu_gs_regularity}, the unique minimum is nondegenerate in the sense that the Hessian
of the squared-distance function
$f_{\iota_i(z)}(y):=\frac{1}{2}\|y-\iota_i(z)\|_2^2$,
restricted to $\iota_j(\mathcal{M})$, is positive definite at
$\iota_j(\bar z^{ij}(z))$.
Since $D_z^{ij}(z')=2f_{\iota_i(z)}(\iota_j(z'))$,
the Morse lemma~\cite{Milnor1963Morse} guarantees the existence of local
coordinates in which $D_z^{ij}$ takes the quadratic form
in \eqref{eq_gs_morse_localization}.
To illustrate the above discussion, we present a concrete example with $\mathcal{M}=S^1$ in Remark~\ref{rem_assu43} and Figure~\ref{fig:cross_batch_localization} of the supplement.
\end{rem}

%

\subsection{Bias analysis} \vspace*{-4pt}
In this section, we analyze the bias of the population operator introduced in Definition~\ref{defn_HCDM}. We begin by specifying the regularity conditions on the kernel function which are commonly used in manifold learning \cite{coifman2006diffusion,singer2017spectral,LinYao2021Manifold}.  

\vspace*{-4pt} 
\begin{assu}\label{assum_main}
Assume that $K\in C^3([0,\infty))$ is strictly positive and that $K(0),K(1)\ge c_K$ for some constant $c_K>0$. Moreover, suppose that there exist constants $C_K>1,\beta>0$
\begin{equation}\label{eq_gs_kernel_conditions}
\small |K(t)|+|K'(t)|\le C_K e^{-\beta t},
\qquad t\ge0,
\end{equation}
and for some constant $\alpha>0$, and all $t, u\geq 0,$ $K(t+u) \leq C_K e^{-\alpha u} K(t).$ For $r\in\mathbb N$, $l\in\mathbb N\cup\{0\}$, and $k\in\{0,1,2,3\}$, define the kernel moments \vspace*{-3pt}
\begin{equation}\label{eq_standardmoment}
\small \mu_{r,l}^{(k)}
:=
\int_{\mathbb R^d}
\|\bm w\|_2^l
\left.
\frac{\mathrm d^k}{\mathrm dt^k}\bigl(K(t)^r\bigr)
\right|_{t=\|\bm w\|_2^2}
\,\mathrm d\bm w, \vspace*{-3pt}
\end{equation}
whenever the integral is absolutely convergent. Assume that $K$ is normalized so that $\mu_{1,0}^{(0)}=1$.
\end{assu}

\vspace*{-3pt}

The commonly used Gaussian-type kernel $K(x)=\pi^{-d/2}e^{-x}, x\geq0,$ {or exponentially decaying kernel,} satisfies this assumption. For $z\in\mathcal{M}$ and $1\leq i,j\leq\mathsf{K}$, we describe the geometric distortion between batches $i$ and $j$ through the pointwise displacement vector
$\ub_{ij}(z)$ in (\ref{eq_geometricdistribtionmath}).
The following two theorems characterize the behavior of the operators under different levels of geometric distortion. 

Throughout this section, we use the superscript $ij$ for geometric quantities derived from the cross-batch squared-distance function $D_z^{ij}$, and the subscript $ij$ for the remaining quantities associated with the batch pair $(i,j)$.


\subsubsection{Weak-distortion regime} \vspace*{-3pt}
We begin with the weak-distortion regime, in which $\mathbf{u}_{ij}(z)$ is small in terms of the following quantities \vspace*{-3pt}
\begin{equation}\label{eq:np-z-offset}
 \small \mathfrak{d}_{ij}(z):=\norm{\ub_{ij}(z)}_2, \ \ \mathfrak{p}_{ij}(z):=\min\left\{1,
           \mathfrak{d}_{ij}(z)+\frac{\mathfrak{d}_{ij}(z)^2}{\epsilon_{ij}}\right\}. \vspace*{-3pt}
\end{equation}

\begin{thm}[Weak geometric distortion]\label{thm_bias_hmvl}
Suppose Assumptions \ref{assu_model}, \ref{assu_density}, \ref{assu_sampling}, \ref{assu_gs_regularity}, \ref{assu_gs_localization}, and \ref{assum_main} hold.  For a collection of functions $(f_1,f_2,\cdots,f_\sK)\in C^4(\iota_1(\mathcal{M}))\otimes C^4(\iota_2(\mathcal{M}))\otimes\cdots\otimes C^4(\iota_\sK(\mathcal{M}))$, define $\widetilde{\fb}:=(\widetilde{f}_1,\ldots,\widetilde{f}_\sK)\in [C^4(\mathcal{M})]^{\otimes \sK}$ (see \eqref{eq_reduceiotatoM}). Recall the normalized sampling density $\theta_j$ in (\ref{eq_gs_induced_geometry}). For $1 \leq i \leq \sK,$ we define \vspace*{-5pt}
\begin{equation}\label{eq_barwidetildefi}
\small \overline{\widetilde{f}_i}(z):=\sum_{j \neq i} \varpi_{ij}(z)\widetilde{f}_j(z), \  \ \text{where} \ \ \varpi_{ij}(z):=\frac{ \epsilon_{ij}^{d/2}\,\theta_j(z)}{\sum_{k \neq i} \epsilon_{ik}^{d/2}\,\theta_k(z)}. \vspace*{-3pt}   
\end{equation} 
When the bandwidths $\{\epsilon_{ij}\}_{j\neq i}$ are sufficiently small,  we have for all $z\in \mathcal{M}$, \vspace*{-3pt}
\begin{equation}\label{biashmvl}
\small [\Pi \widetilde \fb]_i(z)
 =\overline{\widetilde{f}_i}(z)+\frac{\mu^{(0)}_{1,2}}{2d}
\sum_{j\ne i}\varpi_{ij}(z)\epsilon_{ij}
\mathcal B_{ij}[\widetilde{\mathbf f}](z)
      +\mathrm{O} \left( \sum_{j\ne i}\varpi_{ij}(z)
                    \bigl(\epsilon_{ij}^2+\mathfrak{p}_{ij}(z)\bigr) \right), \vspace*{-3pt}
\end{equation}
where we denote \vspace*{-3pt}
\begin{equation}\label{eq_BIJdefinition}
\small \mathcal B_{ij}[\widetilde{\mathbf f}](z)
:=
\Delta_j\widetilde f_j(z)
+2\left\langle
\nabla_j\widetilde f_j(z),
\nabla_j\log \theta_j(z)
\right\rangle_j+\bigl(\widetilde f_j(z)-\overline{\widetilde{f}_i}(z)\bigr)
\left(
\frac{\Delta_j \theta_j(z)}
{\theta_j(z)}
-w_j(z)
\right)\,, \vspace*{-3pt}
\end{equation}
$w_j(z)$ is defined in (\ref{eq_gs_curvature}), $\Pi$ is defined in Definition \ref{defn_HCDM}, and $\left \langle \cdot, \cdot \right \rangle_j$ is defined in (\ref{eq_bracketdefinition}). 
\end{thm}  

\vspace*{-3pt}

Theorem~\ref{thm_bias_hmvl} provides a population-level description of integration and alignment under the weak geometric distortion when $\mathfrak{p}_{ij}(z)$ is sufficiently small uniformly. 
As the bandwidths tend to zero {by assumption}, a sufficient condition for the error bound in \eqref{biashmvl} to {converge to $0$} is $\sum_{j\ne i}\varpi_{ij}(z)\mathfrak{p}_{ij}(z)\to0$. This condition requires the geometric distortion, quantified by $\mathfrak{p}_{ij}(z)$, to vanish in the weighted-average sense determined by the consensus weights $\varpi_{ij}(z)$. 
For example, when the bandwidths satisfy $\epsilon_{ij}\asymp\epsilon$ and the distortion terms obey $\mathfrak{p}_{ij}(z)=\mathrm{O}(\epsilon^2)$ uniformly over $j\ne i$, the remainder in \eqref{biashmvl} reduces to $\mathrm{O}(\epsilon^2)$, matching the usual squared-bandwidth error. 
To further understand how small the geometric distortion needs to be
relative to the bandwidth, suppose that $\epsilon_{ij}\asymp\epsilon$
for all $j\neq i$. By (\ref{eq:np-z-offset}), if
$\mathfrak{d}_{ij}(z)=\mathrm{o}(\sqrt{\epsilon})$ uniformly over $j\neq i$,
then the remainder in \eqref{biashmvl} is $\mathrm{o}(1)$.
Under the stronger condition that
$\mathfrak{d}_{ij}(z)=\mathrm{o}(\epsilon)$ uniformly over $j\neq i$,
the remainder is $\mathrm{o}(\epsilon)$, allowing us to distinguish the
first-order correction from the remainder.
%
%

The zeroth-order term $\overline{\widetilde f_i}$ in (\ref{eq_barwidetildefi}) is a weighted average of the pulled-back functions {expressed on the common latent manifold $\mathcal M$ via pullbacks from batches} other than $i$, with weights proportional to $\epsilon_{ij}^{d/2}\theta_j(z)$ 
incorporating the bandwidths and the sampling densities relative to the batch-specific induced volumes. 
Since $\overline{\widetilde f_i}$ represents a source-specific consensus target formed from the remaining batches, rather than a prescribed reference batch, this interpretation also makes clear that the consensus need not coincide with any individual batch-specific function.

The first-order coefficient $\mathcal B_{ij}$ in (\ref{eq_BIJdefinition}) is composed of three contributions: intrinsic diffusion through $\Delta_j\widetilde f_j$, sampling-density drift through $2\langle\nabla_j\widetilde f_j,\nabla_j\log \theta_j\rangle_j$, and a density-curvature contribution multiplied by the discrepancy $\widetilde f_j-\overline{\widetilde f_i}$. These terms describe {how the proposed algorithm is impacted by both geometric distortion} and batch heterogeneity. 

\vspace*{-4pt}

\begin{rem}
In the two-batch case, taking $i=1$ gives $\varpi_{12}=1$ in \eqref{eq_barwidetildefi} and $\overline{\widetilde f_1}=\widetilde f_2$. Consequently, the discrepancy-dependent term in \eqref{eq_BIJdefinition} vanishes identically. The remaining differential expression is $\Delta_2\widetilde f_2+2\langle\nabla_2\widetilde f_2,\nabla_2\log \theta_2\rangle_2$. This is the classical density-biased diffusion-map generator associated with the target batch~\cite{coifman2006diffusion}, up to the kernel-dependent multiplicative constant. Thus, the source row for batch~1 averages function values from batch~2. 
\end{rem}

\vspace*{-14pt}

\begin{rem}  
{We shall emphasize that} eliminating geometric distortion does not by itself eliminate all batch effects.
In the absence of geometric distortion, namely when $\iota_1=\cdots=\iota_{\mathsf K}=\iota$, we have $\mathbf u_{ij}\equiv0$ and $\mathfrak{p}_{ij}\equiv0$ for every pair of batches. Consequently, the distortion contribution disappears, and the remainder reduces to $\mathrm{O}(\sum_{j\ne i}\varpi_{ij}(z)\epsilon_{ij}^2)$. Although all batches then share the same induced geometry, the induced-volume densities $\theta_j$ in \eqref{eq_gs_induced_geometry} may still differ. The consensus therefore remains density-weighted, and sampling heterogeneity can still influence the density-drift and discrepancy-dependent terms. If, in addition, 
{$\iota$ is an isometric embedding, i.e. $\mathrm{g}_j \equiv \mathrm{g}$ (so that $\mathrm{J}_j \equiv 1$)}, and $\varrho_j\equiv\varrho$, $\widetilde f_j\equiv\widetilde f$, and $\epsilon_{ij}\equiv\epsilon$ for all distinct batches, then $\theta_j=\varrho$, $\varpi_{ij}=1/(\mathsf K-1)$, and $\overline{\widetilde f_i}=\widetilde f$. Consequently, the discrepancy term in \eqref{eq_BIJdefinition} vanishes, and \eqref{biashmvl} reduces to \vspace{-3pt}
\[
\small [\Pi\widetilde \fb]_i(z)
=
\widetilde f(z)
+
\epsilon\frac{\mu_{1,2}^{(0)}}{2d}
\left(
\Delta\widetilde f
+
2\langle\nabla\widetilde f,\nabla\log\varrho\rangle_{\rg}
\right)(z)
+
\mathrm{O}(\epsilon^2).
\]
This is the classical density-biased diffusion-map expansion corresponding to the $\alpha=0$ normalization; see \cite[Theorem~2 and Section~3.2]{coifman2006diffusion}. If $\varrho$ is {further assumed to be constant (that is, the sampling is uniform)}, the density-drift term also vanishes, leaving the Laplace-Beltrami operator as the dominant {second-order} term.


\end{rem}

\vspace*{-18pt}
\subsubsection{General-distortion regime}
The preceding analysis gives a $z$-centered expansion whose accuracy depends on the size of the geometric distortion in (\ref{eq:np-z-offset}). We now turn to general geometric distortions without requiring the batch embeddings to be close. Under the cross-batch localization assumptions in Assumption \ref{assu_gs_localization}, the kernel affinities concentrate around the nearest point $\bar z^{ij}(z)$ as in (\ref{eq_gs_nearest_geometry}), which need not coincide with the source latent point $z$. Consequently, both the consensus target and the differential correction must account explicitly for the nearest-point geometry of each batch pair. We prepare some notations. For the kernel in Assumption \ref{assum_main}, for $r\ge0$ and $t\ge0$, define
\begin{equation}\label{eq_gs_shifted_moments}
\small  m_r(t):=\int_{\mathbb R^d}\|\bm w\|_2^r                K(t+\|\bm w\|_2^2)\,\mathrm{d}\bm w,
 \quad m_r(0)=\mu^{(0)}_{1,r}.
\end{equation}
In particular, $m_0(0)=\mu^{(0)}_{1,0}=1$ and
$m_2(0)=\mu^{(0)}_{1,2}$. Recall (\ref{eq_gs_nearest_geometry}). For $1 \leq i \neq j \leq \sK,$ we denote { \vspace*{-12pt}
\begin{equation}\label{eq_sijnotation}
 \sks_{ij}(z):={D^{ij}_{z}(\bar z^{ij}(z))} /\epsilon_{ij}\,, \vspace*{-3pt}
\end{equation} }
{which captures how the geometric distortion between the $i$-th and $j$-th batches  is perceived by the kernel integration.} Recall $H^{ij}(z)$ in (\ref{eq_gs_distance_coefficients}) and denote $Q^{ij}(z)=H^{ij}(z)^{-1}$.

We denote by $V^{ij}(z)$ the geometric correction determined
by the local behavior of the squared-distance function around
$\bar z^{ij}(z)$ and the curvature of the reference metric
$\mathrm{g}$. Its explicit expression in terms of $Q^{ij}(z)$,
$E^{ij}(z)$, $G^{ij}(z)$ and the Ricci tensor is given
in \eqref{eq_Vdef} of the supplement. Furthermore, for $F\in C^2(\mathcal{M})$, we define the
second-order differential operator $\mathcal{L}_z^{ij}$,
which contains no zeroth-order term, by {\vspace*{-3pt}
\begin{equation}\label{eq_differential}
\small \begin{split}
[\mathcal L^{ij}_{z}F](\bar{z}^{ij}(z))
:={}&
\sum_{a_1,a_2=1}^{d}
Q^{ij}_{a_1a_2}(z)\,
\partial_{a_1,a_2}F(\bar{z}^{ij}(z))-\!\!\!
\sum_{a_1,a_2,a_3,a_4=1}^{d} \!\!\!
Q^{ij}_{a_1a_2}(z)Q^{ij}_{a_3a_4}(z)E^{ij}_{a_2a_3a_4}(z)\,
\partial_{a_1}F(\bar{z}^{ij}(z)).
\end{split}
\end{equation}}
Here $\partial_a:=\partial/\partial\xi_a$ in the $\mathrm{g}$-normal coordinates at $\bar z^{ij}(z)$, that is, $\partial_aF(\bar z^{ij}(z)):=\partial_{\xi_a}(F\circ\exp_{\bar z^{ij}(z)})(0)$. We write $\langle\nabla F,Q^{ij}(z)\nabla F'\rangle_{\mathrm g}:=\sum_{a_1,a_2}Q^{ij}_{a_1a_2}(z)\partial_{a_1}F\,\partial_{a_2}F'$ at $\bar z^{ij}(z)$.

{
Recall (\ref{eq_sijnotation}), (\ref{eq_gs_shifted_moments}) and (\ref{eq_gs_distance_coefficients}). Denote \vspace*{-3pt}
\begin{equation}\label{eq_defnalpha}
 \small \alpha_{ij}(z)=\frac{m_0(\sks_{ij}(z))}{\sqrt{\det H^{ij}(z)}}\,.  \vspace*{-3pt}
\end{equation}
For a collection of functions $(f_1,f_2,\cdots,f_\sK)\in C^4(\iota_1(\mathcal{M}))\otimes \cdots \otimes C^4(\iota_\sK(\mathcal{M}))$,  define $\widetilde{\fb}:=(\widetilde{f}_1,\ldots,\widetilde{f}_\sK)$ (see \eqref{eq_reduceiotatoM}). In addition, for  $\bar{z}^{ij}(z)$ in (\ref{eq_gs_nearest_geometry}), we define \vspace*{-3pt}
\begin{equation}\label{eq_omeganear}
\small \varpi_{ij}^\near(z):=\frac{ \epsilon_{ij}^{d/2}\,\alpha_{ij}(z) \varrho_j(\bar{z}^{ij}(z))}{\sum_{k \neq i} \epsilon_{ik}^{d/2}\,\alpha_{ik}(z)\varrho_k(\bar{z}^{ik}(z))}, \vspace*{-3pt}
\end{equation}
and for $1 \leq i \leq \sK,$ \vspace*{-3pt}
\begin{equation}\label{eq_barwidetildefi2}
\small \widetilde{f}_i^{\near}(z):=\sum_{j \neq i} \varpi_{ij}^\near(z)\widetilde{f}_j(\bar{z}^{ij}(z)).   \vspace*{-3pt}
\end{equation} 
With (\ref{eq_differential}), we further define \vspace*{-3pt}
\begin{align}\label{eq_BIJdefinition2}
\small \mathcal{B}_{ij}^{\mathrm{near}}[\widetilde{\mathbf f}](z)
:={}&
\Bigg[
\mathcal{L}_z^{ij}\widetilde f_j
+2\left\langle
\nabla\widetilde f_j,
Q^{ij}(z)\nabla\log\varrho_j
\right\rangle_{\mathrm{g}}+
\left(\widetilde f_j-\widetilde f_i^{\mathrm{near}}(z)\right)
\left(
\frac{\mathcal{L}_z^{ij}\varrho_j}{\varrho_j}
+V^{ij}(z)
\right)
\Bigg]\bigl(\bar z^{ij}(z)\bigr). \vspace*{-3pt}
\end{align}
Here we use the superscript $\mathrm{near}$ to distinguish quantities
constructed using the nearest points $\bar z^{ij}(z)$ from their
$z$-centered counterparts in Theorem \ref{thm_bias_hmvl}.} 

%

\begin{thm}[General geometric distortion]\label{thm_bias_hmvl2}
Suppose Assumptions \ref{assu_model}, \ref{assu_density}, \ref{assu_sampling}, \ref{assu_gs_regularity}, \ref{assu_gs_localization}, and \ref{assum_main} hold.  For a collection of functions $(f_1,f_2,\cdots,f_\sK)\in C^4(\iota_1(\mathcal{M}))\otimes C^4(\iota_2(\mathcal{M}))\otimes\cdots\otimes C^4(\iota_\sK(\mathcal{M}))$,  define $\widetilde{\fb}:=(\widetilde{f}_1,\ldots,\widetilde{f}_\sK)\in [C^4(\mathcal{M})]^{\otimes \sK}$ (see \eqref{eq_reduceiotatoM}). When the bandwidths $\{\epsilon_{ij}\}_{j\neq i}$ are sufficiently small,  we have for all $z\in \mathcal{M}$, \vspace*{-3pt} 
\begin{equation}\label{eq:np-bias-theorem}
\small [\Pi\widetilde \fb]_i(z)
 =\widetilde f_i^{\near}(z)
 +\frac{1}{2d}\sum_{j\ne i} \varpi^\near_{ij}(z) \epsilon_{ij} \frac{m_2(\sks_{ij}(z))}{m_0(\sks_{ij}(z))} \mathcal B^\near_{ij}[\widetilde \fb](z)
 +\mathrm{O}  \left( \sum_{j\ne i}\varpi^\near_{ij}(z)\epsilon_{ij}^2 \right), \vspace*{-3pt}
\end{equation}
where $\widetilde{f}_i^{\near}(z)$ is defined in (\ref{eq_barwidetildefi2}) and $\mathcal{B}_{ij}^{\mathrm{near}}$ is defined in
\eqref{eq_BIJdefinition2}.
\end{thm}

Theorem~\ref{thm_bias_hmvl2} extends the population-level analysis of $\Pi$ {from the weak-distortion regime} to the general geometric distortion without requiring the batch embeddings to be close. Unlike the $z$-centered expansion in Theorem~\ref{thm_bias_hmvl}, this expansion is constructed around the nearest points $\bar z^{ij}(z)$ in (\ref{eq_gs_nearest_geometry}). Geometric distortion is therefore incorporated directly into the leading target and the local differential coefficients, rather than appearing through the additional remainder $\mathfrak{p}_{ij}(z)$ as in (\ref{biashmvl}). 

The zeroth-order term $\widetilde f_i^{\mathrm{near}}(z)$ is a {\em source-specific} consensus of the target-batch values $\widetilde f_j(\bar z^{ij}(z))$.  Its weights combine the bandwidth $\epsilon_{ij}^{d/2}$, the sampling density $\varrho_j$ at the nearest point, and the geometric factor $\alpha_{ij}(z)=m_0(\sks_{ij}(z))/\sqrt{\det H^{ij}(z)}$ in (\ref{eq_defnalpha}), where $m_0(\sks_{ij}(z))$ incorporates the minimum cross-batch squared distance relative to the bandwidth via (\ref{eq_gs_shifted_moments}), whereas $(\det H^{ij}(z))^{-1/2}$ accounts for the local quadratic volume scaling around the nearest point. Thus, each target batch contributes according to both its local sampling distribution and its geometric relationship with the source point. 

{The expression $\mathcal{B}_{ij}^{\mathrm{near}}[\widetilde{\mathbf f}](z)$
in \eqref{eq_BIJdefinition2} has three contributions.
The operator $\mathcal{L}_z^{ij}$ describes local diffusion and
geometric drift, with second-order coefficient matrix
$Q^{ij}(z)=(H^{ij}(z))^{-1}$.
The cross-gradient term gives additional drift due to variation
in the sampling density $\varrho_j$.
The last term is proportional to
$\widetilde f_j(\bar z^{ij}(z))
-{\widetilde f}_i^{\mathrm{near}}(z)$,
the difference between the value contributed by batch $j$
and the weighted average over the other batches.
Its coefficient depends on both $\varrho_j$ and
the geometry. This difference can arise from variation in
either the batch-specific functions or the nearest-point
locations at which they are evaluated.}


\vspace*{-8pt}

\begin{rem}
When geometric distortion is absent, namely $\iota_1=\cdots=\iota_{\mathsf K}$, we have $\bar z^{ij}(z)=z$, $\sks_{ij}(z)=0$, and $\sqrt{\det H^{ij}(z)}=\mathrm{J}_j(z)$. Together with $m_0(0)=1$ and $m_2(0)=\mu_{1,2}^{(0)}$, these identities imply $\varpi_{ij}^{\mathrm{near}}=\varpi_{ij}$ and $\widetilde f_i^{\mathrm{near}}=\overline{\widetilde f_i}$. {Moreover, when the embeddings coincide, the identity established in
\eqref{eq_a3_zero_offset_identity_proof} of the supplement implies that
$\mathcal{B}_{ij}^{\mathrm{near}}[\widetilde{\mathbf f}](z)
=\mathcal{B}_{ij}[\widetilde{\mathbf f}](z)$,
where $\mathcal{B}_{ij}$ is defined in \eqref{eq_BIJdefinition}.} Thus, \eqref{eq:np-bias-theorem} reduces exactly to
\eqref{biashmvl}, without requiring identical sampling densities
or batch-specific functions.

For nonzero but small distortion, recentering of the nearest-point quantities at $z$ introduces an additional error controlled by $\sum_{j\ne i}\varpi_{ij}(z)\mathfrak p_{ij}(z)$, yielding the remainder $\mathrm{O}(\sum_{j\ne i}\varpi_{ij}(z)(\epsilon_{ij}^2+\mathfrak p_{ij}(z)))$ in Theorem~\ref{thm_bias_hmvl}. In particular, if $\epsilon_{ij}\asymp\epsilon$ and $\mathfrak p_{ij}(z)=\mathrm{O}(\epsilon^2)$ uniformly over the relevant batch pairs, the two expansions agree up to $\mathrm{O}(\epsilon^2)$. This distinguishes exact coincidence at zero distortion from a controlled approximation under small distortion, whose accuracy depends on the displacement relative to the bandwidth.
\end{rem}

\vspace*{-15pt}
 
\begin{rem}\label{rmk_411belowbelow}
In the two-batch case $\mathsf K=2$, take $i=1$. We have $\varpi_{12}^{\mathrm{near}}=1$ and $\widetilde f_1^{\mathrm{near}}(z)=\widetilde f_2(\bar z^{12}(z))$. Consequently, the discrepancy-dependent term in $\mathcal B_{12}^{\mathrm{near}}$ vanishes identically, without requiring identical batch-specific functions or sampling densities. Writing $\bar z=\bar z^{12}(z)$ and $Q=H^{12}(z)^{-1}$, Theorem~\ref{thm_bias_hmvl2} reduces to \vspace*{-3pt}
\[
\small [\Pi\widetilde{\mathbf f}]_1(z)
=
\widetilde f_2(\bar z)
+
\frac{\epsilon_{12}m_2(\sks_{12}(z))}
     {2d\,m_0(\sks_{12}(z))}
\left[
\mathcal{L}_z^{12}\widetilde f_2
+
2\left\langle
\nabla\widetilde f_2,
Q\nabla\log\varrho_2
\right\rangle_{\mathrm{g}}
\right](\bar z)
+
\rO(\epsilon_{12}^2). \vspace*{-3pt}
\]
{
Thus, the leading term is $\widetilde f_2(\bar z)$
rather than $\widetilde f_2(z)$.
The discrepancy term vanishes, but the differential correction
still depends on the cross-batch geometry through
$\mathcal{L}_z^{12}$ and $Q$.
In particular, the expression in brackets need not coincide with
$\Delta_2\widetilde f_2
+2\langle\nabla_2\widetilde f_2,\nabla_2\log\theta_2\rangle_2,$ 
the corresponding expression for a diffusion map constructed
from batch $2$ alone as in Theorem \ref{thm_bias_hmvl}.
The shifted moment ratio $m_2(\sks_{12}(z))/m_0(\sks_{12}(z))$
also affects the size of the correction.}

An important implication of Theorem~\ref{thm_bias_hmvl2}
is that large geometric distortion does not necessarily
prevent alignment at the population level. To see this,
consider the two concentric circles of radii $1$ and $\mathsf{r}$
in Section~\ref{sec_manifoldlearningsimu} below. For any $\mathsf{r}\geq 1$,
we have $D_\theta^{12}(\theta')
=(\mathsf{r}-1)^2+2\mathsf{r}\big(1-\cos(\theta-\theta')\big).$
Thus, although the distance between corresponding points
increases with $\mathsf{r}$, the nearest point on the other circle
always has the same angular coordinate, namely
$\bar z^{12}(\theta)=\theta$. Consequently, the leading
term in Theorem~\ref{thm_bias_hmvl2} preserves the latent
correspondence even when the two embeddings are far apart.
\end{rem}

\subsection{Variance analysis}\label{sec_ptcvarianceanalsyis}

Theorems~\ref{thm_bias_hmvl} and~\ref{thm_bias_hmvl2}
characterize cross-batch diffusion at the population level.
We now quantify the sampling error incurred when approximating
the population operator $\Pi$ by its empirical counterpart
constructed from clean observations. We investigate the effect
of high-dimensional noise in the next section.


Recall (\ref{eq_reduceiotatoM}). For $1 \leq \ell \leq \sK$ and  $1 \leq i \leq n_{\ell},$  denote  $\bm{f}_\ell \in \mathbb{R}^{n_\ell}$ so that $\bm{f}_\ell(i)=f_\ell(\xb_i^\ell).$ Recall $\sn$ in (\ref{eq_defnn}). We further define $\bm{f} \in \mathbb{R}^{\sn}$ that \vspace*{-3pt}
\begin{equation}\label{eq_longvector}
\small \bm{f}=(\bm{f}_1, \bm{f}_2, \cdots, \bm{f}_\sK)^*.  \vspace*{-3pt}
\end{equation}
We define $\mathcal{K}^{\clean}_0$ and $\mathcal{K}^{\clean}$ in the same way as (\ref{eq_largekernelmatrix}) and (\ref{eq_mathcalkprime}) but using the clean samples $\{\xb_i^{\ell}\},$ i.e., (\ref{eq_kernelaffinitymatrix}) is replaced by \vspace*{-3pt}
\begin{equation*}
\small \bK^{\clean, \ell_1, \ell_2}(i,j)=K\left(\|\xb_i^{\ell_1}-\xb_j^{\ell_2} \|_2^2/\epsilon_{\ell_1, \ell_2} \right). \vspace*{-3pt}
\end{equation*}
Similar to  (\ref{eq_nomralizedsetting}), we define \vspace*{-3pt} 
\begin{equation}\label{eq_Atitle}
\small \mathcal{A}^{\clean}=(\mathcal{D}^{\clean})^{-1} \mathcal{K}^{\clean}. \vspace*{-3pt}
\end{equation}

To prevent excessive concentration of the normalized shifted kernel profiles and simplify the finite-sample variance bound, we assume that there exists a constant $\mathsf{C}>0$, independent of $t$, such that \vspace*{-3pt}
\begin{equation}\label{eq_additional}
\small m_0(t)\geq \mathsf{C}K(t), \ t\geq0, \vspace*{-3pt}
\end{equation}
where {$K$ is the chosen kernel and} $m_0$ is defined in \eqref{eq_gs_shifted_moments}. For example, the normalized Gaussian kernel $K(x)=\pi^{-d/2}e^{-x}$, $x\geq0$, satisfies this condition, since $m_0(t)=e^{-t}=\pi^{d/2}K(t)$. 

\begin{thm}\label{thm_varianceanalysis}
Suppose the assumptions of Theorems  \ref{thm_bias_hmvl} and \ref{thm_bias_hmvl2} and  (\ref{eq_additional}) hold. For each $1\leq s\leq \sn$, let \vspace*{-3pt}
\begin{equation}\label{eq_sl}
\small l:=\max_{1 \leq j \leq \sK} \left\{j \Big|s-\sum_{k=1}^{j-1} n_k > 0\right\} \ \text{and} \  \ s'=s-\sum_{k=1}^{l-1} n_k,  \vspace*{-3pt}
\end{equation}
so that $\sum_{k=1}^{l-1} n_k +1 \leq s \leq  \sum_{k=1}^l n_k$ and $s$ corresponds to the $s'$-th sample in batch $l$.  For $\widetilde{\fb}\in [C^4(\mathcal{M})]^{\otimes^\sK}$ and $\bm{f}$ defined in (\ref{eq_longvector}), we denote 
\begin{equation*}
[\Pi \widetilde{\mathbf{f}}](s):=[\Pi \widetilde{\mathbf{f}} ]_{l}(\iota_l^{-1}(\xb_{s'}^l)).
\end{equation*}
Suppose that for all $1 \leq k \neq l \leq \sK$, the bandwidths $\epsilon_{k l} \equiv \epsilon_{k l}(n_{l})$ satisfy  \vspace*{-3pt}
\begin{equation}\label{eq_bandwidthbound}
\small \frac{\sqrt{\log \sn}}{n_{l}^{1/2}\epsilon_{k l}^{d/4}}=\oo(1) \ \ \text{and} \ \ \epsilon_{k l}=\oo(1). \vspace*{-3pt}
\end{equation}
Then, as $n_{1},\ldots,n_{\sK}\to \infty$, we have \vspace*{-3pt}
\begin{equation*}
  \small      [\mathcal{A}^{\clean}\bm{f}](s) = [\Pi \widetilde{\mathbf{f}}](s) + \OO_{\prec}\left(\sum_{ k \neq l } \frac{1}{n_k^{1/2} \epsilon_{k l}^{d/4}} \right), \vspace*{-3pt}
\end{equation*}
where $[\mathcal{A}^{\clean} \bm{f}](s)$ is the $s$-th entry of the vector $\mathcal{A}^{\clean}\bm{f}.$ 
\end{thm}

\vspace*{-3pt}
Theorem~\ref{thm_varianceanalysis} quantifies the sampling error in approximating
the population cross-batch diffusion operator. Combined with
Theorems~\ref{thm_bias_hmvl} and~\ref{thm_bias_hmvl2},
it provides finite-sample approximations to both the
$z$-centered and nearest-point expansions.
An important feature of Theorem~\ref{thm_varianceanalysis} is that the stochastic
error is governed by the effective local sample sizes
$n_k\epsilon_{k\ell}^{d/2}$. Under condition~\eqref{eq_additional},
the bound does not involve an additional factor of
$1/m_0(\mathfrak{s}_{\ell k})$, even when the cross-batch kernel
affinities are small. In particular, the batch embeddings
need not be close to one another. The bandwidth condition
ensures that the effective local sample sizes grow faster
than $\log n$, allowing uniform control over all sample rows. For more technical discussions, we refer to Remark \ref{hahahaha_supp} of the supplement. 


Finally, the error bound is additive over the target batches $k\ne l$, reflecting the construction of {$\mathcal{A}$.} 
Each term displays the sampling cost associated with the corresponding batch size and bandwidth. At comparable bandwidths, larger batches provide more stable estimates, whereas smaller batches contribute larger finite-sample fluctuations. Thus, it quantifies how the sample-size imbalance  enters the empirical analysis, even after batch-size normalization. 

\vspace*{-3pt}
\section{Robustness to high-dimensional noise}\label{sec_noisy}

In this section, we examine the impact of high-dimensional noise on our proposed algorithm under Assumption \ref{assu_noiseassumption}. 
To handle high-dimensional datasets, we further assume that for some positive constants $\gamma_i>0$,  $0 \leq i \leq \sK$, \vspace*{-12pt}
\begin{equation}\label{eq_dimensionone}
\small p \asymp n^{\gamma_0} \ \text{and} \ n_{i} \asymp n^{\gamma_i}, \ \text{where} \ n:=\min_{1 \leq \ell \leq \sK}\{n_{\ell}\}.  \vspace*{-3pt}
\end{equation} 
Condition~\eqref{eq_dimensionone} allows the ambient dimension and the batch sizes to grow at different rates. Since MAMBA relies exclusively on cross-batch affinities, we quantify the signal and noise strengths through the pairwise differences between observations from distinct batches. 

Recall Assumption \ref{assu_sampling}. For $1\leq \ell\neq\ell'\leq\sK$, we define the cross-batch signal strength as the expected squared distance between two independent clean observations \vspace*{-3pt}
\begin{equation}\label{eq_cross_signal_strength}
\small M_{\ell,\ell'}:=
\mathbb{E}\|\mathsf{X}_\ell-\mathsf{X}_{\ell'}\|_2^2. \vspace*{-3pt}
\end{equation}
Under Assumption~\ref{assu_noiseassumption}, the covariance matrix of the difference between the corresponding noise vectors is \vspace*{-3pt}
\begin{equation}\label{eq_matrixdefinition}
\small C_{\ell,\ell'}:=
\sigma_\ell^2\Sigma_\ell+\sigma_{\ell'}^2\Sigma_{\ell'}. \vspace*{-3pt}
\end{equation}
We therefore define the cross-batch signal-to-noise ratio (SNR) as \vspace*{-3pt}
\begin{equation}\label{eq_cross_SNR}
\small \SNR_{\ell,\ell'}:=
\frac{M_{\ell,\ell'}}{\mathrm{tr}(C_{\ell,\ell'})}, \vspace*{-3pt}
\end{equation}
where $\operatorname{tr}(\cdot)$ denotes the trace of a matrix.  Note that $M_{\ell,\ell'}$ accounts for both the variability within each batch and the difference between the batch means. In particular, we do not require the clean observations to be centered.

\vspace*{-3pt}
\subsection{Robustness of the proposed algorithm}\label{sec_robustnessofalgorithms}

We  turn to the noisy high-dimensional setting and investigate the robustness of the algorithm under the observation model
\eqref{eq_datamodel}. 
{Recall that in the clean setting in Section \ref{sec_clean}, the proposed algorithm  concentrates around its} population integration-and-alignment operator on the shared latent manifold. 
The central question is whether the integration-and-alignment mechanism
identified earlier remains stable when the pairwise distances used in the kernel construction are
perturbed by high-dimensional noise. In this section,  we examine the robustness of our proposed algorithm and show that, under a suitable signal-to-noise
condition and an appropriate bandwidth choice, the empirical transition operator constructed from the
noisy data remains close to its clean counterpart.

Recall that $\mathcal{A}^{\clean}$ in \eqref{eq_Atitle} is constructed from the clean point clouds,
whereas $\mathcal{A}$ in \eqref{eq_nomralizedsetting} is constructed from the noisy point clouds.  To characterize the global spatial scale of cross-batch comparisons, we introduce the following quantity, defined as the {\em largest mean squared distance} from a source point to the target batch \vspace*{-3pt}
\begin{equation}\label{eq_Ldefinition}
\small L_{\ell,\ell'}
:=
\sup_{z\in\mathcal M}
\mathbb E\left[
\left\|\iota_\ell(z)-\mathsf{X}_{\ell'}\right\|_2^2
\right],
\qquad 1\le\ell\ne\ell'\le\mathsf K. \vspace*{-3pt}
\end{equation}

\begin{thm}\label{thm_robustnesshmvl}
Suppose Assumptions \ref{assu_model}-- \ref{assu_noiseassumption} and (\ref{eq_dimensionone}) hold, and the kernel function $K(\cdot)$ is positive and convex, with $K$ and $K'$ bounded on $[0,\infty)$. Denote \vspace*{-3pt}
\begin{equation}\label{eq_Psidefinition}
\small \Psi:=\max_{\ell}   \sum_{1 \leq \ell' \neq \ell \leq \sK} \left( \frac{1}{\SNR_{\ell, \ell'}}+\frac{\sqrt{\|C_{\ell, \ell'}\|(L_{\ell,\ell'}+L_{\ell',\ell})}}{M_{\ell,\ell'}} \right). \vspace*{-3pt}
\end{equation}
Assume for some positive sequence $0<\sfc \equiv \sfc(n)<\infty,$ the deterministic bandwidths $\epsilon_{\ell,\ell'}=\epsilon_{\ell',\ell}$ satisfy \vspace*{-3pt}
\begin{equation}\label{eq_hahahahha}
\small \epsilon_{\ell, \ell'} \asymp  \sfc M_{\ell,\ell'}. \vspace*{-3pt}
\end{equation}
Moreover, for \vspace*{-3pt}
\begin{equation}\label{eq_kappandefinition}
\small \kappa_n:=
\min_{\substack{1\le\ell \neq \ell'\le\mathsf K}}
K\!\left(L_{\ell,\ell'}/\epsilon_{\ell,\ell'}\right), \vspace*{-3pt}
\end{equation}
we assume that for $n:=\min_{1\le\ell\le\mathsf K}n_\ell$ \vspace*{-3pt}
\begin{equation}\label{eq_conditionone}
\small \frac{\log n}{n\kappa_n}=\oo(1), \ \
\frac{\sqrt{\log n}\,\Psi}{\mathsf{c}\,\kappa_n}=\oo(1). \vspace*{-3pt}
\end{equation}
Then we have that the following statement holds true \vspace*{-3pt}
\begin{equation}\label{eq_parttwo}
\small \left\| \mathcal{A}^{\clean}-\mathcal{A} \right\| \prec  \frac{\Psi}{\kappa_n^{3/2} \sfc} \sqrt{\frac{\max_\ell n_\ell}{\min_\ell n_\ell}}. \vspace*{-3pt}
\end{equation}
\end{thm}

Theorem~\ref{thm_robustnesshmvl} quantifies the robustness of the transition matrix to heterogeneous, correlated high-dimensional noise. The result applies to a broad class of kernels, including the Gaussian kernel $K(x)=e^{-x}$ and inverse-polynomial kernels $K(x)=(1+x)^{-a}$ for $a>0$, without requiring the additional conditions in Assumption~\ref{assum_main}.

The error bound in \eqref{eq_parttwo} reveals how noise, cross-batch geometry, and sample-size imbalance jointly affect the robustness of MAMBA. In particular, the two terms in $\Psi$ capture different effects of noise. The first measures the total noise energy relative to the clean cross-batch signal, while the second captures the interaction between signal and noise, which depends on both the spectral norm of $C_{\ell,\ell'}$ and the cross-batch geometry. Furthermore, a larger $\kappa_n$ improves stability under row normalization, while more balanced batch sizes yield a tighter perturbation bound. For further discussion of the assumptions and bandwidth choice, we refer readers to Remarks \ref{rmk_5110} and \ref{rmk_511} of the supplement.

Finally, we point out that Theorem~\ref{thm_robustnesshmvl} establishes robustness at the operator level. Extending this guarantee to the spectral embedding requires additional conditions on spectral separation. We will pursue this direction in the future work.


\vspace*{-3pt}

\subsection{Effectiveness of the bandwidth selection algorithm}\label{sec_badnwidthselctionalgorithm}
Based on the results of Section \ref{sec_robustnessofalgorithms}, to efficiently apply our proposed procedure in Section \ref{sec_embeddingalgorithm}, one has to properly choose the bandwidths. Inspired by {the condition \eqref{eq_hahahahha} in} Theorem \ref{thm_robustnesshmvl}, we can choose \vspace*{-3pt}
\begin{equation}\label{eq_bandwidthone}
\small \epsilon_{\ell_1, \ell_2}=\sfc M_{\ell_1, \ell_2}, \vspace*{-3pt}
\end{equation}
where $\mathsf{c}=\mathsf{c}(n)>0$ satisfies \eqref{eq_conditionone}. 
Since the clean observations are unavailable, we cannot directly compute the cross-batch signal strength $M_{\ell_1,\ell_2}$. Instead, Algorithm~\ref{al_bandwidthselection} uses the empirical quantile of the observed cross-batch squared distances to determine the pair-specific bandwidth scale. In what follows, we show that this empirical quantile captures the correct signal scale and quantify its estimation error.
%
%
%
Recall Assumption \ref{assu_model}. Let $\rho_{\ell_1, \ell_2}$ be the density function of the clean point cloud for $\|\mathsf{X}_{\ell_1}-\mathsf{X}_{\ell_2}\|_2^2.$ For $\omega_{\ell_1, \ell_2} \in (0,1),$ we denote $\mathsf{q}(\omega_{\ell_1,\ell_2})$ according to \vspace*{-7pt}
%
\begin{equation*}
\small \int_0^{\mathsf{q}(\omega_{\ell_1, \ell_2})} \rho_{\ell_1, \ell_2}(x) \mathrm{d}x=\omega_{\ell_1, \ell_2}. \vspace*{-3pt}
\end{equation*}
If this equation has several solutions, $\mathsf{q}(\omega_{\ell_1,\ell_2})$ denotes the smallest one of them.

\begin{thm}\label{thm_bandwidth}
For any constant $\omega_{\ell_1, \ell_2} \in (0,1),$ under the assumptions of Theorem \ref{thm_robustnesshmvl}, suppose that $\rho_{\ell_1, \ell_2}(x)=\OO(M_{\ell_1, \ell_2}^{-1})$ for $x$ in a neighborhood between $0$ and $\OO(M_{\ell_1, \ell_2}),$ then \vspace*{-3pt}
\begin{equation}\label{eq_oneoneonebandwidth}
\small \mathsf{q}(\omega_{\ell_1, \ell_2}) \asymp   M_{\ell_1, \ell_2}. \vspace*{-3pt}
\end{equation}
Moreover, for  $h_{\ell_1, \ell_2}$ chosen according to (\ref{VMVL_bandwidth}), when $\rho_{\ell_1, \ell_2}(x)$ is uniformly bounded away from zero
in a fixed neighborhood of $\mathsf{q}(\omega_{\ell_1, \ell_2})$, we have that \vspace*{-3pt}
\begin{align}
\small \frac{h_{\ell_1,\ell_2}}{\mathsf{q}(\omega_{\ell_1,\ell_2})}
=1+\OO_{\prec}\Biggl(
&\frac{1}{\SNR_{\ell_1,\ell_2}}
+\frac{
\sqrt{
\left\|C_{\ell_1, \ell_2}\right\|
\bigl(L_{\ell_1,\ell_2}+L_{\ell_2,\ell_1}\bigr)
}
}{
M_{\ell_1, \ell_2}
}+
\frac{1}{M_{\ell_1, \ell_2}}
\left[
\frac{1}{\sqrt{n_{\ell_1}}}
+\frac{1}{\sqrt{n_{\ell_2}}}
\right]
\Biggr).
\label{eq_conclusiontwo} \vspace*{-3pt}
\end{align} 
\end{thm}

Theorem~\ref{thm_bandwidth} shows that the population quantile is of the same order as the clean cross-batch signal strength. Moreover, it quantifies how high-dimensional noise and finite-sample fluctuations affect its empirical estimate. 
Thus, when the relative estimation error is negligible, we can use the empirical quantile to determine the appropriate bandwidth scale without directly estimating the clean cross-batch signal strength $M_{\ell_1,\ell_2}$. The resulting bandwidths satisfy the scaling requirement of Theorem~\ref{thm_robustnesshmvl}, provided that the global factor $\mathsf{c}$ is chosen appropriately. Further discussion of the assumptions and convergence rates is provided in Remarks~\ref{rmk_530} and \ref{rmk_53} of the supplement.


\vspace*{-3pt}

\section{Numerical simulations}\label{sec_numerical}
We evaluate two aspects of MAMBA through numerical simulations. First, we investigate whether MAMBA can recover latent correspondence across independently sampled batches subject to geometric distortions and heterogeneous noise. Second, we examine whether integrating information across batches improves clustering accuracy within individual batches.
To illustrate the usefulness of MAMBA, denoted as Proposed, we include several   methods reviewed in Section~\ref{sec_literaturereview} for comparison. In particular, we compare with the stacked diffusion map \cite{coifman2006diffusion}, denoted by SDM, which merges all datasets into a single pooled dataset and applies diffusion maps with the bandwidth chosen according to \cite{9927456}; the RKHS-based method of \cite{ding2025kernel}, denoted by KSJE; the iterative batch-correction method Harmony \cite{Korsunsky2019Harmony}; the nearest-neighbor-based integration method Scanorama \cite{Hie2024ScanoramaProtocol}; the integrative nonnegative matrix factorization method LIGER \cite{Welch2019LIGER}; and the anchor-based integration method Seurat 3 \cite{Stuart2019Seurat3}. Since LIGER and Seurat 3 require nonnegative or expression-like inputs, we apply a global shift to the simulated observations before running these two methods. This transformation is used only for LIGER and Seurat 3. We note that some benchmark methods are designed only for the two-batch setting and are therefore not included in experiments involving more than two batches. For further discussion, we refer readers to Remark~\ref{rem_benchmarkdiscussion} in the supplement. We also provide a separate comparison with MoDaH \cite{CaoMa2025MoDaH}, a recently proposed model-based batch correction method, in Section~\ref{sec_modah_comparison} of the supplement.

\vspace{-4pt}

\subsection{Cross-batch correspondence recovery}\label{sec_manifoldlearningsimu}

In this subsection, we study the proposed method in manifold-learning settings where several batches arise from the same latent manifold but are distorted by batch-specific effects. Our goal is to assess whether the method can remove these nuisance variations, align the batches into a common representation, and recover meaningful cross-batch correspondence.
\vspace*{-3pt} 
\paragraph*{Scale batch effect and adaptive correspondence recovery} We first investigate whether the proposed method can remove geometric batch effects while preserving the shared latent structure. In this experiment, the dominant batch effect is a scale distortion: one batch is generated from a small-radius version of the latent circle, whereas the other is generated from a large-radius version. To generate the data under model \eqref{eq_datamodel} and Assumption~\ref{assu_model}, we consider two batches of clean signals given by \vspace*{-3pt}
\begin{equation*}
\small \xb_i^{1}=(\cos \theta_i^{(1)}, \sin \theta_i^{(1)}, \mathbf{0}_{p-2} )^\top \in \mathbb{R}^p ;
\qquad
\xb_j^{2}=(\mathsf{r}\cos \theta_j^{(2)}, \mathsf{r}\sin \theta_j^{(2)}, \mathbf{0}_{p-2} )^\top \in \mathbb{R}^p, \vspace*{-3pt}
\end{equation*}
where for $1 \leq i \leq n_1, 1 \leq j \leq n_2$ \vspace*{-3pt}
\begin{equation}\label{eq_angle}
\small \theta_i^{(1)} \stackrel{\mathrm{i.i.d.}}{\sim} \mathrm{Unif}(0,2\pi),
\qquad
\theta_j^{(2)} \stackrel{\mathrm{i.i.d.}}{\sim} \mathrm{Unif}(0,2\pi), \vspace*{-3pt}
\end{equation}
where $\mathsf{r} \geq 1$ is the radius of a possibly larger circle. The noise vectors are generated following \vspace*{-12pt}
\begin{equation}\label{eq_nosiegenerating}
\small \bm{\zeta}_i^\ell \sim \mathcal{N}(\mathbf{0}_p, \sigma_\ell^2 \Sigma_\ell), \ \ell=1,2,  \vspace*{-3pt}
\end{equation}
where $\sigma_\ell > 0$ denotes the noise level for batch $\ell$.  
In the simulations, we set $\Sigma_1=\mathbf{I}_p, \ 
\Sigma_2=\mathbf{U}\operatorname{diag}
\left(\mathbf{I}_{p/2},\,2\mathbf{I}_{p/2}\right)\mathbf{U}^{\top},$
where $p$ is even and $\mathbf{U}\in\mathbb{R}^{p\times p}$ is a randomly generated orthogonal matrix. Thus, half of the eigenvalues of $\Sigma_2$ equal $1$, and the other half equal $2$.

As discussed in Remark~\ref{rmk_411belowbelow}, the nearest points on the two circles correspond to the same latent angle regardless of the difference in their radii. This experiment examines whether MAMBA can recover this correspondence from independently sampled, noisy observations, even when the two circles are far apart.


To quantify correspondence recovery, let $\theta^{(\ell)}_i \in [0,2\pi)$ denote the true latent angle of the $i$th sample in batch $\ell=1,2$.  For each sample $i$ in batch 1, let $\mathrm{NN}_{2}(i)$ denote its nearest neighbor in the learned embedding among samples from batch 2. Similarly, for each sample $j$ in batch 2, let $\mathrm{NN}_{1}(j)$ denote its nearest neighbor among samples from batch 1. Define the wrapped angular difference $\Delta(\theta,\theta')
=
\min\bigl(|\theta-\theta'|,\; 2\pi-|\theta-\theta'|\bigr).$ The cross-batch angle error is then \vspace*{-3pt}
\begin{equation}\label{eq_A}
\small \mathsf{A}
:=
\frac{1}{n_1+n_2}
\left[
\sum_{i=1}^{n_1}
\Delta\bigl(\theta_i^{(1)}, \theta_{\mathrm{NN}_{2}(i)}^{(2)}\bigr)
+
\sum_{j=1}^{n_2}
\Delta\bigl(\theta_j^{(2)}, \theta_{\mathrm{NN}_{1}(j)}^{(1)}\bigr)
\right].  \vspace*{-3pt}
\end{equation}
Smaller values of $\mathsf{A}$ indicate more accurate recovery of cross-batch correspondence.

\begin{figure}[!ht]
\centering

\begin{subfigure}{0.48\textwidth}
    \centering
    \vspace*{-12pt}
    \includegraphics[width=3.4in, height=2in]{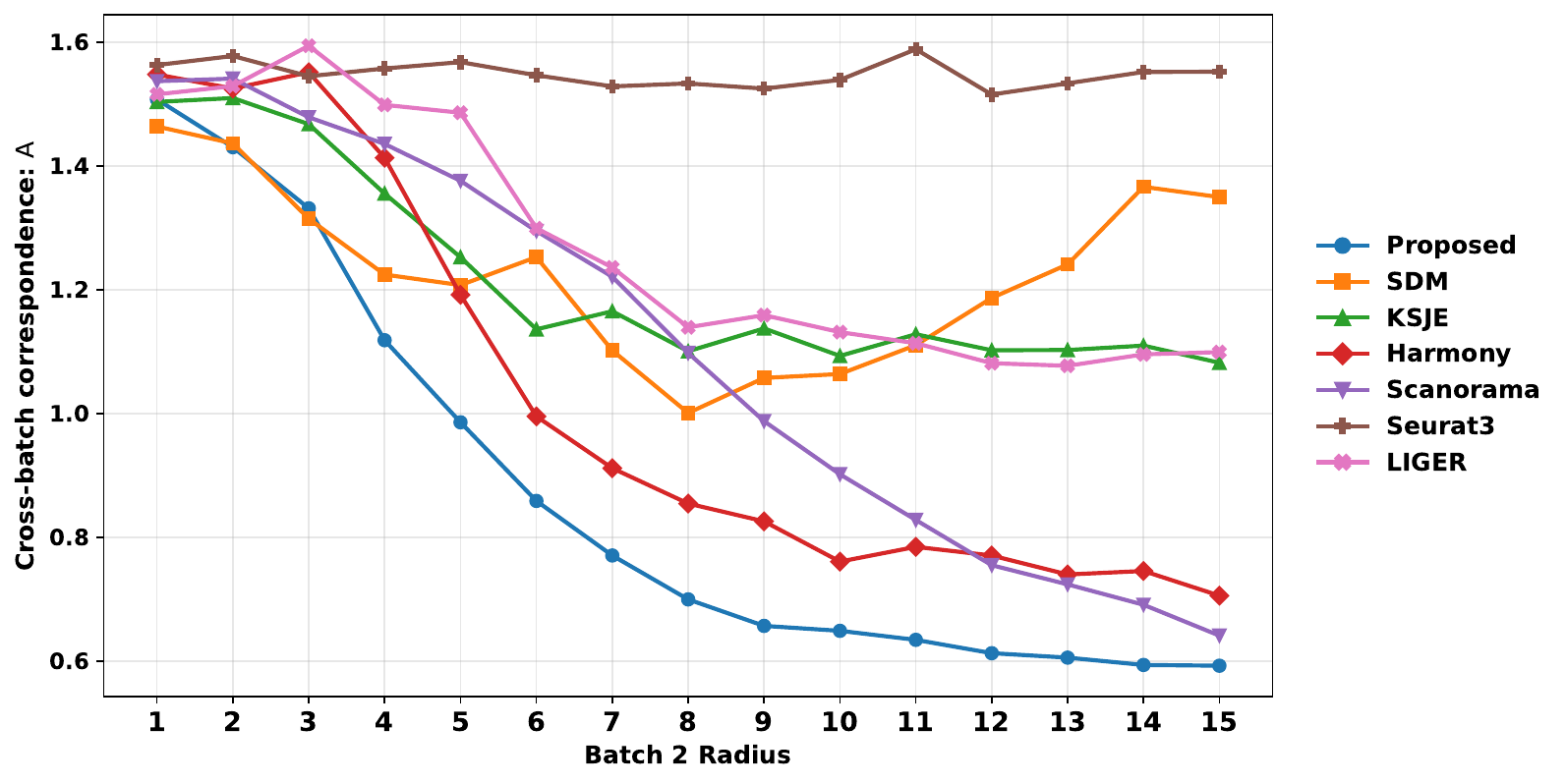}
    \caption{Scale distortion.}
    \label{fig:simu11mul-average-A}
\end{subfigure}
\hfill
\begin{subfigure}{0.49\textwidth}
    \centering
    \includegraphics[width=3.5in, height=2in]{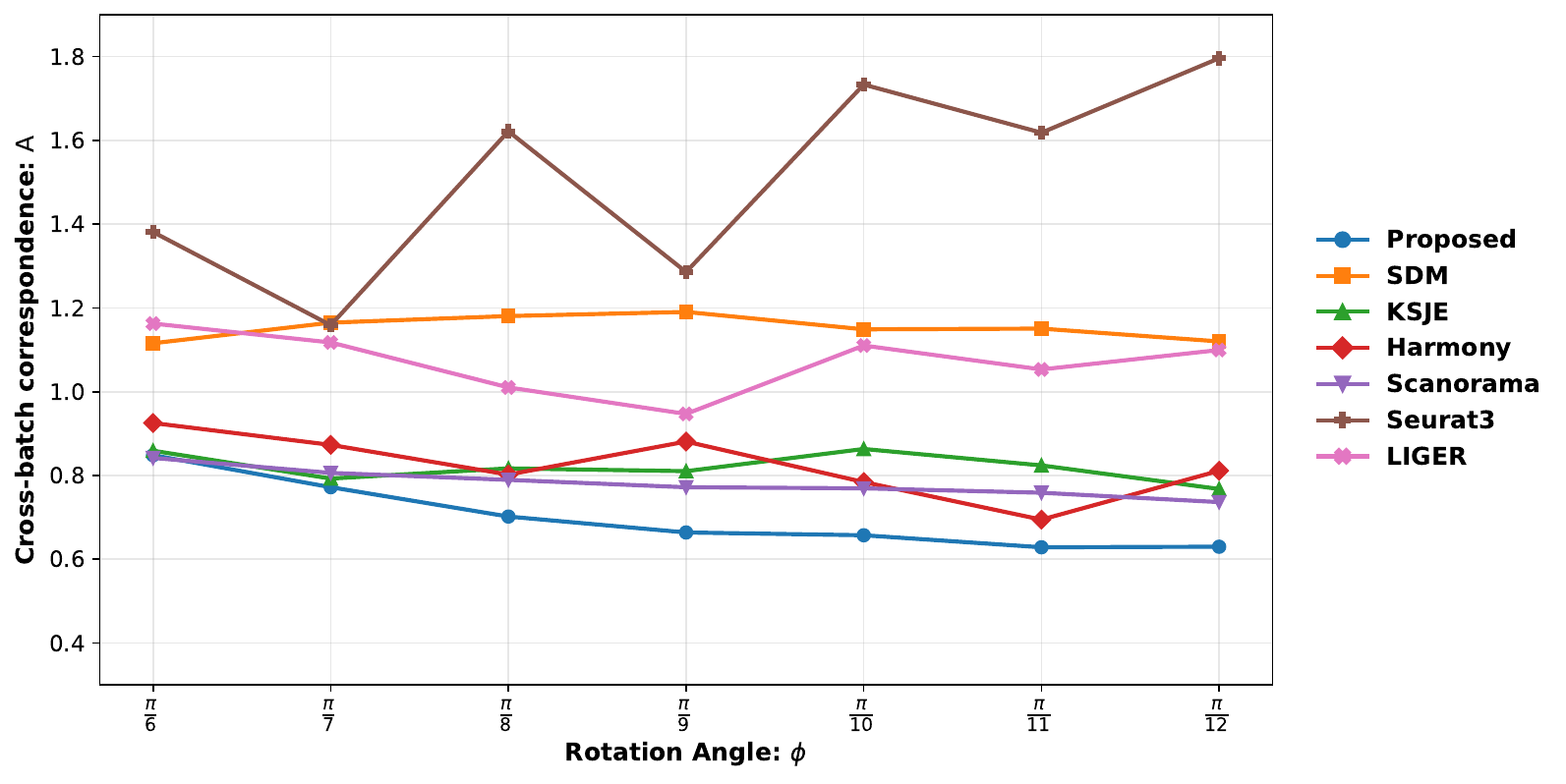}
    \caption{Rotation distortion.}
    \label{fig:simu12mul-average-A}
\end{subfigure}
\vspace{-10pt}
\caption{\small Cross-batch correspondence error $\mathsf{A}$ in the manifold-learning simulations. Panel (a) reports the two-batch scale-distortion experiment, where the first batch is generated from a unit-radius circle and the second batch is generated from a circle with radius varying from $1$ to $15$. In this experiment, we choose $n_1=200$, $n_2=100$, $p=40$, $\sigma_1=0.05$, and $\sigma_2=0.7$ in~\eqref{eq_nosiegenerating}. Panel (b) reports the asymmetric-curve rotation experiment in~\eqref{eq_experiment2}, where the second batch is rotated by angle $\phi=\pi/C$ with $C\in\{6,7,\ldots,12\}$. In this experiment, we choose $n_1=200$, $n_2=100$, $p=40$, $\sigma_1=0.05$, and $\sigma_2=0.7$ in~\eqref{eq_nosiegenerating}. For both panels, smaller values indicate more accurate cross-batch correspondence recovery, and the results are reported based on 500 simulations.}
\label{fig:manifold-correspondence}\vspace{-15pt}
\end{figure}

In the actual simulations, we fix the radius of the first batch to be one and vary the radius of the second batch over $\mathsf{r} \in \{1,2,\ldots,15\}$. For each value of $\mathsf{r}$, we repeat the simulation 500 times and report the average cross-batch correspondence error $\mathsf{A}$. 
The results are reported in Figure~\ref{fig:simu11mul-average-A}. Overall, the proposed method achieves the smallest correspondence error once the scale discrepancy between the two batches becomes moderate to large. Moreover, as the radius of the second batch increases, the proposed method shows a clear decrease in $\mathsf{A}$. This behavior is meaningful because a larger radius not only creates a stronger geometric batch effect, but also increases the strength of the underlying circular signal relative to the noise. The proposed method is able to exploit this stronger cross-batch geometric signal while still treating the radius discrepancy as a batch effect. We discuss the performance of the competing methods in Section~\ref{sec_additionalnumerical} of the supplement.

\paragraph*{Geometric rotation and correspondence recovery} Since a uniformly sampled circle is rotationally symmetric, a rotation cannot be identified from the sampling distribution alone. We therefore consider an asymmetric closed curve to investigate whether MAMBA can recover latent correspondence under geometric rotation. For $\theta \in [0,2\pi),$ let \vspace*{-3pt}
\begin{equation*}
\small \gamma(\theta)
=
\bigl(
\cos \theta + 0.35 \cos(2\theta) - 0.15 \sin(3\theta),\;
0.75 \sin \theta + 0.20 \sin(2\theta) + 0.10 \cos(3\theta)
\bigr), \vspace*{-3pt}
\end{equation*}
and let $\mathrm{R}_{\phi}$ denote planar rotation by angle $\phi$. To generate the data under model \eqref{eq_datamodel} and Assumption~\ref{assu_model}, we consider two batches of clean signals given by \vspace*{-3pt}
\begin{equation}\label{eq_experiment2}
\small \xb_i^{1}
=
\bigl(\gamma(\theta_i^{(1)}), \mathbf{0}_{p-2}\bigr)^\top \in \mathbb{R}^p,
\qquad
\xb_j^{2}
=
\bigl(\mathrm{R}_{\phi}\gamma(\theta_j^{(2)}), \mathbf{0}_{p-2}\bigr)^\top \in \mathbb{R}^p, \vspace*{-3pt}
\end{equation}
where $\theta^{(1)}_i, \ 1 \leq i \leq n_1$ and $\theta^{(2)}_j, \ 1 \leq j \leq n_2,$ are generated according to (\ref{eq_angle}). Moreover, the additive noise vectors are generated according to (\ref{eq_nosiegenerating}). In both batches, the common signal is the same asymmetric closed curve parameterized by $\theta \in [0,2\pi)$, so points with the same parameter value represent the same latent location. The batch effect is a geometric rotation in the observed space: the second batch is a rotated version of the first by $\phi$. This experiment therefore tests whether the proposed method can recover the correct latent correspondence across batches, which can also be quantified by $\mathsf{A}$ in \eqref{eq_A}. In this setting, $\mathsf{A}$ should be interpreted as a parameter error rather than an angle-matching error.

In the actual simulations, we consider $\phi=\pi/C$, where $C\in\{6,7,\ldots,12\}$. For each value of $C$, we repeat the simulation 500 times and report the average cross-batch correspondence error $\mathsf{A}$. Smaller values of $\mathsf{A}$ indicate more accurate recovery of the latent correspondence across batches. The results are reported in Figure~\ref{fig:simu12mul-average-A}.
Overall, the proposed method achieves the smallest correspondence error across most rotation angles.  We discuss the performance of the competing methods in Section~\ref{sec_additionalnumerical} of the supplement.


\vspace*{-8pt}

\subsection{Improving clustering through multibatch integration}\label{sec_spectrallcuteringsimu}

In this subsection, we study whether the proposed method can improve downstream clustering by borrowing information across batches that share the same latent cluster structure but are observed through heterogeneous high-dimensional representations. In particular, we are interested in whether multibatch alignment allows one batch to help improve clustering recovery in another. 

To generate the data under model \eqref{eq_datamodel}, we first generate a latent three-cluster model in $\mathbb{R}^2$. For each batch $\ell=1,2,3,$ and each sample $i$ in that batch, the latent cluster label $z_i^{(\ell)} \in \{1,2,3\},$ is drawn independently with equal probabilities. Conditional on the cluster label, the latent coordinate is generated by \vspace*{-3pt}
\begin{equation*}
\small \ub_i^{(\ell)} \mid z_i^{(\ell)} = k
\sim
\mathcal{N}(\mu_k,\tau^2 \mathbf{I}_2), \vspace*{-3pt}
\end{equation*}
where $\mu_1=(-3,-1), \ 
\mu_2=(2.8,0.5),\ 
\mu_3=(0.5,3.5), $ and we set $\tau=0.5$. We generate three batches using different nonlinear embedding maps and introduce heterogeneous noise across batches. We consider five settings (a)--(e) with different batch sizes, ambient dimensions, and noise levels. The explicit embedding maps and simulation settings are provided in Section~\ref{sec_additionalnumerical} of the supplement.

We apply $k$-means with $k=3$ to the learned embeddings and evaluate clustering accuracy (ACC) against the true latent labels. As reported in Table~\ref{tab_comparison_2} of the supplement, MAMBA achieves the highest average ACC across the three batches in all five settings. Of particular interest is batch~2, which has a higher noise level than the other two batches in settings (a)--(d). MAMBA achieves the highest ACC for this batch in settings (b)--(e). These results suggest that multibatch integration can improve clustering in a noisy batch by exploiting the shared cluster structure across batches.

\vspace*{-3pt}

\section{Real data analysis}\label{sec_real}

We now turn to a real-data application in single-cell RNA sequencing. We consider the human pancreas benchmark from the scIB study~\cite{Luecken2022Benchmarking}, which comprises nine batches collected using six sequencing technologies. Our goal is to examine whether MAMBA can recover shared cell-type structure across batches despite differences in sequencing technologies and cell-type composition. 

%
%

The original pancreas benchmark contains 16,382 cells, 19,093 genes, and nine batches corresponding to different sequencing technologies. Following standard preprocessing in single-cell integration analysis \cite{Stuart2019Seurat3,Luecken2022Benchmarking}, we apply library-size normalization, log transformation, highly variable gene selection, and gene-wise standardization. We retain $p=500$ highly variable genes and restrict the analysis to the four endocrine cell types shared across all batches: alpha, beta, delta, and gamma. After this filtering step, the processed dataset contains 11,416 cells. For computational stability in the dense kernel methods, we randomly subsample up to 80 cells per cell type per batch. This gives 2569 cells in total across the nine batches.
\begin{figure}[!ht]
\centering
\includegraphics[width=10.5cm, height=5.5cm]{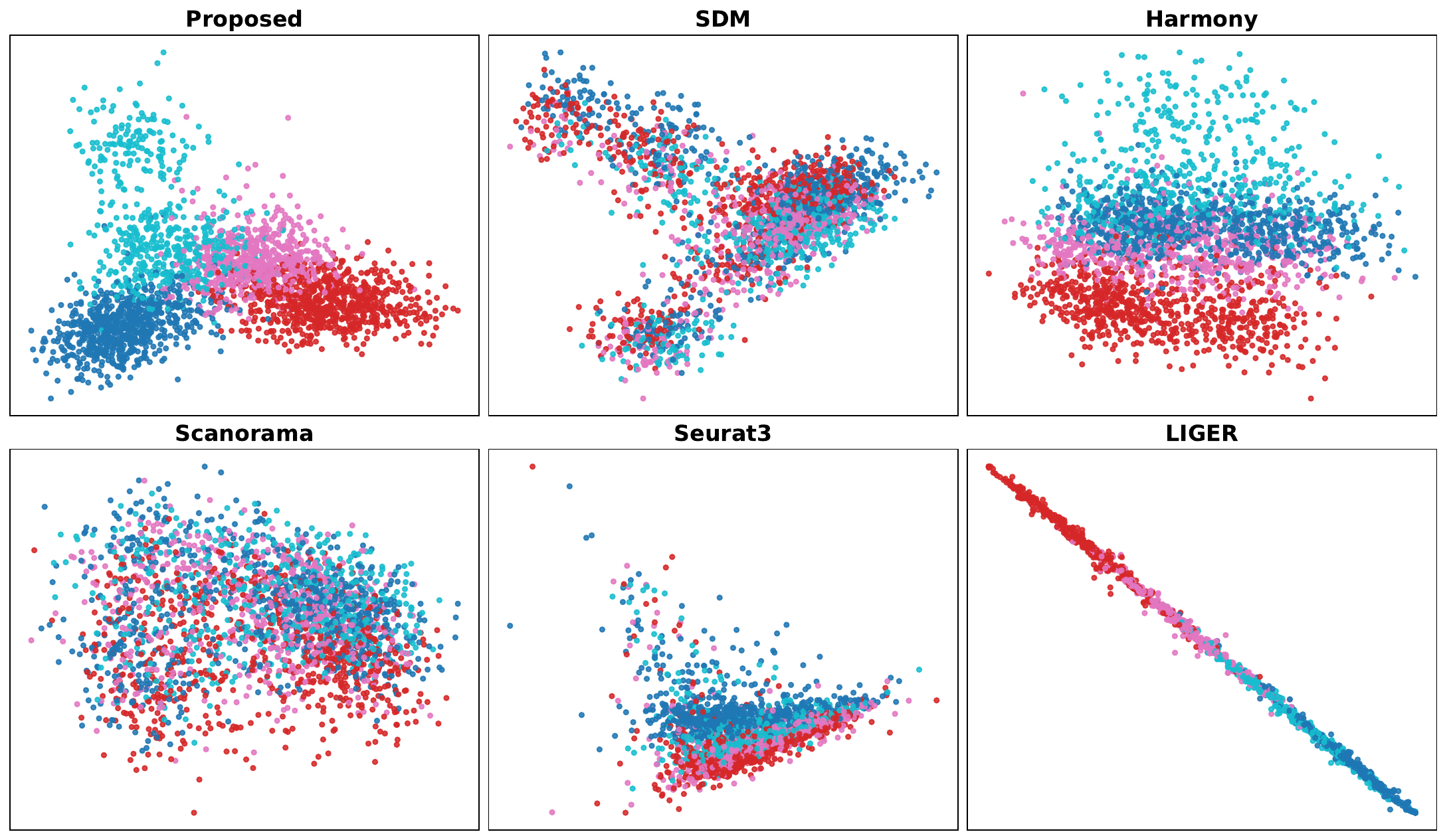}
\vspace{-8pt}
\caption{\small Two-dimensional embeddings of the human pancreas scRNA-seq dataset obtained using six competing methods, including MAMBA. Each point represents a cell, colored according to its annotated endocrine cell type.}
\label{fig_pancreas_realdata}\vspace*{-15pt}
\end{figure}

The proposed method achieves the best cell-type recovery among all compared methods, with ACC equal to 0.793. LIGER is the second strongest method, with ACC equal to 0.684. Harmony gives moderate performance, with ACC equal to 0.569, while SDM, Scanorama, and Seurat 3 perform substantially worse, with ACC equal to 0.318, 0.304, and 0.314, respectively. The poor performance of SDM indicates that directly pooling all batches and applying a standard diffusion map does not adequately handle the strong multi-platform batch effects in this dataset. More generally, these results suggest that strong batch integration requires more than simply constructing a global embedding of the pooled data; the method must also preserve the shared biological cell-type structure across heterogeneous batches.


Figure~\ref{fig_pancreas_realdata} provides a visual comparison of the learned embeddings. MAMBA separates the four endocrine cell types more clearly than the competing methods, consistent with the quantitative results. Together, these findings suggest that MAMBA can preserve shared biological structure across heterogeneous experimental batches.

\appendix

\section{Additional numerical results}

\subsection{Additional simulation details and results}\label{sec_additionalnumerical}

We first provide more discussions on the simulation results in Section \ref{sec_manifoldlearningsimu}. For the performance of other existing methods in Figure \ref{fig:simu11mul-average-A}, the stacked diffusion map (SDM) performs substantially worse for most radius values, suggesting that directly pooling the two batches causes the embedding to preserve the observed scale difference rather than remove it. KSJE, Harmony, and Scanorama improve over the pooled diffusion-map baseline in part of the range, but their errors remain generally larger than those of the proposed method when the radius discrepancy is pronounced. Seurat3 and LIGER have noticeably larger correspondence errors throughout the experiment. These results suggest that the proposed cross-batch affinity construction provides a unified alignment mechanism that is sensitive to the shared latent geometry, while remaining adaptive to noise and robust to scale-type batch effects. 

For the performance of other existing methods in Figure \ref{fig:simu12mul-average-A}, the stacked diffusion map performs substantially worse, which indicates that simply pooling the two batches and applying a standard diffusion map does not adequately remove the rotational batch effect. KSJE and Scanorama are more competitive than the pooled diffusion-map baseline, but their errors are generally larger than those of the proposed method. Harmony performs reasonably well for some rotation angles, but its performance is less stable across the sweep. Seurat3 and LIGER have noticeably larger errors in this setting, suggesting that their integration mechanisms, which are designed primarily for expression-like single-cell data, do not recover the latent geometric correspondence as effectively in this controlled manifold experiment. These results show that the proposed cross-batch affinity construction is particularly effective for recovering pointwise correspondence across batches, rather than merely producing visually mixed embeddings.

We next describe the simulation settings considered in Section~\ref{sec_spectrallcuteringsimu} in more detail and discuss the results reported in Table~\ref{tab_comparison_2}. For the clean signals, the three batches are observed through different batch-specific embedding maps. For batch 1, we define \vspace*{-3pt}
\[
\small \xb_i^{1}
=
\left(
u_{i,1}^{(1)},
u_{i,2}^{(1)},
0.5(u_{i,1}^{(1)})^2,
0.5(u_{i,2}^{(1)})^2,
\mathbf{0}_{p-4}
\right)^\top
\in \mathbb{R}^p. \vspace*{-3pt}
\]
For batch 2, we define \vspace*{-3pt}
\[ \small
\xb_i^{2}
=
\left(
1.05u_{i,1}^{(2)}+0.05u_{i,2}^{(2)},
-0.04u_{i,1}^{(2)}+0.96u_{i,2}^{(2)},
0.5(u_{i,1}^{(2)})^2,
0.5(u_{i,2}^{(2)})^2,
0.5u_{i,1}^{(2)}u_{i,2}^{(2)},
\mathbf{0}_{p-5}
\right)^\top. \vspace*{-3pt}
\]
For batch 3, we define \vspace*{-3pt}
\[ \small
\xb_i^{3}
=
\left(
0.96u_{i,1}^{(3)}-0.05u_{i,2}^{(3)},
0.04u_{i,1}^{(3)}+1.05u_{i,2}^{(3)},
0.5\sin(u_{i,1}^{(3)}),
0.5\cos(u_{i,2}^{(3)}),
0.3\sin(u_{i,1}^{(3)}+u_{i,2}^{(3)}),
\mathbf{0}_{p-5}
\right)^\top. \vspace*{-3pt}
\]
The additive noise vectors are generated according to (\ref{eq_nosiegenerating}) {with $\Sigma_3=\mathbf{I}_p$}.  In all three batches, the common signal is the same latent three-cluster structure in $\mathbb{R}^2$, so samples assigned to the same latent component represent the same underlying cluster across batches. The batch effects arise through the heterogeneous embedding maps and different noise levels. In particular, the three batches are observed through substantially different representations even though they share the same latent clustering pattern.

We consider the following simulation settings 
\begin{enumerate}[label=(\alph*)]
\item $n_1=200, n_2=200, n_3=200, p=60, \sigma_1=0.5, \sigma_2=1, \sigma_3=0.5;$
\item $n_1=200, n_2=200, n_3=200, p=100, \sigma_1=0.5, \sigma_2=1.5, \sigma_3=0.5;$
\item $n_1=150, n_2=200, n_3=150, p=100, \sigma_1=1, \sigma_2=2, \sigma_3=1;$
\item $n_1=300, n_2=200, n_3=300, p=100, \sigma_1=1, \sigma_2=3, \sigma_3=1;$
\item $n_1=300, n_2=300, n_3=300, p=120, \sigma_1=1, \sigma_2=3, \sigma_3=3.$
\end{enumerate}

\begin{table}[!ht]
\centering
\renewcommand{\arraystretch}{1.3}
\setlength{\tabcolsep}{8pt}
\resizebox{\textwidth}{!}{
\begin{tabular}{c|c|c|c|c|c|c}
\hline
\textbf{Setting / Method}
& \textbf{Proposed}
& \textbf{SDM}
& \textbf{Harmony}
& \textbf{Scanorama}
& \textbf{Seurat3}
& \textbf{LIGER} \\
\hline
\multicolumn{7}{c}{\bf Overall ACC} \\
\hline
(a) & 0.96 (0.02) & 0.78 (0.04) & 0.94 (0.02) & 0.96 (0.01) & 0.62 (0.02) & 0.64 (0.1) \\
(b) & 0.93 (0.01) & 0.76 (0.07) & 0.92 (0.02) & 0.92 (0.01) & 0.54 (0.07) & 0.67 (0.1) \\
(c) & 0.84 (0.02) & 0.78 (0.03) & 0.82 (0.03) & 0.78 (0.03) & 0.49 (0.04) & 0.64 (0.03) \\
(d) & 0.82 (0.03) & 0.75 (0.03) & 0.76 (0.04) & 0.5 (0.03) & 0.51 (0.06) & 0.69 (0.02) \\
(e) & 0.72 (0.02) & 0.69 (0.02) & 0.64 (0.03) & 0.65 (0.02) & 0.46 (0.06) & 0.61 (0.03) \\
\hline
\multicolumn{7}{c}{\bf Batch 2 ACC} \\
\hline
(a) & 0.96 (0.02) & 0.9 (0.03) & 0.95 (0.02) & 0.97 (0.02) & 0.62 (0.05) & 0.64 (0.08) \\
(b) & 0.91 (0.02) & 0.81 (0.1) & 0.89 (0.02) & 0.88 (0.01) & 0.49 (0.09) & 0.63 (0.09) \\
(c) & 0.83 (0.03) & 0.82 (0.03) & 0.81 (0.03) & 0.75 (0.05) & 0.52 (0.05) & 0.63 (0.04) \\
(d) & 0.73 (0.04) & 0.69 (0.04) & 0.66 (0.05) & 0.67 (0.03) & 0.47 (0.06) & 0.61 (0.04) \\
(e) & 0.72 (0.02) & 0.69 (0.03) & 0.61 (0.05) & 0.61 (0.05) & 0.46 (0.06) & 0.59 (0.03) \\
\hline
\end{tabular}
}
\caption{Comparison of clustering accuracy in the heterogeneous multibatch spectral clustering experiment. The first panel reports the overall ACC computed after applying $k$-means to the integrated embedding and averaging the resulting batchwise accuracies over the three batches. The second panel reports the ACC for batch 2, which is treated as the target batch. Reported values are the mean and standard deviation in parentheses over 500 simulations. Larger values indicate better clustering performance.}
\label{tab_comparison_2}
\end{table}

We provide more discussions on Table \ref{tab_comparison_2}.  The overall ACC is defined as the average of the three batchwise
ACCs. In addition, we report the ACC for batch 2 separately, because batch 2 is
treated as the target batch and has a larger noise level in the considered setups (a)-(d). In the first part of the table, we report the overall ACC averaged across the three batches. The proposed method achieves the highest overall ACC in all settings, with performance gradually decreasing as the dimension and noise levels increase from setting (a) to setting (e). This trend is expected, since the later settings contain stronger ambient noise and therefore a lower effective signal-to-noise ratio. Nevertheless, the proposed method remains consistently more accurate than the pooled stacked diffusion map, showing that directly merging the three batches and applying a standard diffusion map does not fully account for the heterogeneous batch-specific feature maps. The second part of Table~\ref{tab_comparison_2} reports the ACC for batch 2, which is treated as the target batch. As mentioned in the main manuscript, Batch 2 is more challenging in settings (a)--(d), since its noise level is larger than that of batches 1 and 3. The proposed method again performs strongly, especially in settings (b)--(e), where it achieves the highest batch-2 ACC among all methods. This suggests that the multibatch alignment step can borrow structural information from the other batches and improve clustering recovery in a target batch. Harmony and Scanorama are competitive in the easier settings, but their performance deteriorates more noticeably in the harder regimes. LIGER and Seurat 3 perform substantially worse in most settings, which is not surprising because these methods are designed primarily for expression-like single-cell data rather than controlled geometric simulations.

These results demonstrate that the proposed method is useful not only for manifold alignment and correspondence recovery, but also for downstream unsupervised learning. By constructing the embedding from cross-batch affinities, the method produces an integrated representation in which the shared latent cluster structure can be recovered more accurately than by pooled diffusion maps and several existing integration benchmarks.

\subsection{Comparison with MoDaH}
\label{sec_modah_comparison}

We also compare MAMBA with MoDaH~\cite{CaoMa2025MoDaH}, a batch correction method based on a Gaussian mixture model. We apply MoDaH to the first 20 principal components of the pooled data, setting the number of clusters to three in the simulations and four in the pancreas analysis.

For each simulation setting in Table~\ref{tab_comparison_2}, we perform $k$-means clustering using all 20 coordinates corrected by MoDaH. The mean ACC across the three batches is $0.918$, $0.868$, $0.832$, $0.787$, and $0.728$ for MoDaH in settings (a)--(e), respectively. MAMBA achieves higher mean ACC in settings (a)--(d), while MoDaH performs slightly better in setting (e). The same pattern holds for batch~2 alone.

For the same 2,569 pancreatic cells analyzed in the main article, MAMBA achieves a cell-type clustering ACC of $0.793$ using its two-dimensional embedding. By comparison, MoDaH achieves an ACC of $0.627$ using the first two corrected coordinates and $0.612$ using all 20.

\section{Some additional discussions}

\begin{rem}\label{rmk_parameter}
The decomposition in (\ref{eq_finalbandwidthform})
separates two different types of information in the bandwidth construction. The term
$h_{\ell_1,\ell_2}$ is pair-specific and is designed to capture the cross-batch geometric scale of the $\ell_1$-th and $\ell_2$-th batches through the empirical distribution of their pairwise distances. In
contrast, the scalar factor $\sfc$ plays the role of a global calibration parameter: it adjusts the overall operating scale of the kernel and is chosen so that the resulting transition matrix in \eqref{eq_nomralizedsetting}
has stable spectral behavior.

These two components are fundamentally different in nature. The quantity $h_{\ell_1,\ell_2}$ reflects the
pairwise geometric information needed to compare batches locally, while $\sfc$ controls a global effect through the spectrum of the integrated transition matrix. Together, they provide a systematic way to carry out alignment and integration across all batches. More
precisely, the collection $\{h_{\ell_1,\ell_2}\}_{1 \le \ell_1 \neq \ell_2 \le \sK}$ adapts the construction to the
geometry of each cross-batch comparison, while the common factor $\sfc$ puts all these pairwise relations on a
compatible global scale. As a result, the resulting transition matrix is able to encode both local cross-batch
alignment information and the global structure needed for integration, so that the subsequent embedding step
can simultaneously align the batches and produce a unified representation. We refer the reader to the discussion following~(\ref{biashmvl}) for further details.
\end{rem}

\begin{rem}\label{rem_model}
 All the effects in Definition \ref{defn_batcheffect} may introduce unequal statistical precision across batches and affect scientific conclusion of the underlying system. We point out that the distribution shifts and geometric distortions jointly affect the density functions in (\ref{relationship between sampling functions}). In the special case that there are no metric distortions so that $\iota_1 \equiv \iota_2 \equiv \cdots \equiv \iota_\sK \equiv \iota,$ then the batch differences arise solely from the distribution shifts, and (\ref{relationship between sampling functions}) reduces to $\theta_\ell(y)=\varrho_\ell(\iota^{-1}(y)) \beta(y),$
where $\beta(y)$ depends only on $\calM$ and the embedding $\iota$. Also note that the noise we consider is a generalization of white noise \cite{johnstone2001distribution,paul2007asymptotics,ding2021spiked}.
\end{rem}

\begin{rem}
For notational simplicity, in \eqref{eq_kernelaffinitymatrix} we use a common kernel function $K$ for all cross-batch pairs. More generally, one may allow a pair-dependent family of kernel functions $\{K_{\ell_1,\ell_2}\}_{1 \le \ell_1 \neq \ell_2 \le \sK}$, and define
\[
\bK^{\ell_1,\ell_2}(i,j)
=
K_{\ell_1,\ell_2}\!\left(
\frac{\|\yb_i^{\ell_1}-\yb_j^{\ell_2}\|_2^2}{\epsilon_{\ell_1,\ell_2}}
\right),
\qquad
1 \le i \le n_{\ell_1},\ \ 1 \le j \le n_{\ell_2}.
\]
Empirically, this extension does not seem to systematically contribute anything significant, while we cannot rule out its possibility.  An important question that remains open in our framework is how to select an appropriate kernel for each pair of batches in a data-driven manner.
Since this topic is out of the scope of this paper, and it is already notationally heavy in the subsequent theoretical analysis, we therefore focus on the common-kernel setting and leave this challenging topic to future work.
\end{rem}

\begin{rem}\label{rem_KDE}
We now discuss why we use the reciprocal of the batch size
in (\ref{eq_mathcalkprime}) rather than a normalization based on kernel density
estimation. A natural alternative is to consider the following
$\sn\times \sn$ diagonal matrix: \vspace{-3pt} 
\[
\small \mathcal{S}_{\texttt{kde}}:=\text{diag}\Big[\sum_{j=1}^{n_1} K\Big(\|\yb^{1}_j-\yb^{1}_1\|_2^2/\epsilon_1\Big), \sum_{j=1}^{n_1} K\Big(\|\yb^{1}_j-\yb^{1}_2\|_2^2/\epsilon_1\Big), \ldots, \sum_{j=1}^{n_{\sK}} K\Big(\|\yb^{\sK}_j-\yb^{\sK}_{n_{\sK}}\|_2^2/\epsilon_{\sK}\Big) \Big]^{-1},  \vspace{-3pt} 
\]
where $\epsilon_1,\ldots,\epsilon_{\sK}$ are chosen bandwidths. Asymptotically, if $\epsilon_i>0$ are chosen correctly and the data is noise-free,  $\mathcal{S}_{\texttt{kde}}$ becomes $\text{diag}\big[ n_1p_1(\yb^1_1),n_1p_1(\yb^1_2),\ldots, n_{\sK} p_{\sK}(\yb^{\sK}_{n_{\sK}})  \big]^{-1}$ \cite{wu2022strong}, where $p_\ell$ are the probability density functions the data is sampled from. Clearly, it is different from the designed $\mathcal{S}$. Due to the batch effect, $p_k$ is in general non-uniform and varies from one batch to another. For example, if one batch is a scaled version of another batch, the density functions will be scaled accordingly so that the normalization does not respect the sample size and hence the efficiency of normalization is reduced. We also found empirically that the designed normalization consistently works better.
\end{rem}

\begin{rem}\label{hahahaha_supp} 
Condition~\eqref{eq_additional} prevents excessive concentration
of the normalized shifted kernel profiles (cf. (\ref{eq_gs_shifted_moments})). Together with the
other kernel and geometric assumptions, it yields a variance bound
without additional factors such as $1/m_0(\sks_{lk}(z))$, which would
become large when the shifted kernel mass is small. It also
requires no additional weak-distortion condition, meaning that
the batch embeddings need not be close to one another. The relevant statistical quantity is the effective local sample size $n_k\epsilon_{k l}^{d/2}$. Condition~\eqref{eq_bandwidthbound} requires this quantity to grow faster than $\log \sn$, ensuring sufficiently many observations within each local averaging neighborhood as the bandwidths decrease. This expresses the usual tradeoff between localization and sampling accuracy in kernel-based diffusion methods~\cite{coifman2006diffusion,singer2017spectral}. The logarithmic factor arises from choosing polynomially small failure probabilities in Bernstein's inequality and controlling all sample rows simultaneously. The leading high-probability fluctuation scale is therefore $\sqrt{\log \sn}/(n_k^{1/2}\epsilon_{kl}^{d/4})$, with the logarithmic factor absorbed in the $\OO_{\prec}$ notation.
\end{rem}

\begin{rem}\label{rem_assu43}
{We illustrate the preceding discussion on $\mathcal{M}=S^1$ by taking
$\iota_i(\theta)=0.8(\cos\theta,\sin\theta), \ 
\iota_j(\theta)=(1.4\cos\theta,\sin\theta).$
The circle and ellipse have reaches $0.8$ and $5/7$, respectively,
while $\|\iota_i(\theta)-\iota_j(\theta)\|_2\le0.6$ for every $\theta$. Thus,
every point on either curve is closer to the other curve than its reach, so nearest points are unique in both directions. The preceding argument,
together with smoothness and compactness, verifies
Assumption~\ref{assu_gs_localization} in both directions.
Figure~\ref{fig:cross_batch_localization} illustrates this example.}

\begin{figure}[!ht]
\centering
\includegraphics[width=15.5cm, height=6.8cm]{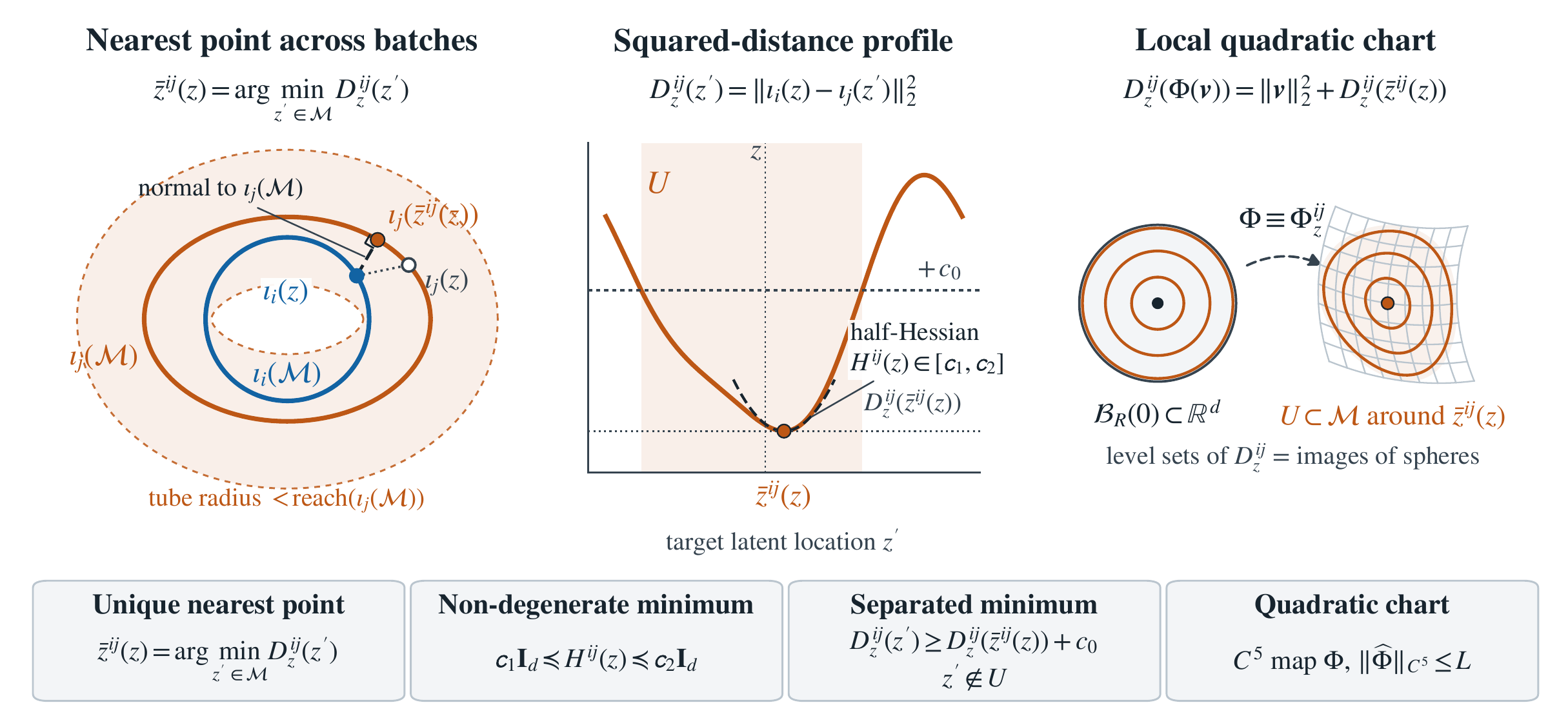}
\caption{Cross-batch localization (Assumption \ref{assu_gs_localization}) for the circle--ellipse example above. \emph{Left:} the source embedding $\iota_i(\mathcal M)$ (blue circle) and the target embedding $\iota_j(\mathcal M)$ (orange ellipse). The shaded band between the two dashed curves is a tubular neighborhood of $\iota_j(\mathcal M)$ whose radius is smaller than the reach of $\iota_j(\mathcal M)$, so every point in it has a unique nearest point on $\iota_j(\mathcal M)$. For a source point $\iota_i(z)$ (blue dot), the dashed segment, which is normal to $\iota_j(\mathcal M)$, joins it to its nearest point $\iota_j(\bar z^{ij}(z))$ (orange dot); the dotted segment joins it to $\iota_j(z)$ (open dot), the target point with the same latent location, which in general is not the nearest one. \emph{Middle:} the squared distance $D^{ij}_z(z')$ as a function of the target latent location $z'$ (solid curve). It is minimized at $\bar z^{ij}(z)$, which differs from $z$ (vertical dotted line). The lower dotted horizontal line is the minimum value $D^{ij}_z(\bar z^{ij}(z))$ and the dashed horizontal line is this value plus $c_0$. The shaded band is the neighborhood $U$: outside $U$ the curve stays above the dashed line, which is the separation condition. The dashed parabola is the local quadratic approximation at the minimum, whose curvature is controlled by the half-Hessian $H^{ij}(z)$. \emph{Right:} a schematic, drawn for $d=2$, of the chart $\Phi\equiv\Phi^{ij}_z$ in \eqref{eq_gs_morse_localization}. It maps the ball $\mathcal B_R(0)\subset\mathbb R^d$ (left disk) onto the neighborhood $U\subset\mathcal M$ of $\bar z^{ij}(z)$ (shaded region, with the image of the coordinate grid in grey) and sends $0$ to $\bar z^{ij}(z)$. The concentric circles $\{\|\bm v\|_2=r\}$ are mapped to the level sets of $D^{ij}_z$ (orange closed curves), because $D^{ij}_z(\Phi(\bm v))=\|\bm v\|_2^2+D^{ij}_z(\bar z^{ij}(z))$. The four boxes below the panels list the four conditions of Assumption \ref{assu_gs_localization}.}
\label{fig:cross_batch_localization}
\end{figure}

\end{rem}

\begin{rem}\label{rmk_5110}
Theorem~\ref{thm_robustnesshmvl} provides a theoretical guarantee for the proposed algorithm when the noise-dependent perturbation bound in \eqref{eq_parttwo} is small. It establishes operator-level robustness, rather than an unconditional guarantee for the downstream spectral embedding. Transferring this control to the selected spectral coordinates requires an additional spectral perturbation argument under suitable spectral-separation conditions.
Several comments are in order. 

%

First, the bandwidth condition
\eqref{eq_hahahahha} shows that robustness requires the bandwidth to be chosen at the scale of
the clean cross-batch signal, namely
$M_{\ell,\ell'}$. This is natural from the
algorithmic point of view: if the bandwidth is too small, then the noisy cross-batch affinities are
overly sensitive to the perturbation in the pairwise distances, whereas if the bandwidth is too
large, the kernel matrix becomes nearly flat and loses the geometric information needed for
integration and alignment.

Second, the error bound in \eqref{eq_parttwo} provides a direct robustness guarantee for the proposed algorithm at the operator level. Since the clean transition operator $\mathcal A^{\mathrm{clean}}$ encodes the clean-data integration-and-alignment mechanism, Theorem~\ref{thm_robustnesshmvl} shows that the noisy operator $\mathcal A$ approximates this mechanism whenever the full perturbation bound is sufficiently small. This approximation depends not only on the error control parameter $\Psi$, but also on the bandwidth factor $\mathsf c$, the kernel-degree scale $\kappa_n$, and the batch-size imbalance. {In particular, the factor $\kappa_n^{-3/2}$ quantifies how the
kernel's decay profile influences the robustness guarantee after
row normalization, while the factor
$\sqrt{\max_\ell n_\ell/\min_\ell n_\ell}$ highlights the benefit
of balanced batch sizes in obtaining a tighter operator-error bound.}

Third, the quantity $\Psi$ in \eqref{eq_Psidefinition} describes how heterogeneous, correlated noise affects robustness in relation to the clean cross-batch geometry. The term $1/\mathsf{SNR}_{\ell,\ell'}$ measures the total noise energy relative to the clean cross-batch signal, while the square-root term controls the signal-noise interaction through both the spectral norm of the combined covariance matrix $\sigma_\ell^2\Sigma_\ell+\sigma_{\ell'}^2\Sigma_{\ell'}$ and the geometric factor $L_{\ell,\ell'}+L_{\ell',\ell}$.  Thus, the bound accounts for the overall noise magnitude, its concentration along particular ambient directions, and its interaction with the global spatial scale of cross-batch comparisons. The sum aggregates the pairwise perturbation contributions for each batch, and the outer maximum selects the largest aggregate contribution across batches.

Finally, the conditions in \eqref{eq_conditionone} control both sampling fluctuations and noise perturbations at the chosen kernel scale. For further details, we refer to Remark~\ref{rmk_511} below.
\end{rem}

\begin{rem}\label{rmk_511}
%
Conditions \eqref{eq_conditionone} control both sampling fluctuations and noise perturbations at the selected kernel scale. {The first condition ensures that, with high probability, the
row sums of $\mathcal{K}^{\mathrm{clean}}$ are bounded below by
a positive constant times $\kappa_n$.
The second ensures that this lower bound is preserved, up to
a constant factor, after adding noise.
Consequently, $\|\mathcal{D}^{-1}\|\le C/\kappa_n$ with high
probability, providing control of the row normalization
$\mathcal{A}=\mathcal{D}^{-1}\mathcal{K}$.
%
The scalar factor $\mathsf c$ in the bandwidth choice \eqref{eq_hahahahha} sets the bandwidth relative to the clean cross-batch signal scale.} Theorem~\ref{thm_robustnesshmvl} relates this choice to $\kappa_n$ through \eqref{eq_conditionone}, ensuring that the clean degrees concentrate uniformly and remain stable under noise perturbations. In this sense, $\mathsf c$ serves as a {\em global bandwidth calibration parameter}, balancing robustness against geometric resolution, with the theorem quantifying the stability requirements at the selected scale. When $K(x)=e^{-x}$, this role becomes transparent. Since $\kappa_n
=
\exp\left\{
-\max_{1\le\ell\ne\ell'\le\mathsf K}
L_{\ell,\ell'}/\epsilon_{\ell,\ell'}
\right\}$, it depends on both the bandwidth and the global cross-batch geometry. A small $\mathsf c$ makes $\kappa_n$ exponentially small, so an appropriate calibration is needed to satisfy \eqref{eq_conditionone}. In practice, this stability requirement should be considered together with geometric resolution. 
\end{rem}

\begin{rem}\label{rmk_530}
Theorem~\ref{thm_bandwidth} explains why the proposed pair-specific bandwidth rule is both practical and principled: it provides a fully data-driven estimate of a quantity of the order of the clean cross-batch signal scale, with explicit error control accounting for heterogeneous, correlated noise and finite-sample fluctuations relative to that scale.
Several comments are in order. First, Theorem~\ref{thm_bandwidth} provides theoretical justification for the pair-specific scale used in the bandwidth selection rule in Algorithm~\ref{al_bandwidthselection}. The theorem shows that the clean population quantile is of the same order as the cross-batch signal scale and quantifies the relative error of its noisy empirical counterpart $h_{\ell_1,\ell_2}$. When this relative error is asymptotically negligible, the empirical quantile recovers the clean signal scale. For further technical discussion of the assumptions and convergence rates, we refer readers to Remark~\ref{rmk_53} below. 


Second, from the algorithmic point of view, this result is important because it removes the need to estimate the latent signal parameters themselves. Instead of recovering $M_{\ell_1, \ell_2}$ explicitly, the procedure only needs to estimate an appropriate quantile of the observed cross-batch distances. The resulting pair-specific scale is consistent with the bandwidth requirement in Theorem~\ref{thm_robustnesshmvl}, provided that the relative estimation error is sufficiently small and the global factor $\sfc$ satisfies the stated conditions.

Third, in terms of integration-and-alignment, Theorem~\ref{thm_bandwidth} shows that, when the noise and relative sampling errors are controlled, the scale selected from the noisy observations remains tied to the intrinsic cross-batch signal rather than being dominated by ambient noise. This provides a principled calibration of the empirical affinities for comparing batches through their shared latent structure. 
\end{rem}

\begin{rem}\label{rmk_53}
We provide several technical comments. First, the upper bound assumption on
$\rho_{\ell_1,\ell_2}$ in Theorem \ref{thm_bandwidth}  is a mild lower-tail regularity condition on the clean squared-distance distribution. Its role is to prevent too much probability mass from concentrating near zero, which ensures that the population quantile
$\mathsf{q}(\omega_{\ell_1,\ell_2})$ does not collapse to a scale much smaller than the clean signal level. In this sense, the assumption is used only to guarantee that the quantile captures the same order as the intrinsic cross-batch signal.
%
%
For the error term on the right-hand side of \eqref{eq_conclusiontwo}, compared with \eqref{eq_parttwo}, there are two distinct sources of error.
The first comprises the SNR-dependent term and the covariance-dependent square-root term, which reflect the noise energy and the signal-noise interaction, respectively.
Together, these terms describe how heterogeneous, correlated noise perturbs the clean cross-batch distance geometry.
The second is the additional sampling term which reflects the finite-sample fluctuation of the empirical quantile relative to the clean signal scale.
In our setup, 
$M_{\ell_1, \ell_2}$ is a positive constant independent of the sample sizes. In this case, the sampling term has the usual order
$n_{\ell_1}^{-1/2}+n_{\ell_2}^{-1/2}$. 
\end{rem}

\begin{rem}\label{rem_benchmarkdiscussion}

To clarify how these benchmarks differ from the proposed construction, we describe them in the notation of \eqref{eq_datamodel} and Section \ref{sec_embeddingalgorithm}, where $\yb_i^\ell=\xb_i^\ell+\bm\zeta_i^\ell$ and $\xb_i^\ell=\iota_\ell(x_i^\ell)$ with latent $x_i^\ell\in\mathcal M$.
\begin{itemize}
\item SDM ignores the batch labels. It pools all $\sn$ observations, forms a single kernel matrix with entries $K(\|\yb_s-\yb_{s'}\|_2^2/\epsilon)$ over all pairs $s,s'$ with one bandwidth $\epsilon$, and computes a diffusion map. Compared with \eqref{eq_largekernelmatrix}--\eqref{eq_nomralizedsetting}, it keeps the within-batch diagonal blocks, does not weight by the batch sizes through $\mathcal S$, and uses the same bandwidth for every pair of batches. When the batch effects are strong, the within-batch affinities can dominate, and the leading eigenvectors tend to separate the batches rather than align them.
\item KSJE is designed for two batches. Like the proposed method, it is built on the cross-batch kernel matrix $\bK^{12}$ in \eqref{eq_kernelaffinitymatrix}, and it embeds the two batches jointly through the leading singular vectors of a normalized version of $\bK^{12}$ (the duo-landmark integral operators of \cite{ding2025kernel}). The proposed construction extends this cross-batch principle to $\sK\ge2$ batches, with the batch-size weighting $\mathcal S$ and the pair-specific bandwidths $\epsilon_{\ell_1,\ell_2}$.
\item Harmony, Scanorama, Seurat 3 and LIGER correct the data in a linear low-dimensional representation. Harmony works with principal component scores of the pooled data and alternates between a soft clustering that encourages every cluster to contain samples from all batches and a cluster-specific linear correction that removes batch-specific shifts. Scanorama finds mutual nearest neighbors between pairs of batches in a reduced (randomized singular value decomposition) representation and merges the batches by translating samples along locally averaged differences between matched neighbors. Seurat 3 finds anchors, that is, mutual nearest neighbors between pairs of batches in a space obtained by canonical correlation analysis, and corrects each batch by weighted averages of the anchor differences. LIGER factorizes each nonnegative data matrix $\mathbf Y_\ell\in\mathbb R^{n_\ell\times p}$ as $\mathbf Y_\ell\approx\mathbf H_\ell(\mathbf W+\mathbf V_\ell)$, with factors $\mathbf W$ shared by all batches and batch-specific factors $\mathbf V_\ell$, and then aligns the loadings $\mathbf H_\ell$ by quantile normalization. In our notation, the first three methods approximate the batch effect by a translation, $\iota_\ell(x)\approx\iota(x)+\mathbf b_\ell(x)$ for a common embedding $\iota$, with $\mathbf b_\ell$ constant within clusters or varying slowly over neighborhoods, and LIGER approximates it by a shared linear factor model with batch-specific perturbations.
\end{itemize}
In contrast, the proposed method neither estimates the embeddings $\iota_\ell$ nor corrects the observations. It compares batches only through the cross-batch affinities in \eqref{eq_largekernelmatrix}, which allows nonlinear batch-specific embeddings $\iota_\ell$ and batch-specific sampling densities $\varrho_\ell$ (Assumptions \ref{assu_model} and \ref{assu_density}).
\end{rem}

\section{Calculations on manifolds}
{
In this section, we derive deterministic integral expansions for the cross-batch kernel $\widetilde K^{ij}$ defined in \eqref{eq_gs_cross_distance}. These expansions provide the main technical ingredients for the proofs of Theorems~\ref{thm_bias_hmvl}, \ref{thm_bias_hmvl2}, and~\ref{thm_varianceanalysis}. They extend the single-kernel expansions for $K(\|x-y\|_2^2/\epsilon)$ in \cite{singer2017spectral} to the cross-batch setting and may be of independent technical interest. Compared to the results in \cite{singer2017spectral},
the main new difficulty is that the source point $\iota_i(z)$ in general does not lie on the target manifold $\iota_j(\mathcal{M})$. Throughout this section, $C$ denotes a constant that may change from line to line. It depends only on $d$, $K$, the constants in Assumptions \ref{assu_density}, \ref{assu_gs_regularity}, \ref{assu_gs_localization} and \ref{assum_main}, and $\max_j\|\iota_j\|_{C^6(\mathcal{M})}$. The latter is finite because the $\iota_j$ are smooth embeddings of the compact manifold $\mathcal{M}$. In particular, $C$ does not depend on $i,j$, $z,$ and $\epsilon_{ij}$. Recall (\ref{eq_gs_cross_distance}). For notational simplicity, we denote {
\begin{equation}\label{eq_conventionone}
 \mathbf n_{ij}(z):=\iota_i(z)-\iota_j(\bar z^{ij}(z)), \ \ 
\eta_{ij}(z):=D^{ij}_{z}(\bar z^{ij}(z)) \equiv \|\mathbf n_{ij}(z)\|_2^2.
\end{equation} } 
Recall (\ref{eq_gs_distance_coefficients}). We define {\vspace*{-3pt}
\begin{equation}\label{eq_Vdef}
\small
\begin{split}
V^{ij}(z):=&
-\frac13\sum_{a_1,a_2=1}^{d}
\operatorname{Ric}_{a_1a_2}Q^{ij}_{a_1a_2}-\frac14\sum_{a_1,a_2,a_3,a_4=1}^{d}
G^{ij}_{a_1a_2a_3a_4}Q^{ij}_{a_1a_2}Q^{ij}_{a_3a_4} \raisetag{-10pt} \\
&+\frac16\sum_{a_1,\ldots,a_6=1}^{d}
E^{ij}_{a_1a_2a_3}E^{ij}_{a_4a_5a_6}
Q^{ij}_{a_1a_4}Q^{ij}_{a_2a_5}Q^{ij}_{a_3a_6}+\frac14\sum_{a_1,\ldots,a_6=1}^{d}
E^{ij}_{a_1a_2a_3}E^{ij}_{a_4a_5a_6}
Q^{ij}_{a_1a_2}Q^{ij}_{a_4a_5}Q^{ij}_{a_3a_6}\,,
\end{split} 
\end{equation} }
where $\mathrm{Ric}_{a_1a_2}$ denotes the components of the Ricci
tensor of the reference metric $\mathrm{g}$, evaluated at
$\bm{\xi}=0$ in the $\mathrm{g}$-normal coordinates centered at
$\bar z^{ij}(z)$ introduced in \eqref{eq_gs_distance_coefficients}.

The following lemma establishes bounds on the shifted kernel moments in (\ref{eq_gs_shifted_moments}). 

\begin{lem}\label{lem_momentproperty} Suppose Assumptions \ref{assu_model}, \ref{assu_gs_localization}, and \ref{assum_main} hold. Then the following statements hold uniformly over $1\le i\ne j\le\sK$ and $z\in\calM$. 
\begin{enumerate}
\item[(1).] Recall $m_r(s)$ in \eqref{eq_gs_shifted_moments}. For every $r\ge0$, there exists a constant $C_r>0$, depending only on $r$, $d$, and the constants in Assumption~\ref{assum_main}, such that for all $s \geq 0,$ $0<m_r(s)\le C_r.$  In addition, we have that
\begin{equation}\label{eq_controlmoments}
|m_r(s)-m_r(0)|\le C_r\min\{2,s\},\ \ s\ge0.
\end{equation}
\item[(2).] For every $r\ge0$, there exists a constant $C_r'>0$, depending only on $r$, $d$, and the constants in Assumption~\ref{assum_main}, such that for all $s \geq 0$
\[
m_r(s)\le C_r'm_0(s).
\]
\item[(3).] For every $r\ge0$ and $\varrho_*\ge1$, we have that for all $s \geq 0$
\[
\int_{\|\mathbf w\|_2\ge\varrho_*}
\|\bm w\|_2^r K(s+\|\bm w\|_2^2)\,\mathrm d\bm w
\le C_r'e^{-\alpha\varrho_*^2/4}m_0(s),
\]
where $\alpha>0$ is the constant in the tail-ratio condition of Assumption~\ref{assum_main}.
\item[(4).] Recall $\sks_{ij}(z)$ in (\ref{eq_sijnotation}).  For every $z'\in\calM$, we have that for $C_K$ in (\ref{eq_gs_kernel_conditions}) and some constant $C_0'>0$,  
\[
\widetilde K^{ij}(z,z')\le C_KK(\sks_{ij}(z)), \
\]
and for all $s \geq 0$
\begin{equation*}
m_0(s)\le C_0'K(s).
\end{equation*}
\end{enumerate}
\end{lem}
\begin{proof}
For part (1), according to the positivity and exponential decay of $K$ in Assumption~\ref{assum_main}, we see that for all $s \geq 0$
\[
0<K(s+\|\bm w\|_2^2)
\le C_Ke^{-\beta\|\bm w\|_2^2}.
\]
Therefore, using the definition in (\ref{eq_gs_shifted_moments}), we obtain that 
\begin{equation}\label{eq_hereandthere}
0<m_r(s)
\le C_K\int_{\mathbb R^d}
\|\bm w\|_2^r e^{-\beta\|\bm w\|_2^2}\,\mathrm d\bm w
=:C_r<\infty.
\end{equation}
To see (\ref{eq_controlmoments}), we can apply the fundamental theorem of calculus and Fubini's theorem to get
\[
m_r(s)-m_r(0)
=
\int_{\mathbb R^d}\|\bm w\|_2^r
\int_0^s K'(\sigma+\|\bm w\|_2^2)\,\mathrm d\sigma\,\mathrm d\bm w.
\]
Consequently, we have that
\[
|m_r(s)-m_r(0)|
\le sC_K\int_{\mathbb R^d}
\|\bm w\|_2^r e^{-\beta\|\bm w\|_2^2}\,\mathrm d\bm w
\le C_rs.
\]
On the other hand, (\ref{eq_hereandthere}) implies that 
\[
|m_r(s)-m_r(0)|\le m_r(s)+m_r(0)\le2C_r.
\]
This concludes the proof of part (1). 

To prove part (2), for any fixed $s\ge0,$ we denote
\[
k(u):=K(s+u),\qquad u\ge0.
\]
According to the definition of (\ref{eq_gs_shifted_moments}), in polar coordinates, with $u=\|\bm w\|_2^2$, we can write
\begin{equation}\label{eq_hereandhereandtehre}
\int_{\|\bm w\|_2\ge\varrho_*}
\|\bm w\|_2^r K(s+\|\bm w\|_2^2)\,\mathrm d\bm w
=
\frac{|\mathbb S^{d-1}|}{2}
\int_{\varrho_*^2}^{\infty}u^b k(u)\,\mathrm du, \ \
b:=\frac{r+d}{2}-1.
\end{equation}
This identity holds for every $\varrho_*\ge0$. In particular,
\begin{equation}\label{eq_m0redefinepolar}
m_0(s)
=
\frac{|\mathbb S^{d-1}|}{2}
\int_0^\infty u^a k(u)\,\mathrm du,
\qquad
a:=\frac d2-1>-1,
\end{equation}
and $b-a=r/2\ge0$.

According to Assumption~\ref{assum_main}, we have 
\[
k(u+v)\le C_Ke^{-\alpha v}k(u), \ \ k(u)\le C_Ke^{-\alpha u/2}k(u/2).
\]
Consequently, for every $T\ge1$, the substitution $u=2v$ yields
\begin{equation}\label{eq_basiccalcalcalcal}
\int_T^\infty u^b k(u)\,\mathrm du
\le
2^{b+1}C_K
\int_{T/2}^\infty v^b e^{-\alpha v}k(v)\,\mathrm dv.
\end{equation}

We now split the integral in (\ref{eq_hereandhereandtehre}) at $u=1$ with $\varrho_*=0$. Since $b\ge a$, we have $u^b\le u^a$ on $(0,1]$. Thus
\[
\int_0^1u^b k(u)\,\mathrm du
\le
\int_0^1u^a k(u)\,\mathrm du.
\]
In addition, applying (\ref{eq_basiccalcalcalcal}) with $T=1$, we have that for some constant $C>0$
\[
\int_1^\infty u^b k(u)\,\mathrm du
\le C\int_{1/2}^\infty v^a k(v)\,\mathrm dv
\le C\int_0^\infty v^a k(v)\,\mathrm dv,
\]
where we used the fact that $
\sup_{v\ge1/2}v^{b-a}e^{-\alpha v}<\infty.$ This concludes the proof in light of (\ref{eq_m0redefinepolar}).

For part (3), by taking $T=\varrho_*^2\ge 1$ in (\ref{eq_basiccalcalcalcal}), we have that 
\[
\int_{\varrho_*^2}^\infty u^b k(u)\,\mathrm du
\le
Ce^{-\alpha\varrho_*^2/4}
\int_0^\infty v^a k(v)\,\mathrm dv,
\]
where we used the fact that for $v\ge\varrho_*^2/2$
\[
v^b e^{-\alpha v}
=
v^a\bigl(v^{b-a}e^{-\alpha v/2}\bigr)e^{-\alpha v/2}
\le
Ce^{-\alpha\varrho_*^2/4}v^a.
\]
This concludes the proof in light of (\ref{eq_m0redefinepolar}).

Finally, for part (4), recalling the definitions in (\ref{eq_gs_cross_distance}), (\ref{eq_gs_nearest_geometry}), (\ref{eq_sijnotation}) and (\ref{eq_conventionone}), we have that 
\[
\frac{D^{ij}_{z}(z')}{\epsilon_{ij}}\ge
\frac{\eta_{ij}(z)}{\epsilon_{ij}}=\sks_{ij}(z).
\]
Applying the tail-ratio condition in Assumption \ref{assum_main} again, we obtain
\[
\widetilde K^{ij}(z,z')
\le
C_K
e^{-\alpha(D^{ij}_{z}(z')/\epsilon_{ij}-\sks_{ij}(z))}K(\sks_{ij}(z))
\le C_KK(\sks_{ij}(z)).
\]
Similarly, we have
\[
m_0(s)
\le
C_KK(s)\int_{\mathbb R^d}
e^{-\alpha\|\bm w\|_2^2}\,\mathrm d\bm w
=
C_K\left(\frac{\pi}{\alpha}\right)^{d/2}K(s).
\]
This completes the proof. 
\end{proof}

The next lemma establishes the bounds on the contributions outside local neighborhoods. These estimates will be used to control the remainders in the subsequent asymptotic expansions.

\begin{lem}\label{lem_boundexapnsion}
Suppose Assumptions \ref{assu_model}, \ref{assu_gs_localization}, and \ref{assum_main} hold. Then the following statements hold uniformly over $1\le i\ne j\le\sK$ and $z\in\calM$. 
\begin{enumerate}

\item[(1).] Let $\gamma\in(0,1/2)$ and define
\begin{equation}\label{eq_diskcircle}
Z_{\epsilon^\gamma}^{ij}(z)
:=
\left\{
z'\in\calM:
\|\iota_i(z)-\iota_j(z')\|_2<\epsilon^\gamma
\right\}.
\end{equation}
For every $N\ge0$, there exists a constant $C_N>0$, depending also on $\gamma$ and $\operatorname{vol}(\calM)$, such that, for $\widetilde{K}_{ij}$ in (\ref{eq_gs_cross_distance}) with $\epsilon_{ij}=\epsilon$ and every $f\in L^\infty(\calM)$,
\[
\int_{\calM\setminus Z_{\epsilon^\gamma}^{ij}(z)}
\epsilon^{-d/2}\widetilde K^{ij}(z,z')\left| f(z') \right|\,\mathrm dV(z')
\le C_N\|f\|_\infty\epsilon^N,
\qquad 0<\epsilon\le1.
\]

\item[(2)] Let $U$ be the neighborhood in Assumption~\ref{assu_gs_localization} associated with (\ref{eq_gs_morse_localization}). There exist some constant $C>0,$ such that for every $f\in L^\infty(\calM)$ and $\epsilon_{ij}=\epsilon>0,$ 
\[
\int_{\calM\setminus U}
\epsilon^{-d/2}\widetilde K^{ij}(z,z')|f(z')|\,\mathrm dV(z')
\le C\|f\|_\infty e^{-\alpha c_0/(2\epsilon)}m_0(\sks_{ij}(z)).
\]

\end{enumerate}
%
\end{lem}

\begin{proof}
For the proof of part (1), if $z'\notin Z_{\epsilon^\gamma}^{ij}(z)$, then according to the definitions of (\ref{eq_diskcircle}) and (\ref{eq_gs_cross_distance}), we have 
\[
\frac{D^{ij}_{z}(z')}{\epsilon}\ge\epsilon^{2\gamma-1}.
\]
Together with (\ref{eq_gs_kernel_conditions}), we see that $\widetilde K^{ij}(z,z')
\le C_Ke^{-\beta\epsilon^{2\gamma-1}}.$ It then follows that
\[
\int_{\calM\setminus Z_{\epsilon^\gamma}^{ij}(z)}
\epsilon^{-d/2}\widetilde K^{ij}(z,z')\left|f(z')\right|\,\mathrm dV(z')
\le
C_K\operatorname{vol}(\calM)\|f\|_\infty
\epsilon^{-d/2}e^{-\beta\epsilon^{2\gamma-1}}.
\]
Since $1-2\gamma>0$, for every fixed $N\ge0$,
\[
\sup_{0<\epsilon\le1}
\epsilon^{-d/2-N}
\exp\!\left(-\frac{\beta}{\epsilon^{1-2\gamma}}\right)
<\infty.
\]
This proves part (1).

For the proof of part (2), according to Assumption~\ref{assu_gs_localization}, for $z'\notin U$, we have that 
\[
\frac{D^{ij}_{z}(z')}{\epsilon}\ge\sigma, \ \sigma:=\sks_{ij}(z)+\frac{c_0}{\epsilon}.
\]
Set $v:=\frac{D^{ij}_{z}(z')}{\epsilon}-\sigma\ge0.$ By Assumption~\ref{assum_main}, we have that 
\begin{equation}\label{eq_haha1}
\widetilde K^{ij}(z,z')
=
K(\sigma+v)
\le C_Ke^{-\alpha v}K(\sigma)
\le C_KK(\sigma),
\end{equation}
where the last inequality follows from $v\ge0$. Moreover, for $0\le u\le c_0/(2\epsilon)$,
\[
K(\sigma)
\le
C_Ke^{-\alpha(c_0/\epsilon-u)}K(\sks_{ij}(z)+u)
\le
C_Ke^{-\alpha c_0/(2\epsilon)}K(\sks_{ij}(z)+u).
\]
Integrating this lower bound for $K(\sks_{ij}(z)+\|\bm w\|_2^2)$ over the ball $\{\bm w:\|\bm w\|_2^2\le c_0/(2\epsilon)\}$ in \eqref{eq_gs_shifted_moments}, we have that 
\[
m_0(\sks_{ij}(z))
\ge
|\mathcal B_1(0)|
\left(\frac{c_0}{2\epsilon}\right)^{d/2}
C_K^{-1}e^{\alpha c_0/(2\epsilon)}K(\sigma),
\]
where $|\mathcal B_1(0)|$ denotes the volume of the unit Euclidean ball in $\mathbb R^d$. Consequently, together with (\ref{eq_haha1}), for $z'\notin U$, we have that 
\[
\epsilon^{-d/2}\widetilde K^{ij}(z,z')
\le
C_K^2|\mathcal B_1(0)|^{-1}
\left(\frac{2}{c_0}\right)^{d/2}
e^{-\alpha c_0/(2\epsilon)}m_0(\sks_{ij}(z)).
\]
Integrating against $|f(z')|\,\mathrm dV(z')$, we can conclude the proof. 
\end{proof}

Using the moment and localization bounds in Lemmas \ref{lem_momentproperty} and \ref{lem_boundexapnsion}, we now derive the cross-batch kernel integral expansions needed for the bias analysis. The following lemma gives both a $z$-centered expansion with an explicit distortion error and an expansion around $\bar z^{ij}(z)$ with a remainder controlled relative to the kernel mass.

\begin{lem}\label{lem_kepexpansion}
Suppose Assumptions \ref{assu_model}, \ref{assu_density}, \ref{assu_sampling}, \ref{assu_gs_regularity}, \ref{assu_gs_localization} and \ref{assum_main} hold. Let $f\in C^4(\calM)$ and write
\begin{equation}\label{lema3shorthand}
\widehat f_j:=\frac{f}{\mathrm{J}_j},
\qquad
\mu:=\mu_{1,2}^{(0)},
\end{equation}
where we recall (\ref{eq_gs_induced_geometry}) and (\ref{eq_standardmoment}). 
Recall $H=H^{ij}(z)$, $Q=H^{-1}$, $E=E^{ij}, G=G^{ij},$ $V^{ij}(z)$, and $\mathcal L^{ij}_{z}$ in (\ref{eq_Vdef}) and (\ref{eq_differential}). Denote
\begin{equation}\label{eq_conventionhere}
[\mathcal{L}^{ij}_{z,V}f](\bar z^{ij}(z))
:=
[\mathcal{L}^{ij}_{z}f](\bar z^{ij}(z))
+
V^{ij}(z)f(\bar z^{ij}(z)).
\end{equation}
There exists $\epsilon_0>0$ such that, for every $1\le i\ne j\le\sK$, $z\in\calM$, and $0<\epsilon_{ij}=\epsilon\le\epsilon_0$, the following statements hold.
\begin{enumerate}
\item[(1).] The $z$-centered expansion is
\begin{equation}\label{eq_a2_z_centered_expansion}
\int_{\calM}
\epsilon^{-d/2}\widetilde K^{ij}(z,z')f(z')\,\rd V(z')
=
\widehat f_j(z)
+\frac{\epsilon\mu}{2d}
\bigl(\Delta_j\widehat f_j-w_j\widehat f_j\bigr)(z)
+\mathrm O\bigl(\epsilon^2+\mathfrak p_{ij}(z)\bigr),
\end{equation}
where we recall $w_j$ in (\ref{eq_gs_curvature}) and $\mathfrak p_{ij}(z)$ in (\ref{eq:np-z-offset}). 
\item[(2).] Recall (\ref{eq_gs_nearest_geometry}) and (\ref{eq_sijnotation}). Denote the short-hand notations 
\[
\bar z:=\bar z^{ij}(z),
\qquad
s:=\sks_{ij}(z)=\frac{\eta_{ij}(z)}{\epsilon}.
\]
The nearest-point $\bar{z}$-centered expansion is
\begin{equation}\label{eq_a2_nearest_point_expansion}
\int_{\calM}
\epsilon^{-d/2}\widetilde K^{ij}(z,z')f(z')\,\rd V(z')=\frac{1}{\sqrt{\det H}}
\left[
m_0(s)f(\bar z)
+\frac{\epsilon m_2(s)}{2d}
[\mathcal L^{ij}_{z,V}f](\bar z)
\right]
+\mathrm O\bigl(\epsilon^2m_0(s)\bigr). 
\end{equation}
\end{enumerate}

\end{lem}

\begin{proof}
We first prove \eqref{eq_a2_nearest_point_expansion}, then derive
\eqref{eq_a2_z_centered_expansion}. Till the end of the proof, for the notations in (\ref{eq_gs_nearest_geometry}), we fix $i,j,z$ and abbreviate
\begin{equation}\label{eq_simplenotation}
\epsilon=\epsilon_{ij},
\quad
\mathcal{D}=\mathcal{D}^{ij}_z,
\quad
\bar z=\bar z^{ij}(z),
\quad
\mathbf n=\mathbf n_{ij}(z),
\quad
\eta=\eta_{ij}(z),
\quad
s=\eta/\epsilon,
\end{equation}
and for the notations in (\ref{eq:np-z-offset})
\[
\mathfrak d=\mathfrak d_{ij}(z)
=\|\mathbf u_{ij}(z)\|_2,
\qquad
\mathfrak p=\mathfrak p_{ij}(z)
=\min\left\{1,\mathfrak d+\frac{\mathfrak d^2}{\epsilon}\right\}.
\]
 \vspace*{-12pt} 

\paragraph*{Proof of \eqref{eq_a2_nearest_point_expansion}} For notational simplicity, we denote 
\begin{equation}\label{haha3344}
I(\epsilon):=
\int_{\calM}
\epsilon^{-d/2}\widetilde K^{ij}(z,z')f(z')\,\rd V(z').
\end{equation}
For the neighborhood $U$ in Assumption~\ref{assu_gs_localization},  according to part (2) of Lemma \ref{lem_boundexapnsion}, we have that 
\begin{equation}\label{eq_a2_relative_localization}
\begin{split}
\left|
I(\epsilon)
-
\int_U
\epsilon^{-d/2}\widetilde K^{ij}(z,z')f(z')\,\rd V(z')
\right|
&\le
C\|f\|_\infty
e^{-\alpha c_0/(2\epsilon)}m_0(s)\\
&\le C\|f\|_\infty\epsilon^2m_0(s).
\end{split}
\end{equation}
It therefore remains to expand the integral over the neighborhood $U$; that is 
\begin{equation}\label{eq_keytostudy}
I_U(\epsilon)
:=
\int_U
\epsilon^{-d/2}\widetilde K^{ij}(z,z')f(z')\,\rd V(z'). 
\end{equation}

Recall the notations between (\ref{eq_gs_cross_distance}) and (\ref{eq_gs_morse_localization}). 
Choose $\rg$-normal coordinates $\bm\xi$ at $\bar z$. We then denote the reference volume as $\rd V=\vartheta(\bm\xi)\,\rd\bm\xi$
so that the normal-coordinate volume expansion can be written as
\begin{equation}\label{eq_a2_normal_volume}
\vartheta(\bm\xi)
=
1-\frac16\sum_{a_1,a_2=1}^d
\operatorname{Ric}_{a_1a_2}\xi_{a_1}\xi_{a_2}
+\mathrm O(\|\bm\xi\|_2^3).
\end{equation}
In particular,
$\vartheta(0)=1$ and $\partial_{a_1}\vartheta(0)=0$. Let $\Phi:\mathcal B_R(0)\to U$ be the Morse coordinate map in Assumption~\ref{assu_gs_localization} and put $\widehat\Phi:=\exp_{\bar z}^{-1}\circ\Phi$. 
Without loss of generality, by composing $\Phi$ with a coordinate reflection if necessary, we can assume
$\det\rd\widehat\Phi>0$. 

For $I_U(\epsilon)$ in (\ref{eq_keytostudy}), we apply the change of variable that $z'=\Phi(\bm v)$ to obtain
\begin{equation}\label{eq_a2_morse_integral}
I_U(\epsilon)=
\epsilon^{-d/2}
\int_{\mathcal B_R(0)}
K\left(\frac{\eta+\|\bm v\|_2^2}{\epsilon}\right)
\psi(\bm v)\,\rd\bm v,
\end{equation}
where 
\begin{equation}\label{eq_psidef}
\psi(\bm v)
:=
f(\Phi(\bm v))
\vartheta(\widehat\Phi(\bm v))
\det\rd\widehat\Phi(\bm v). 
\end{equation}
 According to Assumption \ref{assu_gs_localization}, we see that for some constant $C>0$
\begin{equation}\label{eq_a2_amplitude_bound}
\|\psi\|_{C^4(\mathcal B_R(0))}
\le C\|f\|_{C^4(\calM)}.
\end{equation}

Now we set $\bm v=\sqrt\epsilon\,\bm w$ and define
\begin{equation}\label{eq_bep}
\mathcal B_\epsilon
:=
\left\{
\bm w\in\mathbb R^d:
\|\bm w\|_2<R/\sqrt\epsilon
\right\}.
\end{equation}
Consequently, we can rewrite \eqref{eq_a2_morse_integral} as
\begin{equation}\label{eq_IUrewritten}
I_U(\epsilon)
=
\int_{\mathcal B_\epsilon}
K(s+\|\bm w\|_2^2)
\psi(\sqrt\epsilon\,\bm w)\,\rd\bm w.
\end{equation}
Applying Taylor expansion to $\psi(\cdot),$ under Assumption \ref{assu_gs_localization}, we can obtain that 
\begin{equation}\label{eq_taylorexpansionfinal}
\begin{split}
\psi(\bm v)
={}&
\psi(0)
+\sum_{a_1=1}^d\partial_{a_1}\psi(0)v_{a_1}+\frac12\sum_{a_1,a_2=1}^d
\partial_{a_1}\partial_{a_2}\psi(0)v_{a_1}v_{a_2}\\
&+\frac16\sum_{a_1,a_2,a_3=1}^d
\partial_{a_1}\partial_{a_2}\partial_{a_3}\psi(0)
v_{a_1}v_{a_2}v_{a_3}
+T(\bm v),
\end{split}
\end{equation}
where $|T(\bm v)| \le C\|\psi\|_{C^4}\|\bm v\|_2^4$. We point out that the linear and cubic terms integrate to zero as both
$\mathcal B_\epsilon$ and the kernel are invariant under $\bm w\mapsto-\bm w$. Moreover, by reflection and permutation symmetry, for any $1 \leq a_1, a_2 \leq d,$
\[
\int_{\mathcal B_\epsilon}
w_{a_1}w_{a_2}K(s+\|\bm w\|_2^2)\,\rd\bm w
=
\frac{\delta_{a_1a_2}}{d}
\int_{\mathcal B_\epsilon}
\|\bm w\|_2^2K(s+\|\bm w\|_2^2)\,\rd\bm w,
\]
where $\delta_{a_1a_2}=1$ if $a_1=a_2$ and $0$ otherwise. 

Recall (\ref{eq_hereandhereandtehre}) and (\ref{eq_gs_shifted_moments}). Take $\epsilon_0\le\min\{1,c_0/2,R^2\}$. For
$0<\epsilon\le\epsilon_0$,  applying part (3) of Lemma \ref{lem_momentproperty} with $\varrho_*=R/\sqrt\epsilon\ge1$, yields, for $r=0,2$ and $\mathcal{B}_\epsilon$ in (\ref{eq_bep})
\[
\left|
\int_{\mathcal B_\epsilon}
\|\bm w\|_2^rK(s+\|\bm w\|_2^2)\,\rd\bm w
-m_r(s)
\right|
\le
Ce^{-\alpha R^2/(4\epsilon)}m_0(s)
\le C\epsilon^2m_0(s).
\]
Similarly, for the remainder in (\ref{eq_taylorexpansionfinal}), we have that 
\[
\begin{split}
\left|
\int_{\mathcal B_\epsilon}
K(s+\|\bm w\|_2^2)
T(\sqrt\epsilon\,\bm w)\,\rd\bm w
\right|
&\le
C\|\psi\|_{C^4}\epsilon^2m_4(s)\le
C\|f\|_{C^4}\epsilon^2m_0(s),
\end{split}
\]
where the last inequality uses
\eqref{eq_a2_amplitude_bound} and part (2) of Lemma~\ref{lem_momentproperty}. Consequently, combining all the above discussions, for $I_U(\epsilon)$ in (\ref{eq_IUrewritten}), we have 
\begin{equation}\label{eq_a2_morse_expansion}
I_U(\epsilon)
=
m_0(s)\psi(0)
+\frac{\epsilon m_2(s)}{2d}\Delta_{\bm v}\psi(0)
+\mathrm O\bigl(\epsilon^2m_0(s)\bigr),
\end{equation}
where we used the short-hand notation $\Delta_{\bm v}
:=
\sum_{a=1}^d \partial^2/\partial v_a^2.$

To prove (\ref{eq_a2_nearest_point_expansion}), we need to identify those coefficients in (\ref{eq_a2_morse_expansion}). In what follows, we will prove that 
\begin{equation}\label{eq_coefficientsjustify}
\psi(0)=\frac{f(\bar z)}{\sqrt{\det H}}, \ \ \ \Delta_{\bm v}\psi(0)
=
\frac{[\mathcal L^{ij}_{z,V}f](\bar z)}{\sqrt{\det H}}.
\end{equation}
Let $P:=\rd\widehat\Phi(0)$ be the Jacobian matrix of the coordinate map at the origin, with entries $P_{ba}
=
\frac{\partial\widehat\Phi_b}{\partial v_a}(0).$
By the defining property of the Morse coordinates in Assumption \ref{assu_gs_localization}, we have that
\[
\mathcal D(\widehat\Phi(\bm v))
=
\eta+\|\bm v\|_2^2,
\qquad
\widehat\Phi(0)=0.
\] 
By differentiating both sides of the above equation with respect to $v_{a_1}$ and $v_{a_2}$ and evaluating at $\bm v=0$, we can obtain that
\[
2\delta_{a_1a_2}
=
\sum_{b_1,b_2=1}^d
\frac{\partial^2\mathcal D}
{\partial\xi_{b_1}\partial\xi_{b_2}}(0)
P_{b_1a_1}P_{b_2a_2}+
\sum_{b=1}^d
\frac{\partial\mathcal D}{\partial\xi_b}(0)
\frac{\partial^2\widehat\Phi_b}
{\partial v_{a_1}\partial v_{a_2}}(0).
\]
Recall $\mathcal D(\bm\xi)
:=D^{ij}_{z}(\exp_{\bar z}\bm\xi).$ Since $\bm\xi=0$ is a minimizer of $\mathcal D$, we find that the second sum of the above equation is zero. In addition, by the definition of $H$ in (\ref{eq_gs_distance_coefficients}), we have that
\[
\frac{\partial^2\mathcal D}
{\partial\xi_{b_1}\partial\xi_{b_2}}(0)
=
2H_{b_1b_2}.
\]
Combining the above arguments, we find that 
\[
2\delta_{a_1a_2}
=
2(P^\top HP)_{a_1a_2}.
\]
This implies that $P^\top HP=\mathbf I_d$ which also yields $(\det P)^2\det H=1.$ With the orientation chosen above, $\det P>0$, we readily obtain 
\[
\det P=\frac{1}{\sqrt{\det H}}.
\]

With the above preparation, we now justify the first identity in (\ref{eq_coefficientsjustify}). Recall from Assumption \ref{assu_gs_localization} and (\ref{eq_a2_normal_volume}) that $\Phi(0)=\bar z$, $\widehat\Phi(0)=0$, and $\vartheta(0)=1$.  Combining with the definition in (\ref{eq_psidef}), we prove that
\begin{equation}\label{eq_a2_psi_zero}
\psi(0)
=
f(\Phi(0))\vartheta(\widehat\Phi(0))\det P
=
f(\bar z)\det P
=
\frac{f(\bar z)}{\sqrt{\det H}}.
\end{equation}

We next establish the second identity in
\eqref{eq_coefficientsjustify}, namely
\begin{equation}\label{eq_a2_psi_laplacian}
\Delta_{\bm v}\psi(0)
=
\frac{[\mathcal L^{ij}_{z,V}f](\bar z)}{\sqrt{\det H}}.
\end{equation}
We first prepare some geometric discussions. Recall that 
\[
\bm\phi(\bm\xi):=\iota_j(\exp_{\bar z}\bm\xi), \ \
\mathbf n:=\iota_i(z)-\bm\phi(0)=\mathbf n_{ij}(z).
\]
For coordinate indices $a_1,\ldots,a_r\in\{1,\ldots,d\}$, we write $\bm\phi_{a_1\cdots a_r}
:=
\partial_{a_1}\cdots\partial_{a_r}\bm\phi(0).$ We point out that all inner products between ambient vectors below are Euclidean inner products in $\mathbb R^p$. Using the identity that
\[
\mathcal D(\bm\xi)
=
\|\iota_i(z)-\bm\phi(\bm\xi)\|_2^2,
\]
we can obtain 
\[
\partial_{a_1}\mathcal D(\bm\xi)
=
-2\left\langle
\iota_i(z)-\bm\phi(\bm\xi),
\partial_{a_1}\bm\phi(\bm\xi)
\right\rangle_{\mathbb R^p}.
\]
At $\bm\xi=0$, the derivative vanishes, so that
$\langle\mathbf n,\bm\phi_{a_1}\rangle=0$.  Using the definitions of $H,E,G$ in (\ref{eq_gs_distance_coefficients}), it is straightforward to see that 
\begin{equation}\label{eq_a2_H_explicit}
H_{a_1a_2}
=
\langle\bm\phi_{a_1},\bm\phi_{a_2}\rangle
-\langle\mathbf n,\bm\phi_{a_1a_2}\rangle,
\end{equation}
\begin{equation}\label{eq_a2_E_explicit}
E_{a_1a_2a_3}
=
\langle\bm\phi_{a_1},\bm\phi_{a_2a_3}\rangle
+\langle\bm\phi_{a_2},\bm\phi_{a_1a_3}\rangle+\langle\bm\phi_{a_3},\bm\phi_{a_1a_2}\rangle
-\langle\mathbf n,\bm\phi_{a_1a_2a_3}\rangle,
\end{equation}
and
\begin{equation}\label{eq_a2_G_explicit}
\begin{split}
G_{a_1a_2a_3a_4}
={}&
\langle\bm\phi_{a_1a_2},\bm\phi_{a_3a_4}\rangle
+\langle\bm\phi_{a_1a_3},\bm\phi_{a_2a_4}\rangle
+\langle\bm\phi_{a_1a_4},\bm\phi_{a_2a_3}\rangle+\langle\bm\phi_{a_1},\bm\phi_{a_2a_3a_4}\rangle
+\langle\bm\phi_{a_2},\bm\phi_{a_1a_3a_4}\rangle\\
&+\langle\bm\phi_{a_3},\bm\phi_{a_1a_2a_4}\rangle
+\langle\bm\phi_{a_4},\bm\phi_{a_1a_2a_3}\rangle-\langle\mathbf n,\bm\phi_{a_1a_2a_3a_4}\rangle.
\end{split} \raisetag{-20pt}
\end{equation}
We note that $E$ and $G$ are fully symmetric. According to the smoothness of the  embeddings and the compactness of $\calM,$ we have that $\mathbf n$, $E$, and $G$ are uniformly bounded. Together with Assumption~\ref{assu_gs_localization}, we see that 
\begin{equation}\label{eq_a2_uniform_geometric_bounds}
\begin{split}
&\mathsf c_2^{-1}\mathbf I_d
\preceq Q\preceq
\mathsf c_1^{-1}\mathbf I_d,
\qquad
\mathsf c_1^{d/2}\le\sqrt{\det H}
\le\mathsf c_2^{d/2},\\
&|V^{ij}(z)|
+\max_{a_1,\ldots,a_3}|E_{a_1a_2a_3}|
+\max_{a_1,\ldots,a_4}|G_{a_1a_2a_3a_4}|
\le C,
\end{split}
\end{equation}
where we recall the definition in (\ref{eq_Vdef}). In light of (\ref{eq_differential}), we conclude that
the coefficients of $\mathcal L^{ij}_{z}$ are uniformly bounded.

Recall (\ref{eq_simplenotation}). Using Taylor expansion, we can obtain that 
\begin{equation}\label{eq_a2_distance_taylor}
\begin{split}
\mathcal D(\bm\xi)
={}&
\eta
+\sum_{a_1,a_2=1}^d
H_{a_1a_2}\xi_{a_1}\xi_{a_2}+\frac13\sum_{a_1,a_2,a_3=1}^d
E_{a_1a_2a_3}\xi_{a_1}\xi_{a_2}\xi_{a_3}\\
&+\frac1{12}\sum_{a_1,\ldots,a_4=1}^d
G_{a_1a_2a_3a_4}
\xi_{a_1}\xi_{a_2}\xi_{a_3}\xi_{a_4}
+\mathcal D_5(\bm\xi)
+\mathrm O(\|\bm\xi\|_2^6),
\end{split}
\end{equation}
where $\mathcal D_5$ is homogeneous of degree five.

We now proceed to the proof. Denote the sublevel set
\begin{equation}\label{eq_omegarr}
\Omega_{\mathsf{r}}
:=
\{z'\in\calM:D^{ij}_{z}(z')<\eta+\mathsf{r}^2\},
\end{equation}
and choose $0<\mathsf{r}<\min\{R,\sqrt{c_0}\}$. By the gap condition in Assumption~\ref{assu_gs_localization}, we have that 
\[
D^{ij}_{z}(z')\ge\eta+c_0>\eta+\mathsf{r}^2,
\qquad z'\notin U.
\]
Consequently, we have $\Omega_{\mathsf{r}}\subset U$. Moreover, the Morse coordinate identity in Assumption \ref{assu_gs_localization} gives that
\[
D^{ij}_{z}(\Phi(\bm v))<\eta+\mathsf{r}^2
\quad\Longleftrightarrow\quad
\|\bm v\|_2<\mathsf{r}.
\]
Since $\Phi:\mathcal B_R(0)\to U$ is a diffeomorphism, it follows that
$\Omega_{\mathsf{r}}=\Phi(\mathcal B_{\mathsf{r}}(0))$. Define $\mathcal{V}_f(\mathsf r):=\int_{\Omega_{\mathsf r}}f(z')\,\mathrm{d}V(z')$. Changing variables $z'=\Phi(\bm v)$ and using the definition of $\psi$ in \eqref{eq_psidef}, we therefore obtain
\begin{equation}\label{eq_hhahahahahha}
\mathcal V_f(\mathsf{r})
=
\int_{\Omega_{\mathsf{r}}}f(z')\,\rd V(z')
=
\int_{\mathcal B_{\mathsf{r}}(0)}\psi(\bm v)\,\rd\bm v.
\end{equation}

Together with \eqref{eq_taylorexpansionfinal}, we find that
\begin{equation}\label{eq_a3_sublevel_morse}
\mathcal V_f(\mathsf{r})
=
|\mathbb S^{d-1}|
\left[
\frac{\mathsf{r}^d}{d}\psi(0)
+
\frac{\mathsf{r}^{d+2}}{2d(d+2)}\Delta_{\bm v}\psi(0)
\right]
+
\mathrm O\bigl(\|f\|_{C^4}r^{d+4}\bigr).
\end{equation}
Here we used the fact that the odd terms in the expansion (\ref{eq_taylorexpansionfinal}) vanish,  
\[
\int_{\mathcal B_r(0)}v_{a_1}v_{a_2}\,\rd\bm v
=
\frac{|\mathbb S^{d-1}|r^{d+2}}{d(d+2)}
\delta_{a_1a_2},
\]
and \eqref{eq_a2_amplitude_bound} to control the integrated remainder term. 

To prove (\ref{eq_a2_psi_laplacian}), we will derive another expansion for $\mathcal V_f(\mathsf{r})$ by computing the same sublevel integral in the normal coordinates $\bm\xi$. For $\bm\omega\in\mathbb S^{d-1}$, denote $\bm b(\bm\omega):=H^{-1/2}\bm\omega, $ and use the radial coordinates
\[
\bm\xi=t\bm b(\bm\omega), \ \ t\ge0.
\]
It is easy to check that the corresponding Euclidean volume element is
\begin{equation}\label{eq_dxi}
\rd\bm\xi
=
\frac{t^{d-1}}{\sqrt{\det H}}\,
\rd t\,\rd S(\bm\omega),
\end{equation}
where $\rd S$ denotes the surface measure on $\mathbb S^{d-1}$. Now we define
\[
A_3(\bm\omega)
:=
\frac13
\sum_{a_1,a_2,a_3=1}^d
E_{a_1a_2a_3}
b_{a_1}b_{a_2}b_{a_3}, \ \ 
A_4(\bm\omega)
:=
\frac1{12}
\sum_{a_1,\ldots,a_4=1}^d
G_{a_1a_2a_3a_4}
b_{a_1}b_{a_2}b_{a_3}b_{a_4}.
\]
With a slight abuse of notation, the dependence of $b_{a_\nu}$ on $\bm\omega$ is suppressed in these component expressions. Since
$\bm b^\top H\bm b=1$, we see that 
\eqref{eq_a2_distance_taylor} yields
\begin{equation}\label{eq_a3_radial_distance}
\mathcal D(t\bm b(\bm\omega))-\eta
=
t^2+t^3A_3(\bm\omega)+t^4A_4(\bm\omega)
+\mathrm O(t^5).
\end{equation}
In addition, for each direction $\bm\omega\in\mathbb S^{d-1}$, the boundary radius $t_{\mathsf r}(\bm\omega)$ is determined by
\begin{equation}\label{eq_originaleq}
\mathcal D\bigl(t_{\mathsf r}(\bm\omega)\bm b(\bm\omega)\bigr)-\eta
=\mathsf r^2.
\end{equation}
For sufficiently small $\mathsf{r}$, each ray meets the boundary of the sublevel set at a unique positive radius $t_\mathsf{r}(\bm\omega)$. Indeed, the sublevel sets shrink to the unique minimizer, and the radial derivative of the right-hand side of
\eqref{eq_a3_radial_distance} is $2t+\mathrm O(t^2)>0$ for small $t>0$. More precisely, on $\Omega_{\mathsf r}$ we have $\bm\xi=\widehat\Phi(\bm v)$ with $\|\bm v\|_2<\mathsf r$, so $\|\bm\xi\|_2\le L\mathsf r$ by the bound $\|\widehat\Phi\|_{C^5}\le L$ in Assumption \ref{assu_gs_localization}. Thus, in the coordinates $\bm\xi$, $\Omega_{\mathsf r}$ lies in the ball of radius $L\mathsf r$. On that ball, $t\mapsto\mathcal{D}(t\bm b(\bm\omega))-\eta$ is strictly increasing, uniformly in $\bm\omega$, once $\mathsf r$ is small. Recall (\ref{eq_omegarr}). Hence, $\Omega_{\mathsf r}=\{t\bm b(\bm\omega):0\le t<t_{\mathsf r}(\bm\omega)\}$. Substituting
\[
t_\mathsf{r}(\bm\omega)
=
r+\lambda_1(\bm\omega)\mathsf{r}^2
+\lambda_2(\bm\omega)\mathsf{r}^3+\mathrm O(\mathsf{r}^4), 
\]
into (\ref{eq_originaleq}),  with (\ref{eq_a3_radial_distance}), we have that
\[
2\lambda_1+A_3=0, \ \ \lambda_1^2+2\lambda_2+3A_3\lambda_1+A_4=0.
\]
Consequently, we have 
\begin{equation}\label{eq_a3_radial_boundary}
t_\mathsf{r}(\bm\omega)
=
\mathsf{r}-\frac12A_3(\bm\omega)\mathsf{r}^2
+
\left[
\frac58A_3(\bm\omega)^2-\frac12A_4(\bm\omega)
\right]\mathsf{r}^3
+\mathrm O(\mathsf{r}^4).
\end{equation}

For the amplitude in normal coordinates, for notational simplicity, we denote
\[
f_0:=f(\bar z),\ \
f_{a_1}:=
\partial_{a_1}(f\circ\exp_{\bar z})(0), \ \
f_{a_1a_2}:=
\partial_{a_1}\partial_{a_2}
(f\circ\exp_{\bar z})(0).
\]
Moreover, we denote
\[
F_1(\bm\omega)
:=
\sum_{a_1=1}^df_{a_1}b_{a_1}, \ \ 
F_2(\bm\omega)
:=
\frac12\sum_{a_1,a_2=1}^d
f_{a_1a_2}b_{a_1}b_{a_2}
-
\frac{f_0}{6}\sum_{a_1,a_2=1}^d
\operatorname{Ric}_{a_1a_2}b_{a_1}b_{a_2}.
\]
Based on the Taylor expansion of $f\circ\exp_{\bar z}$ and the volume expansion
\eqref{eq_a2_normal_volume}, we have that 
\[
f(\exp_{\bar z}(t\bm b(\bm\omega)))
\vartheta(t\bm b(\bm\omega))
=
f_0+tF_1(\bm\omega)+t^2F_2(\bm\omega)
+\mathrm O\bigl(\|f\|_{C^3}t^3\bigr).
\]
Together with (\ref{eq_hhahahahahha}), we have that 
\[
\begin{split}
\mathcal V_f(\mathsf{r})
=
\frac1{\sqrt{\det H}}
\int_{\mathbb S^{d-1}}
\left[
\frac{f_0}{d}t_\mathsf{r}^d
+\frac{F_1}{d+1}t_\mathsf{r}^{d+1}
+\frac{F_2}{d+2}t_\mathsf{r}^{d+2}
\right]\rd S
+
\mathrm O\bigl(\|f\|_{C^3}\mathsf{r}^{d+3}\bigr).
\end{split}
\]
Using \eqref{eq_a3_radial_boundary}, the expression inside the integral can be further expanded as 
\[
\begin{split}
\frac{f_0}{d}\sr^d
&+
\left(
\frac{F_1}{d+1}-\frac{f_0A_3}{2}
\right)\sr^{d+1}\\
&+
\left[
\frac{F_2}{d+2}
-\frac{A_3F_1}{2}
+\frac{f_0(d+4)}8A_3^2
-\frac{f_0}{2}A_4
\right]\sr^{d+2}
+\mathrm O\bigl(\|f\|_{C^3}\sr^{d+3}\bigr).
\end{split}
\]
Note that since both $F_1$ and $A_3$ are odd under
$\bm\omega\mapsto-\bm\omega$, so the term of order $\sr^{d+1}$ integrates to zero.

For a function $h$ on the unit sphere, denote its normalized surface average by
\[
\operatorname{Av}(h)
:=
\frac1{|\mathbb S^{d-1}|}
\int_{\mathbb S^{d-1}}h(\bm\omega)\,\rd S(\bm\omega).
\]
With such a convention, we have therefore obtained
\begin{equation}\label{eq_a3_sublevel_normal}
\begin{split}
\mathcal V_f(\sr)
=
\frac{|\mathbb S^{d-1}|}{\sqrt{\det H}}
\Bigg[
\frac{f_0}{d}\sr^d
+\sr^{d+2}
\Bigg\{
&\frac{\operatorname{Av}(F_2)}{d+2}
-\frac12\operatorname{Av}(A_3F_1)\\
&+\frac{f_0(d+4)}8\operatorname{Av}(A_3^2)
-\frac{f_0}{2}\operatorname{Av}(A_4)
\Bigg\}
\Bigg]
+\mathrm O\bigl(\|f\|_{C^3}\sr^{d+3}\bigr).
\end{split} \raisetag{-20pt}
\end{equation}
Comparing the coefficients of $\sr^{d+2}$ in
\eqref{eq_a3_sublevel_morse} and
\eqref{eq_a3_sublevel_normal}, using
\eqref{eq_a2_psi_zero}, we have that 
\begin{equation}\label{eq_a3_laplacian_spherical}
\begin{split}
\Delta_{\bm v}\psi(0)
=
\frac1{\sqrt{\det H}}
\Bigg[
&2d\,\operatorname{Av}(F_2)
-d(d+2)\operatorname{Av}(A_3F_1)\\
&+\frac{f_0d(d+2)(d+4)}4
\operatorname{Av}(A_3^2)
-f_0d(d+2)\operatorname{Av}(A_4)
\Bigg].
\end{split}
\end{equation}

It remains to evaluate the spherical averages in (\ref{eq_a3_laplacian_spherical}). Recall $\bm b(\bm\omega):=H^{-1/2}\bm\omega$ and
$\sum_{a=1}^d\omega_a^2=1$. After the linear transformation, it is easy to see that $\operatorname{Av}(b_{a_1}b_{a_2})
=Q_{a_1a_2}/d,$
\[
\begin{split}
\operatorname{Av}(b_{a_1}b_{a_2}b_{a_3}b_{a_4})
=
\frac1{d(d+2)}
\left(
Q_{a_1a_2}Q_{a_3a_4}
+Q_{a_1a_3}Q_{a_2a_4}
+Q_{a_1a_4}Q_{a_2a_3}
\right),
\end{split}
\]
and
\[
\operatorname{Av}
\left(\prod_{\nu=1}^6b_{a_\nu}\right)
=
\frac1{d(d+2)(d+4)}
\sum_{\pi\in\mathcal P_2(6)}
\prod_{\{\nu,\nu'\}\in\pi}Q_{a_\nu a_{\nu'}}.
\]
Here $\mathcal P_2(6)$ is the set of the fifteen partitions of
$\{1,\ldots,6\}$ into three unordered pairs. The normalization constants follow by contracting two indices in each rotationally invariant moment tensor and using
$\|\bm\omega\|_2^2=1$. The above calculations imply that
\[
\operatorname{Av}(F_2)
=
\frac1{2d}\sum_{a_1,a_2=1}^d
Q_{a_1a_2}f_{a_1a_2}
-
\frac{f_0}{6d}\sum_{a_1,a_2=1}^d
\operatorname{Ric}_{a_1a_2}Q_{a_1a_2},
\]
\[
\operatorname{Av}(A_3F_1)
=
\frac1{d(d+2)}
\sum_{a_1,\ldots,a_4=1}^d
Q_{a_1a_2}Q_{a_3a_4}
E_{a_2a_3a_4}f_{a_1}, \ \ 
\operatorname{Av}(A_4)
=
\frac1{4d(d+2)}
\sum_{a_1,\ldots,a_4=1}^d
G_{a_1a_2a_3a_4}
Q_{a_1a_2}Q_{a_3a_4}.
\]
For the remaining average in (\ref{eq_a3_laplacian_spherical}), we define
\[
T_1
:=
\sum_{a_1,\ldots,a_6=1}^d
E_{a_1a_2a_3}E_{a_4a_5a_6}
Q_{a_1a_4}Q_{a_2a_5}Q_{a_3a_6},
\]
and
\[
T_2
:=
\sum_{a_1,\ldots,a_6=1}^d
E_{a_1a_2a_3}E_{a_4a_5a_6}
Q_{a_1a_2}Q_{a_4a_5}Q_{a_3a_6}.
\]
By the symmetry of $E$, the six pairings that match all three indices between the two copies contribute $6T_1$, while the nine with one pair inside each copy contribute $9T_2$.  Therefore, we have that 
\[
\operatorname{Av}(A_3^2)
=
\frac{6T_1+9T_2}{9d(d+2)(d+4)}.
\]

Substituting the above calculations back into
\eqref{eq_a3_laplacian_spherical} yields that
\[
\begin{split}
\Delta_{\bm v}\psi(0)
=
\frac1{\sqrt{\det H}}
\Bigg[
&\sum_{a_1,a_2=1}^d
Q_{a_1a_2}f_{a_1a_2}-
\sum_{a_1,\ldots,a_4=1}^d
Q_{a_1a_2}Q_{a_3a_4}
E_{a_2a_3a_4}f_{a_1}\\
&+
f_0\left\{
-\frac13\sum_{a_1,a_2=1}^d
\operatorname{Ric}_{a_1a_2}Q_{a_1a_2}
-\frac14\sum_{a_1,\ldots,a_4=1}^d
G_{a_1a_2a_3a_4}Q_{a_1a_2}Q_{a_3a_4}
+\frac{T_1}{6}+\frac{T_2}{4}
\right\}
\Bigg].
\end{split}
\]
According to the definitions \eqref{eq_Vdef} and \eqref{eq_differential}, the expression in brackets is
\[
[\mathcal L^{ij}_{z}f](\bar z)+V^{ij}(z)f(\bar z)
=
[\mathcal L^{ij}_{z, V}f](\bar z),
\]
where we used the convention in (\ref{eq_conventionhere}). This proves \eqref{eq_a2_psi_laplacian} and hence (\ref{eq_coefficientsjustify}).

Combining (\ref{eq_coefficientsjustify}),
\eqref{eq_a2_morse_expansion}, and
\eqref{eq_a2_relative_localization}, we complete the proof of
\eqref{eq_a2_nearest_point_expansion} for each fixed $z \in \mathcal{M}$.  The uniform relative remainder follows from
\eqref{eq_a2_amplitude_bound},
\eqref{eq_a2_uniform_geometric_bounds}, and the relative estimates of Lemma~\ref{lem_momentproperty}. This completes the proof of \eqref{eq_a2_nearest_point_expansion}.
\medskip
\paragraph*{Proof of \eqref{eq_a2_z_centered_expansion}} For notational simplicity, in light of (\ref{haha3344}) and \eqref{eq_defnalpha}, we can rewrite the proved (\ref{eq_a2_nearest_point_expansion}) as 
\begin{equation}\label{eq_a2_relative_expansion}
I(\epsilon)
=
\alpha_{ij}(z)
\left[
f(\bar z)
+t_{ij}(z)[\mathcal L^{ij}_{z,V}f](\bar z)
+\mathrm O\bigl(\|f\|_{C^4}\epsilon^2\bigr)
\right],
\end{equation}
where we denote
\[
t_{ij}(z)
:=
\frac{\epsilon_{ij}m_2(\sks_{ij}(z))}
{2d\,m_0(\sks_{ij}(z))}.
\]
We point out that according to part~(2) of Lemma~\ref{lem_momentproperty}, we have that
\begin{equation}\label{eq_a2_time_bound}
0<t_{ij}(z)\le\frac{C_2'}{2d}\epsilon_{ij}.
\end{equation}
To facilitate the proof, we first compute the coefficients in the expansion when $\mathbf n=0$, and then estimate the changes needed to express the nearest-point expansion at $z$ rather than $\bar z$ using (\ref{eq_a2_relative_expansion}).

As discussed below (\ref{eq_gs_induced_geometry}), for $q\in\calM$, let $M_j(q)$ be the matrix of $\rg_j$ in a
$\rg$-orthonormal basis $\{\mathbf e_a\}_{a=1}^d$ of $T_q\calM$ in the sense that 
\[
M_j(q)
:=
\left[
\left\langle
\rd\iota_j(q)\mathbf e_{a_1},
\rd\iota_j(q)\mathbf e_{a_2}
\right\rangle_{\mathbb R^p}
\right]_{a_1,a_2=1}^d.
\]
For $\|\mathbf v\|_{\rg}=1$, according to
Assumption~\ref{assu_gs_regularity}, we have that for sufficiently small $t>0$
\[
\frac{\|\iota_j(\exp_q(t\mathbf v))-\iota_j(q)\|_2}{t}
\ge c_\iota. 
\]
Setting $t\to0$, under Assumption \ref{assu_gs_regularity}, we have that 
\[
c_\iota
\le\|\rd\iota_j(q)\mathbf v\|_2
\le C_\iota.
\]
Consequently, we can conclude that
\begin{equation}\label{eq_a2_induced_metric_bounds}
c_\iota^2\mathbf I_d\preceq M_j(q)\preceq C_\iota^2\mathbf I_d; \ \
c_\iota^d\le \mathrm{J}_j(q)\le C_\iota^d, \ \text{where} \ \mathrm{J}_j(q):=\sqrt{\det M_j(q)}.
\end{equation}

If $\mathbf u_{ij}(z)=0$, then $D^{ij}_{z}(z)=0$. For the conventions in (\ref{eq_simplenotation}), based on the  uniqueness of the minimizer in Assumption \ref{assu_gs_localization} and \eqref{eq_a2_H_explicit}, we have 
\begin{equation}\label{eq_a2_zero_distortion_geometry}
\bar z=z,\qquad
\mathbf n=0,\qquad
\eta=0,\qquad s=0, \qquad 
H=M_j(z),\qquad
\sqrt{\det H}=\mathrm{J}_j(z).
\end{equation}
Recall (\ref{eq_differential}). For any $q\in\calM$, denote by
$\mathcal L^{(0)}_{j,q}$ the operator $\mathcal{L}^{ij}_{z,V}$ in \eqref{eq_conventionhere} built from the target embedding $\iota_j$ alone at the base point $q$ with zero offset, i.e., with $(\bar z,\mathbf{n})$ replaced by $(q,0)$ in \eqref{eq_a2_H_explicit}--\eqref{eq_a2_G_explicit}, using $\mathrm{g}$-normal coordinates at $q$ and the reference metric $\mathrm{g}$.

Recall from (\ref{lema3shorthand}) that $\widehat f_j=f/\rJ_j$ and consider
\begin{equation}\label{eq_expansionone}
I_0(\epsilon)
:=
\int_{\calM}
\epsilon^{-d/2}
K\left(
\frac{\|\iota_j(q)-\iota_j(z')\|_2^2}{\epsilon}
\right)f(z')\,\rd V(z').
\end{equation}
Using (\ref{eq_gs_induced_geometry}), we can also write
\begin{equation}\label{eq_expansiontwo}
I_0(\epsilon)
=
\int_{\calM}
\epsilon^{-d/2}
K\left(
\frac{\|\iota_j(q)-\iota_j(z')\|_2^2}{\epsilon}
\right)\widehat f_j(z')\,\rd V_j(z').
\end{equation}

We first work with (\ref{eq_expansionone}).
Define $D_0(z'):=\|\iota_j(q)-\iota_j(z')\|_2^2.$
Since $\iota_j$ is injective, $D_0$ has the unique minimum $D_0(q)=0$. In addition, its Hessian matrix in $\rg$-normal coordinates at $q$ is $2M_j(q)$, which is positive definite by \eqref{eq_a2_induced_metric_bounds}. Thus a local Morse chart exists. Moreover, the lower distance bound in \eqref{eq_gs_regular_embeddings} gives $D_0(z')\ge c_\iota^2d_{\rg}(q,z')^2.$ Consequently, outside a sufficiently small neighborhood of $q$, the function $D_0$ is bounded away from its minimum. These facts imply that Assumption \ref{assu_gs_localization} holds and we can apply \eqref{eq_a2_nearest_point_expansion} to study $I_0(\epsilon)$ in (\ref{eq_expansionone}). For this calculation, using (\ref{eq_a2_zero_distortion_geometry}), we can conclude from (\ref{eq_a2_nearest_point_expansion}) that
\[
I_0(\epsilon)
=
\frac1{\rJ_j(q)}
\left[
m_0(0)f(q)
+\frac{\epsilon m_2(0)}{2d}
[\mathcal L^{(0)}_{j,q}f](q)
\right]
+\mathrm O\bigl(\epsilon^2m_0(0)\bigr).
\]
Finally, using $m_0(0)=1$ and $m_2(0)=\mu$ from \eqref{eq_gs_shifted_moments}, we obtain
\begin{equation}\label{eq_a2_zero_offset_reference}
I_0(\epsilon)
=
\frac1{\rJ_j(q)}
\left[
f(q)+\frac{\epsilon\mu}{2d}
[\mathcal L^{(0)}_{j,q}f](q)
\right]
+\mathrm O(\epsilon^2).
\end{equation}

Next, we work with (\ref{eq_expansiontwo}). We now express the same integral using $\rg_j$ and $\rd V_j$, retaining the same kernel $K$. In this calculation, $\iota_j$ is an isometric embedding of $(\mathcal{M},\rg_j)$ by (\ref{eq_bracketdefinition}). Use $\rg_j$-normal coordinates at $q$ and write $\bm\phi(\bm\xi)
=
\iota_j(\exp_q^{\rg_j}\bm\xi).$ We denote by $\mathcal{L}^{\mathrm{g}_j}_{j,q}$, and by $\mathcal{L}^{0,\mathrm{g}_j}_{j,q}$ for its part without potential, the operator built by the same formulas, but in these $\mathrm{g}_j$-normal coordinates and with the Ricci tensor $\mathrm{Ric}^{(j)}$ of $\mathrm{g}_j$. The corresponding coefficients with this metric satisfy $H=Q=\mathbf I_d$.
Moreover,
$\langle\bm\phi_{a_1},\bm\phi_{a_2a_3}\rangle=0$ at zero, as the Christoffel symbols vanish in normal coordinates. Consequently, we have  $E=0$, and $\bm\phi_{a_1a_2}
=\Second_j(
\widetilde{\mathbf e}_{a_1},
\widetilde{\mathbf e}_{a_2}),$
where $\{\widetilde{\mathbf e}_a\}_{a=1}^d$ is a
$\rg_j$-orthonormal tangent frame.

Setting $a_2=a_1$ and $a_4=a_3$ in
\eqref{eq_a2_G_explicit}, with $\nb=\mathbf{0}$, we see that 
\begin{equation}\label{eq_a2_G_trace_before_curvature}
\begin{split}
\sum_{a_1,a_3=1}^dG_{a_1a_1a_3a_3}
={}&
\|\operatorname{tr}\Second_j\|_2^2
+2\|\Second_j\|_\rF^2+
4\sum_{a_1,a_3=1}^d
\langle\bm\phi_{a_1},\bm\phi_{a_1a_3a_3}\rangle.
\end{split}
\end{equation}

We evaluate the last term in \eqref{eq_a2_G_trace_before_curvature} by computing the second derivatives of the metric in two ways. All quantities below are evaluated at the origin of the chosen $\rg_j$-normal coordinates, corresponding to $q$. First, the normal-coordinate metric expansion gives, for each $a_1,a_3\in\{1,\ldots,d\}$,
\[
\frac{\partial^2(\rg_j)_{a_1a_1}}{\partial\xi_{a_3}^2}(0)
=
-\frac23 R^{(j)}_{a_1a_3a_1a_3}.
\]
Here $R^{(j)}_{a_1a_3a_2a_4}$ denotes a component of the Riemann curvature tensor of $\rg_j$ at $q$, expressed in the chosen $\rg_j$-normal coordinates.
Since the scalar curvature $\mathsf{s}_j$ is the contraction
\[
\mathsf{s}_j=\sum_{a_1,a_3=1}^d R^{(j)}_{a_1a_3a_1a_3},
\]
we conclude that 
\begin{equation}\label{eq_a3_metric_curvature_trace}
\sum_{a_1,a_3=1}^d
\frac{\partial^2(\rg_j)_{a_1a_1}}{\partial\xi_{a_3}^2}(0)
=
-\frac23\mathsf{s}_j.
\end{equation}
Second, for the metric induced by the embedding, we see that 
\[
(\rg_j)_{a_1a_1}(\bm\xi)
=
\langle\partial_{a_1}\bm\phi(\bm\xi),
\partial_{a_1}\bm\phi(\bm\xi)\rangle_{\mathbb R^p}.
\]
Differentiating both sides of the above equation twice, we obtain that  
\[
\frac{\partial^2(\rg_j)_{a_1a_1}}{\partial\xi_{a_3}^2}(0)
=
2\|\bm\phi_{a_1a_3}\|_2^2
+
2\langle\bm\phi_{a_1},\bm\phi_{a_1a_3a_3}\rangle_{\mathbb R^p}.
\]
In these normal coordinates,
$\bm\phi_{a_1a_3}=\Second_j(\widetilde{\mathbf e}_{a_1},
\widetilde{\mathbf e}_{a_3})$. Consequently, 
\[
\sum_{a_1,a_3=1}^d\|\bm\phi_{a_1a_3}\|_2^2
=
\|\Second_j\|_\rF^2.
\]
Summing the differentiated embedding formula and comparing with
\eqref{eq_a3_metric_curvature_trace}, we obtain
\[
-\frac23\mathsf{s}_j
=
2\|\Second_j\|_\rF^2
+
2\sum_{a_1,a_3=1}^d
\langle\bm\phi_{a_1},\bm\phi_{a_1a_3a_3}\rangle_{\mathbb R^p}.
\]
This yields that 
\[
\sum_{a_1,a_3=1}^d
\langle\bm\phi_{a_1},\bm\phi_{a_1a_3a_3}\rangle_{\mathbb R^p}
=
-\frac13 \mathsf{s}_j-\|\Second_j\|_\rF^2.
\]
Substituting this expression into
\eqref{eq_a2_G_trace_before_curvature}, we obtain that 
\[
\sum_{a_1,a_3=1}^dG_{a_1a_1a_3a_3}
=
\|\operatorname{tr}\Second_j\|_2^2
-2\|\Second_j\|_\rF^2-\frac43\mathsf{s}_j.
\]
Finally, using the Gauss equation
$\mathsf{s}_j=\|\operatorname{tr}\Second_j\|_2^2-\|\Second_j\|_\rF^2$,
we conclude that
\[
\sum_{a_1,a_3=1}^dG_{a_1a_1a_3a_3}
=
-\frac13\|\operatorname{tr}\Second_j\|_2^2
-\frac23\|\Second_j\|_\rF^2.
\]

In this second calculation, all geometric coefficients are computed using $\rg_j$ and evaluated at $q$. Since $Q=\mathbf I_d$ and $E=0$, the two terms involving $E$ in \eqref{eq_Vdef} vanish. Therefore, for $V$ of $\mathcal{L}^{\mathrm{g}_j}_{j,q}$, given by the formula (\ref{eq_Vdef}), we have that 
\[
V
=
-\frac13\sum_{a=1}^d\operatorname{Ric}^{(j)}_{aa}
-\frac14\sum_{a_1,a_3=1}^dG_{a_1a_1a_3a_3}.
\]
The Ricci contraction is $\mathsf{s}_j$. Using the trace identity established above, we obtain
\[
V
=
-\frac{\mathsf{s}_j}{3}
+\frac1{12}
\left(
\|\operatorname{tr}\Second_j\|_2^2
+2\|\Second_j\|_\rF^2
\right)
=-w_j,
\]
where the last equality follows from \eqref{eq_gs_curvature}.

Similarly, substituting $Q=\mathbf I_d$ and $E=0$ into \eqref{eq_differential} gives, for any smooth function $F$, 
\[
[\mathcal{L}^{0,\mathrm{g}_j}_{j,q} F](q)
=
\sum_{a=1}^d\partial_a^2F(q)
=
\Delta_jF(q),
\]
where the last equality holds due to the fact that the coordinates are $\rg_j$-normal at $q$. Thus the full local expression is
\[
[\mathcal{L}^{\mathrm{g}_j}_{j,q} F](q)
=
\Delta_jF(q)-w_j(q)F(q).
\]

The proof of \eqref{eq_a2_nearest_point_expansion} uses only a Riemannian metric on $\mathcal{M}$, its normal coordinates and its volume measure. It therefore applies verbatim with $(\mathrm{g},\mathrm{d}V)$ replaced by $(\mathrm{g}_j,\mathrm{d}V_j)$. In $\mathrm{g}_j$-normal coordinates at $q$, the function $D_0$ has Hessian $2\mathbf{I}_d$, so it satisfies the conditions used there, with constants depending on $q$. We now apply the local expansion \eqref{eq_a2_nearest_point_expansion} to the expression for $I_0(\epsilon)$ using the function $\widehat f_j$ and the measure $\rd V_j$. In these coordinates,
\[
\sqrt{\det H}=1,\qquad
s=0,\qquad
m_0(0)=1,\qquad
m_2(0)=\mu.
\]
Substituting these quantities and the local expression obtained above yields
\begin{equation}\label{eq_a2_zero_offset_induced}
I_0(\epsilon)
=
\widehat f_j(q)
+\frac{\epsilon\mu}{2d}
\bigl(\Delta_j\widehat f_j-w_j\widehat f_j\bigr)(q)
+\mathrm O(\epsilon^2).
\end{equation}

Since \eqref{eq_a2_zero_offset_reference} and
\eqref{eq_a2_zero_offset_induced} expand the same integral, subtracting the two expansions therefore gives
\[
\frac{\epsilon\mu}{2d}
\left[
\frac{[\mathcal L^{(0)}_{j,q}f](q)}{\rJ_j(q)}
-
\bigl(\Delta_j\widehat f_j-w_j\widehat f_j\bigr)(q)
\right]
=
\mathrm O(\epsilon^2).
\]
Since $\mu>0$, when $\epsilon \downarrow 0,$ we can further obtain 
\begin{equation}\label{eq_a3_zero_offset_identity_proof}
\frac{[\mathcal L^{(0)}_{j,q}f](q)}{\rJ_j(q)}
=
\bigl(\Delta_j\widehat f_j-w_j\widehat f_j\bigr)(q).
\end{equation}

To conclude the proof, we now compare the nearest-point quantities with their zero-offset values. We now return to the fixed source point $z$. Since \eqref{eq_a3_zero_offset_identity_proof} holds for every $q\in\calM$, we may apply it at $q=z$ and $q=\bar z$ in the comparison below. Recall (\ref{eq:np-z-offset}) and for notational simplicity, we denote $\mathfrak{d} \equiv \mathfrak{d}_{ij}$.  Since $\bar z$ minimizes $D^{ij}_{z}$, we have that  $\eta=D^{ij}_{z}(\bar z)
\le D^{ij}_{z}(z)=\mathfrak d^2.$ Consequently, we see that
\begin{equation}\label{eq_a2_offset_shift_bounds}
\|\mathbf n\|_2\le\mathfrak d, \ \
s\le\frac{\mathfrak d^2}{\epsilon}.
\end{equation}
Together with Assumption \ref{assu_gs_regularity}, we have that 
\[
\begin{split}
c_\iota d_{\rg}(z,\bar z)
&\le\|\iota_j(z)-\iota_j(\bar z)\|_2 \le
\|\iota_j(z)-\iota_i(z)\|_2
+\|\iota_i(z)-\iota_j(\bar z)\|_2
\le2\mathfrak d.
\end{split}
\]
Consequently, we have that
\begin{equation}\label{eq_a2_nearest_point_distance}
\mathrm{d}_{\rg}(z,\bar z)\le\frac{2\mathfrak d}{c_\iota}.
\end{equation}
To facilitate the comparison, we denote
\begin{equation}\label{eqssssss}
m_0(s)=1+\sr_0, \ \ m_2(s)=\mu+\sr_2, \ \
\frac1{\sqrt{\det H}}=\frac1{\rJ_j(z)}+\sr_\rJ, \ \
f(\bar z)=f(z)+\sr_f,
\end{equation}
and
\begin{equation}\label{eq_RL}
[\mathcal L^{ij}_{z,V}f](\bar z)
=
[\mathcal L^{(0)}_{j,z}f](z)+\sr_L.
\end{equation}

Using part~(1) of Lemma~\ref{lem_momentproperty} and
\eqref{eq_a2_offset_shift_bounds}, we readily see that for some constant $C>0$
\begin{equation}\label{eq_boundestimateone}
|\sr_0|+|\sr_2|
\le C\min\{1,s\}
\le C\min\left\{1,\frac{\mathfrak d^2}{\epsilon}\right\}.
\end{equation}
Moreover, for $\sr_\rJ$,  we use the definition in \eqref{eq_a2_H_explicit} to obtain $H-M_j(\bar z)
=-\left[
\langle\mathbf n,\bm\phi_{a_1a_2}\rangle
\right]_{a_1,a_2=1}^d.$ Together with \eqref{eq_a2_offset_shift_bounds}, we obtain that 
\[
\|H-M_j(\bar z)\|\le C\mathfrak d.
\]
By Assumption~\ref{assu_gs_localization},
\eqref{eq_a2_induced_metric_bounds}, and the smoothness of $A\mapsto(\det A)^{-1/2},$ we can obtain that 
\[
\left|
\frac1{\sqrt{\det H}}-\frac1{\rJ_j(\bar z)}
\right|
\le C\mathfrak d.
\]
Moreover, the smoothness of $\rJ_j^{-1}$ and
\eqref{eq_a2_nearest_point_distance} also gives
\[
\left|
\frac1{\rJ_j(\bar z)}-\frac1{\rJ_j(z)}
\right|
\le C\mathfrak d.
\]
Combining the above controls, we have that 
\begin{equation}\label{eq_a2_determinant_comparison}
|\sr_\rJ|
=
\left|
\frac1{\sqrt{\det H}}-\frac1{\rJ_j(z)}
\right|
\le C\mathfrak d.
\end{equation}
Similarly, we can prove
\begin{equation}\label{eq_boundestimatefour}
|\sr_f|
\le\|f\|_{C^1}\mathrm{d}_{\rg}(z,\bar z)
\le C\|f\|_{C^1}\mathfrak d.
\end{equation}
For $\sr_L$ in (\ref{eq_RL}), by triangle inequality, 
\begin{equation}\label{eq_a3_rL_triangle}
\begin{split}
|\sr_L|
&\le
\left|
[\mathcal L^{ij}_{z,V}f](\bar z)
-
[\mathcal L^{(0)}_{j,\bar z}f](\bar z)
\right|+
\left|
[\mathcal L^{(0)}_{j,\bar z}f](\bar z)
-
[\mathcal L^{(0)}_{j,z}f](z)
\right|.
\end{split}
\end{equation}

For the first term on the right-hand side of (\ref{eq_a3_rL_triangle}), we study an auxiliary term by replacing $\mathbf n$ by $t\mathbf n$ for $0\le t\le1$, in \eqref{eq_a2_H_explicit}--\eqref{eq_a2_G_explicit}, and write the resulting coefficients as $H(t),E(t),G(t),$ respectively. By definition, we have that 
\begin{equation}\label{eq_a2_H_interpolation}
H(t)
=
(1-t)M_j(\bar z)+tH
\succeq
\min\{c_\iota^2,\mathsf c_1\}\mathbf I_d,
\end{equation}
where we used (\ref{eq_a2_induced_metric_bounds}) and Assumption \ref{assu_gs_localization}. In addition, it is straightforward to see from \eqref{eq_a2_offset_shift_bounds} that the derivatives of $H(t),E(t),G(t)$ are bounded by
$C\|\mathbf n\|_2\le C\mathfrak d$. Similarly, $Q(t)=H(t)^{-1}$ is uniformly bounded and satisfies
\[
\frac{\rd Q(t)}{\rd t}
=
-Q(t)\frac{\rd H(t)}{\rd t}Q(t).
\]
As a result, the derivatives of $Q(t)$ are also bounded by $C\mathfrak d$. We define $\mathcal L(t)$ by using the same formula as $\mathcal L^{ij}_{z,V}$ in (\ref{eq_conventionhere}), with $H,E,G$ replaced by $H(t),E(t),G(t)$ and the reference Ricci tensor and the derivatives of $f$ at $\bar z$ fixed. Since its coefficients are polynomials in $Q(t),E(t),G(t)$ and the fixed Ricci tensor, we obtain
\[
\left|
\frac{\rd}{\rd t}[\mathcal L(t)f](\bar z)
\right|
\le C\|f\|_{C^2}\mathfrak d.
\]
Integrating over $t\in[0,1]$, we therefore find
\[
\left|
[\mathcal L^{ij}_{z,V}f](\bar z)
-
[\mathcal L^{(0)}_{j,\bar z}f](\bar z)
\right|
\le C\|f\|_{C^2}\mathfrak d.
\]
This completes the control of the first term of the right-hand side of (\ref{eq_a3_rL_triangle}) as
 $\mathcal L(1)=\mathcal L^{ij}_{z,V}$ and
$\mathcal L(0)=\mathcal L^{(0)}_{j,\bar z}$. 

For the second term in \eqref{eq_a3_rL_triangle}, we apply
\eqref{eq_a3_zero_offset_identity_proof} at $\bar z$ and $z$.
The scalar function $\rJ_j(\Delta_j\widehat f_j-w_j\widehat f_j)$ satisfies
\begin{equation}\label{eq_similar}
\bigl\|\rJ_j(\Delta_j\widehat f_j-w_j\widehat f_j)\bigr\|_{C^1(\calM)}
\le C\|f\|_{C^3(\calM)}.
\end{equation}
Consequently, using triangle inequality, we have that 
\[
\begin{split}
\left|
[\mathcal L^{(0)}_{j,\bar z}f](\bar z)
-
[\mathcal L^{(0)}_{j,z}f](z)
\right|
&\le C\|f\|_{C^3}\rd_{\rg}(\bar z,z) \le C\|f\|_{C^3}\mathfrak d,
\end{split}
\]
where the last inequality follows from
\eqref{eq_a2_nearest_point_distance}. Substituting the two bounds into \eqref{eq_a3_rL_triangle},
we conclude that
\begin{equation}\label{eq_RLbound}
|\sr_L|\le C\|f\|_{C^3}\mathfrak d.
\end{equation}

We now conclude the proof of (\ref{eq_a2_z_centered_expansion}) by comparing the nearest-point expansion with the desired $z$-centered expression. We first consider
$\mathfrak p_{ij}(z)<1$, in which case $\mathfrak p_{ij}(z)
=
\mathfrak d+\mathfrak d^2/\epsilon.$
Using \eqref{eq_a3_zero_offset_identity_proof}, we express the coefficient with $\mathbf n=0$ at $z$ in terms of $\widehat f_j$. By
\eqref{eq_a2_nearest_point_expansion}, we write
\[
I(\epsilon)
=
\frac1{\sqrt{\det H}}
\left[
m_0(s)f(\bar z)
+\frac{\epsilon m_2(s)}{2d}
[\mathcal L^{ij}_{z,V}f](\bar z)
\right]
+\mathcal R_\epsilon,
\]
where part (1) of Lemma~\ref{lem_momentproperty} yields that
\[
|\mathcal R_\epsilon|
\le C\|f\|_{C^4}\epsilon^2m_0(s)
\le C\|f\|_{C^4}\epsilon^2.
\]
Using \eqref{eq_a3_zero_offset_identity_proof} and the definitions in (\ref{eqssssss}) and (\ref{eq_RL}), we have 
\[
\begin{split}
&\left|
I(\epsilon)-\widehat f_j(z)
-\frac{\epsilon\mu}{2d}
\bigl(\Delta_j\widehat f_j-w_j\widehat f_j\bigr)(z)
\right|\\
&=
\Bigg|
\frac{r_0f(\bar z)}{\sqrt{\det H}}
+r_Jf(\bar z)+\frac{r_f}{J_j(z)}\\
&\qquad+
\frac{\epsilon}{2d}
\left[
\left(\frac{r_2}{\sqrt{\det H}}+\mu r_J\right)
[\mathcal L^{ij}_{z,V}f](\bar z)
+\frac{\mu r_L}{J_j(z)}
\right]
+\mathcal R_\epsilon
\Bigg|\\
&\le
C\|f\|_{C^4}
\left[\epsilon^2+\mathfrak p_{ij}(z)\right],
\end{split}
\]
where we used the bounds in (\ref{eq_boundestimateone}), (\ref{eq_a2_determinant_comparison}), (\ref{eq_boundestimatefour}) and \eqref{eq_RLbound}.

When $\mathfrak p_{ij}(z)=1$, we only need to show that the error is uniformly bounded.
%
According to the triangle inequality, we have that 
\[
\begin{split}
&\left|
I(\epsilon)-\widehat f_j(z)
-\frac{\epsilon\mu}{2d}
(\Delta_j\widehat f_j-w_j\widehat f_j)(z)
\right|\le
|I(\epsilon)|+|\widehat f_j(z)|
+\frac{\epsilon\mu}{2d}
\left|
(\Delta_j\widehat f_j-w_j\widehat f_j)(z)
\right|\\
&\quad\le C\|f\|_{C^4}
\le C\|f\|_{C^4}
\bigl(\epsilon^2+\mathfrak p_{ij}(z)\bigr),
\end{split}
\]
where in the last inequality we used a discussion similar to (\ref{eq_similar}) and the fact that $\mathfrak p_{ij}(z)=1$. This proves \eqref{eq_a2_z_centered_expansion}. 
\end{proof}

We now incorporate the sampling density into these expansions in Lemma \ref{lem_kepexpansion} to obtain the numerator and denominator estimates needed for the subsequent bias and variance analyses.

\begin{lem}
\label{lemma:A3p}
Suppose the assumptions of Lemma \ref{lem_kepexpansion} hold. Then we have the following statements hold. 
\begin{enumerate}
\item[(1).] Recall $\theta_j$ in (\ref{eq_gs_induced_geometry}) and the conventions in Lemma \ref{lem_kepexpansion}. The $z$-centered expansions are
\begin{equation}\label{eq_A3p_part1}
\begin{split}
&\int_{\calM}
\epsilon^{-d/2}\widetilde K^{ij}(z,z')
f(z')\varrho_j(z')\,\rd V(z')\\
&\quad=
\theta_j(z)f(z)
+\frac{\epsilon\mu}{2d}
\Big[
\theta_j\Delta_jf
+2\langle\nabla_jf,\nabla_j\theta_j\rangle_j
+f(\Delta_j\theta_j-w_j\theta_j)
\Big](z)
+\rO\bigl(\epsilon^2+\mathfrak p_{ij}(z)\bigr),
\end{split} \raisetag{30pt}
\end{equation}
and
\begin{equation}\label{eq_A3p_part1den}
\begin{split}
&\int_{\calM}
\epsilon^{-d/2}\widetilde K^{ij}(z,z')
\varrho_j(z')\,\rd V(z')=
\theta_j(z)
+\frac{\epsilon\mu}{2d}
(\Delta_j\theta_j-w_j\theta_j)(z)
+\rO\bigl(\epsilon^2+\mathfrak p_{ij}(z)\bigr).
\end{split} \raisetag{7pt}
\end{equation}

\item[(2).] Denote
\[
\bar z=\bar z^{ij}(z),
\qquad
s=\sks_{ij}(z),
\qquad
t_{ij}(z)
=
\frac{\epsilon_{ij}m_2(\sks_{ij}(z))}
{2d\,m_0(\sks_{ij}(z))},
\]
and recall $\alpha_{ij}(z)$ in
\eqref{eq_defnalpha} and $Q=H^{ij}(z)^{-1}$. The nearest-point expansions are
\begin{equation}\label{eq_A3p_part2}
\begin{split}
&\int_{\calM}
\epsilon^{-d/2}\widetilde K^{ij}(z,z')
f(z')\varrho_j(z')\,\rd V(z')=
\alpha_{ij}(z)\varrho_j(\bar z) \\
&\times 
\Bigg\{
f(\bar z)
+t_{ij}(z)\Bigg[
[\mathcal L^{ij}_{z}f](\bar z)
+2\left\langle
\nabla f(\bar z),Q\nabla\log\varrho_j(\bar z)
\right\rangle_{\rg}
+f(\bar z)
\frac{[\mathcal L^{ij}_{z,V}\varrho_j](\bar z)}
{\varrho_j(\bar z)}
\Bigg]
+\rO(\epsilon^2)
\Bigg\},
\end{split} \raisetag{25pt}
\end{equation}
and
\begin{equation}\label{eq_A3p_part2den}
\begin{split}
&\int_{\calM}
\epsilon^{-d/2}\widetilde K^{ij}(z,z')
\varrho_j(z')\,\rd V(z')=
\alpha_{ij}(z)\varrho_j(\bar z)
\left[
1+t_{ij}(z)
\frac{[\mathcal L^{ij}_{z,V}\varrho_j](\bar z)}
{\varrho_j(\bar z)}
+\rO(\epsilon^2)
\right].
\end{split} \raisetag{7pt}
\end{equation}
In addition, for sufficiently small $\epsilon_0$, for the constants in Assumptions \ref{assu_density} and \ref{assu_gs_localization}, we have that
\begin{equation}\label{eq_A3p_mass}
\begin{split}
\frac12\delta_0\mathsf c_2^{-d/2}m_0(\sks_{ij}(z))
&\le
\int_{\calM}
\epsilon^{-d/2}\widetilde K^{ij}(z,z')
\varrho_j(z')\,\rd V(z')\le
2\delta_0^{-1}\mathsf c_1^{-d/2}m_0(\sks_{ij}(z)).
\end{split} \raisetag{8pt}
\end{equation}
\end{enumerate}
\end{lem}

\begin{proof}
We fix $i,j,z$ and use $\epsilon=\epsilon_{ij}$ and
$\bar z=\bar z^{ij}(z)$. By the product rule and
\eqref{eq_gs_regular_densities},
\[
\|f\varrho_j\|_{C^4(\calM)}
\le C\|f\|_{C^4(\calM)},
\qquad
\|\varrho_j\|_{C^4(\calM)}\le C_\varrho.
\]
We can therefore apply the expansions in Lemma \ref{lem_kepexpansion} to
$f\varrho_j$ and to $\varrho_j$. For part (1),  since $\frac{f\varrho_j}{\rJ_j}=f\theta_j,$ the expansion in \eqref{eq_a2_z_centered_expansion} gives
\[
\begin{split}
&\int_{\calM}
\epsilon^{-d/2}\widetilde K^{ij}(z,z')
f(z')\varrho_j(z')\,\rd V(z')\\
&\quad=
\theta_j(z)f(z)
+\frac{\epsilon\mu}{2d}
\bigl[\Delta_j(f\theta_j)-w_jf\theta_j\bigr](z)
+\rO\bigl(\epsilon^2+\mathfrak p_{ij}(z)\bigr).
\end{split}
\]
Then \eqref{eq_A3p_part1} follows from the product rule
\[
\Delta_j(f\theta_j)
=
\theta_j\Delta_jf
+2\langle\nabla_jf,\nabla_j\theta_j\rangle_j
+f\Delta_j\theta_j
\]
Taking $f\equiv1$ gives
\eqref{eq_A3p_part1den}.

For part (2),  we apply \eqref{eq_a2_relative_expansion} to $f\varrho_j$ and obtain
\[
\begin{split}
&\int_{\calM}
\epsilon^{-d/2}\widetilde K^{ij}(z,z')
f(z')\varrho_j(z')\,\rd V(z')=
\alpha_{ij}(z)
\left[
f(\bar z)\varrho_j(\bar z)
+t_{ij}(z)[\mathcal L^{ij}_{z,V}(f\varrho_j)](\bar z)
+\rO(\epsilon^2)
\right].
\end{split}
\]
We apply \eqref{eq_differential} with $F=f\varrho_j$ and employ the first- and second-derivative product rules in the normal coordinates at $\bar z$ to obtain
\begin{equation}\label{eq_A_productrule}
\begin{split}
[\mathcal L^{ij}_{z}(f\varrho_j)](\bar z)
={}&
\varrho_j(\bar z)[\mathcal L^{ij}_{z} f](\bar z)
+f(\bar z)[\mathcal L^{ij}_{z}\varrho_j](\bar z)+
2\sum_{a_1,a_2=1}^d
Q_{a_1a_2}
\partial_{a_1}f(\bar z)\,
\partial_{a_2}\varrho_j(\bar z).
\end{split}
\end{equation}
By \eqref{eq_conventionhere}, adding
$V^{ij}(z)f(\bar z)\varrho_j(\bar z)$ to both sides gives
\begin{equation}\label{eq_A_productrule_full}
\begin{split}
[\mathcal L^{ij}_{z,V}(f\varrho_j)](\bar z)
={}&
\varrho_j(\bar z)[\mathcal L^{ij}_{z} f](\bar z)
+f(\bar z)[\mathcal L^{ij}_{z,V}\varrho_j](\bar z)+
2\sum_{a_1,a_2=1}^d
Q_{a_1a_2}
\partial_{a_1}f(\bar z)\,
\partial_{a_2}\varrho_j(\bar z).
\end{split}
\end{equation}
In addition, in the normal coordinates, we have
\[
\frac{1}{\varrho_j(\bar z)}
\sum_{a_1,a_2=1}^d
Q_{a_1a_2}
\partial_{a_1}f(\bar z)\,
\partial_{a_2}\varrho_j(\bar z)
=
\left\langle
\nabla f(\bar z),Q\nabla\log\varrho_j(\bar z)
\right\rangle_{\rg}.
\]
This proves \eqref{eq_A3p_part2} with (\ref{eq_A_productrule_full}). Since
$\mathcal L^{ij}_{z} 1=0$ and $\nabla1=0$, taking $f\equiv1$ gives
\eqref{eq_A3p_part2den}.

It remains to prove \eqref{eq_A3p_mass}. Combining the coefficient bounds in
\eqref{eq_a2_uniform_geometric_bounds}, the density regularity in
\eqref{eq_gs_regular_densities}, and
$\varrho_j(\bar z)\ge\delta_0,$ we find that there exists some constant $C>0$ so that 
\[
\left|
\frac{[\mathcal L^{ij}_{z,V}\varrho_j](\bar z)}
{\varrho_j(\bar z)}
\right|
\le C.
\]
Together with \eqref{eq_a2_time_bound}, this also gives
\[
\left|
t_{ij}(z)
\frac{[\mathcal L^{ij}_{z,V}\varrho_j](\bar z)}
{\varrho_j(\bar z)}
\right|
\le C\epsilon.
\]
We choose $\epsilon_0$ sufficiently small that
$C\epsilon_0+C\epsilon_0^2\le1/2$. The bracket in
\eqref{eq_A3p_part2den} then lies between $1/2$ and $3/2$, and hence
\[
\begin{split}
\frac12\alpha_{ij}(z)\varrho_j(\bar z)
&\le
\int_{\calM}
\epsilon^{-d/2}\widetilde K^{ij}(z,z')
\varrho_j(z')\,\rd V(z')\le
2\alpha_{ij}(z)\varrho_j(\bar z).
\end{split}
\]
Finally, based on the definition \eqref{eq_defnalpha}, the density bounds in
Assumption~\ref{assu_density}, and the determinant bounds in
\eqref{eq_a2_uniform_geometric_bounds}, we can prove \eqref{eq_A3p_mass}. 
\end{proof}
}

\section{Some preliminary results in high-dimensional probability}


\begin{lem}[One-sided Bernstein inequality]\label{lem_bernsteininequality}
    Let $X_1, X_2, \cdots, X_n$ be independent random variables such that $|X_i|\leq c$ for all $i$, then for all $t \geq 0,$ we have that
    $$\mathbb{P}\left(\frac{1}{n}\sum_{i=1}^n \left( X_i - \mathbb{E} X_i\right) \geq t\right) \leq \textup{exp}\left(-\frac{nt^2}{2\left(n^{-1} \sum_{i=1}^n \mathbb{E} X_i^2+\frac{ct}{3} \right)}\right).$$
\end{lem}
\begin{proof}
See Proposition 2.14 of \cite{MR3967104}. 
\end{proof}


The following lemma will be required in our proof when analyzing the high-dimensional noise components.
\begin{lem}\label{lem_largederiviation}  We assume that $\zb_i, 1 \leq i \leq n,$ are a sequence of i.i.d. $p$-dimensional sub-Gaussian random vectors with independent coordinates of uniformly bounded sub-Gaussian norm that
\begin{equation*}
\mathbb{E} \zb_i=\mathbf{0}, \ \operatorname{Cov} \left( \zb_i\right)= \mathbf{I}_p. 
\end{equation*} 
Then we have that 
\begin{enumerate}
\item[(1).] For $i \neq j,$ 
\begin{equation*}
|\zb_i^\top \zb_j| \prec p^{1/2},  \ i \neq j. 
\end{equation*}
Moreover, we have that for any deterministic matrix $\Ab$
\begin{equation*}
|\zb_i^\top \Ab \zb_j| \prec \| \Ab \|_{\mathrm F},
\end{equation*}
where $\| \Ab \|_{\mathrm F}$ is the Frobenius norm of $\Ab.$
\item[(2).] For all $i$, we have that 
\begin{equation*}
\|\zb_i\|_2^2=p+\OO_{\prec}(p^{1/2}),
\end{equation*}
and
\begin{equation*}
\zb_i^\top\Ab \zb_i=\operatorname{Tr}(\Ab)+\OO_{\prec}(\| \Ab \|_{\mathrm F}).
\end{equation*}
\end{enumerate}
\end{lem}
\begin{proof}
See Lemma 3.1 of \cite{MR3183577}. 
\end{proof}

{
\begin{rem}\label{rem_generalization}
Although Lemma \ref{lem_largederiviation} is stated for vectors with independent coordinates, it also yields concentration bounds for correlated noise through a linear transformation. Specifically, let
\[
\bm{\zeta}_i=\sigma\Sigma^{1/2}\bm{z}_i,
\]
where $\bm{z}_i$ satisfies the assumptions of Lemma \ref{lem_largederiviation}, $\Sigma$ is a deterministic positive semidefinite matrix, and $\sigma\geq0$. For any deterministic matrix $\bB$, we have
\[
\bm{\zeta}_i^\top \bB\bm{\zeta}_i
=\sigma^2\bm{z}_i^\top
\Sigma^{1/2}\bB\Sigma^{1/2}\bm{z}_i.
\]
Applying the quadratic-form bound to $\bm{z}_i$ as in (2) of Lemma \ref{lem_largederiviation}, we obtain that 
\[
\bm{\zeta}_i^\top \bB\bm{\zeta}_i
=\sigma^2\operatorname{Tr}(\bB \Sigma)
+\OO_{\prec}\!\left(
\sigma^2\|\Sigma^{1/2}\bB\Sigma^{1/2}\|_{\mathrm F}
\right).
\]
In particular, taking $\bB=\mathbf{I}_p$ yields
\[
\|\bm{\zeta}_i\|_2^2
=\sigma^2\operatorname{Tr}(\Sigma)
+\OO_{\prec}\!\left(\sigma^2\|\Sigma\|_{\mathrm{F}}\right).
\]

Moreover, for $i\neq j$, the independence of $\bm{z}_i$
and $\bm{z}_j$ implies that $\bm{\zeta}_i$ and
$\bm{\zeta}_j$ are independent. Since both vectors are centered,
\[
\mathbb{E}\bigl(\bm{\zeta}_i^\top \bB\bm{\zeta}_j\bigr)
=
\mathbb{E}\!\left[
\bm{\zeta}_i^\top \bB\,
\mathbb{E}\bigl(\bm{\zeta}_j\mid\bm{\zeta}_i\bigr)
\right]
=0.
\]
To control its fluctuations, we can write
\[
\bm{\zeta}_i^\top \bB \bm{\zeta}_j
=
\sigma^2\bm{z}_i^\top
\Sigma^{1/2}\bB\Sigma^{1/2}\bm{z}_j.
\]
Applying part~(1) of Lemma~\ref{lem_largederiviation}
with the deterministic matrix $\Sigma^{1/2}\bB\Sigma^{1/2}$
gives
\[
\left|
\bm{z}_i^\top\Sigma^{1/2}\bB\Sigma^{1/2}\bm{z}_j
\right|
\prec
\|\Sigma^{1/2}\bB\Sigma^{1/2}\|_{\mathrm{F}}.
\]
Consequently, we have that
\[
\bm{\zeta}_i^\top \bB\bm{\zeta}_j
=
\OO_{\prec}\!\left(
\sigma^2\|\Sigma^{1/2}\bB\Sigma^{1/2}\|_{\mathrm{F}}
\right),
\qquad i\neq j.
\]
In particular, taking $\bB=\mathbf{I}_p$ yields
\[
\bm{\zeta}_i^\top\bm{\zeta}_j
=
\OO_{\prec}\!\left(\sigma^2\|\Sigma\|_{\mathrm{F}}\right),
\qquad i\neq j.
\]

Thus, Lemma \ref{lem_largederiviation} is applied to the underlying independent-coordinate vector $\bm{z}_i$, rather than directly to the correlated noise $\bm{\zeta}_i$. The same argument remains valid after a deterministic orthogonal rotation as in (\ref{eq_afterrationvariance}), without requiring independence of the rotated noise coordinates.
\end{rem}
}

The following results will be used in our analysis of potential nonzero mean, low-dimensional signals.  
\begin{lem}\label{meanvarianceconcentraion}
For some fixed integer $r>0,$ suppose $\ab_i, 1 \leq i \leq n,$ are a sequence of i.i.d. $r$-dimensional sub-Gaussian random vectors such that $\|\mathbf v^\top(\ab_i-\mathbb{E}\ab_i)\|_{\psi_2}\le C(\mathbf v^\top\Sigma\mathbf v)^{1/2}$ for every deterministic $\mathbf v\in\mathbb{R}^r$, and  that 
\begin{equation*}
\mathbb{E} \ab_i=\bm{\mu}, \  \operatorname{Cov}(\ab_i, \ab_i)=\Sigma.  
\end{equation*}
Then for all $1 \leq i \leq n$
\[
\|\mathbf a_i\|_2^2
=
\|\boldsymbol\mu\|_2^2 + \operatorname{tr}(\Sigma)
+ \OO_{\prec}\!\left(\|\Sigma\|_{\mathrm F} + \|\Sigma\|^{1/2}\|\boldsymbol\mu\|_2\right),
\]
and for $i \ne j$,
\[
\mathbf a_i^\top \mathbf a_j
=
\|\boldsymbol\mu\|_2^2
+ \OO_{\prec}\!\left(\|\Sigma\|_{\mathrm F} + \|\Sigma\|^{1/2}\|\boldsymbol\mu\|_2\right).
\]
\end{lem}
\begin{proof}
For notational simplicity, we decompose that 
\[
\mathbf a_i=\boldsymbol\mu+\mathbf x_i,
\qquad 
\mathbb E\mathbf x_i=0,
\qquad 
\operatorname{Cov}(\mathbf x_i)=\Sigma .
\]
We first prove the bound for $\|\mathbf a_i\|_2^2$. By expansion, we have that 
\[
\|\mathbf a_i\|_2^2
=
\|\boldsymbol\mu\|_2^2
+2\boldsymbol\mu^\top \mathbf x_i
+\|\mathbf x_i\|_2^2 .
\]
Since $\mathbb E\|\mathbf x_i\|_2^2=\operatorname{tr}(\Sigma)$, we have
\[
\|\mathbf a_i\|_2^2-\|\boldsymbol\mu\|_2^2-\operatorname{tr}(\Sigma)
=
2\boldsymbol\mu^\top \mathbf x_i
+
\Bigl(\|\mathbf x_i\|_2^2-\operatorname{tr}(\Sigma)\Bigr).
\]
By the sub-Gaussian assumption, we have that for any deterministic vector $\mathbf v$,
\[
\mathbf v^\top \mathbf x_i \prec (\mathbf v^\top\Sigma \mathbf v)^{1/2}.
\]
Taking $\mathbf v=\boldsymbol\mu$ gives
\begin{equation}\label{eq_hehebound}
\boldsymbol\mu^\top \mathbf x_i
\prec
(\boldsymbol\mu^\top\Sigma \boldsymbol\mu)^{1/2}
\leq
\|\Sigma\|^{1/2}\|\boldsymbol\mu\|_2 .
\end{equation}
Moreover, let $\lambda_k$ and $\mathbf{u}_k$, $1\leq k\leq r$,
denote the eigenvalues and an orthonormal eigenbasis of $\Sigma$.
By the preceding linear-form bound,
\[
|\mathbf{u}_k^\top\mathbf{x}_i|
\prec \sqrt{\lambda_k}.
\]
Since $r$ is fixed, it follows that
\begin{equation}\label{eq_hahahahahhahaha12123123}
\|\mathbf{x}_i\|_2^2
=\sum_{k=1}^{r}|\mathbf{u}_k^\top\mathbf{x}_i|^2
\prec \sum_{k=1}^{r}\lambda_k
=\operatorname{tr}(\Sigma).
\end{equation}
Consequently, using
$\operatorname{Tr}(\Sigma)\leq\sqrt{r}\,\|\Sigma\|_{\mathrm{F}}$,
we obtain
\[
\left|\|\mathbf{x}_i\|_2^2-\operatorname{tr}(\Sigma)\right|
\leq \|\mathbf{x}_i\|_2^2+\operatorname{tr}(\Sigma)
\prec \|\Sigma\|_{\mathrm{F}}.
\]
Therefore, we can obtain that 
\[
\|\mathbf a_i\|_2^2
=
\|\boldsymbol\mu\|_2^2+\operatorname{tr}(\Sigma)
+
\OO_{\prec}\left(
\|\Sigma\|_{\mathrm F}
+
\|\Sigma\|^{1/2}\|\boldsymbol\mu\|_2
\right).
\]

Next, for $i\neq j$, due to independence, we have that 
\[
\mathbf a_i^\top \mathbf a_j
=
(\boldsymbol\mu+\mathbf x_i)^\top(\boldsymbol\mu+\mathbf x_j)
=
\|\boldsymbol\mu\|_2^2
+\boldsymbol\mu^\top\mathbf x_i
+\boldsymbol\mu^\top\mathbf x_j
+\mathbf x_i^\top\mathbf x_j .
\]
According to (\ref{eq_hehebound}), the two linear terms satisfy
\[
\boldsymbol\mu^\top\mathbf x_i
+
\boldsymbol\mu^\top\mathbf x_j
\prec
\|\Sigma\|^{1/2}\|\boldsymbol\mu\|_2 .
\]
For the bilinear term, conditioning on $\mathbf x_j$ and using the sub-Gaussianity of $\mathbf x_i$,
\[
\mathbf x_i^\top\mathbf x_j
\prec
(\mathbf x_j^\top\Sigma \mathbf x_j)^{1/2}.
\]
Moreover, by the bound on $\|\mathbf x_j\|_2^2$ proved in (\ref{eq_hahahahahhahaha12123123}) and $\operatorname{tr}(\Sigma)\le\sqrt r\|\Sigma\|_{\mathrm F}$,
\[
\mathbf x_j^\top\Sigma \mathbf x_j\le\|\Sigma\|\,\|\mathbf x_j\|_2^2\prec\|\Sigma\|\operatorname{tr}(\Sigma)\le\sqrt r\,\|\Sigma\|_{\mathrm F}^2.
\]
In particular,
\[
(\mathbf x_j^\top\Sigma \mathbf x_j)^{1/2}
\prec
\|\Sigma\|_{\mathrm F},
\]
which implies that 
\[
\mathbf x_i^\top\mathbf x_j\prec \|\Sigma\|_{\mathrm F}.
\]
Combining the above bounds yields
\[
\mathbf a_i^\top\mathbf a_j
=
\|\boldsymbol\mu\|_2^2
+
\OO_{\prec}\left(
\|\Sigma\|_{\mathrm F}
+
\|\Sigma\|^{1/2}\|\boldsymbol\mu\|_2
\right),
\qquad i\neq j.
\]
This completes the proof.
\end{proof}

The following lemma will be used in the analysis of the bandwidth selection procedure.
Recall that a class of measurable real-valued functions is called a VC-subgraph class if
the collection of its subgraphs forms a Vapnik--Chervonenkis class of sets; see
\cite[Section 2.6]{vdVWellner1996}.

\begin{lem}\label{lem:two_sample_u_process}
Let $\{X_i\}_{i=1}^{n_1}$ and $\{Y_j\}_{j=1}^{n_2}$ be two independent i.i.d. samples with
$X_i\sim \mathbb{P}_X$ and $Y_j\sim \mathbb{P}_Y$. For $t\ge 0$, define
\begin{equation*}
h_t(x,y):=\mathbf 1\{\|x-y\|_2^2\le t\},
\qquad
F(t):=\mathbb P(\|X_1-Y_1\|_2^2\le t),
\end{equation*}
and
\begin{equation*}
\widehat F_{n_1,n_2}(t)
:=
\frac{1}{n_1n_2}\sum_{i=1}^{n_1}\sum_{j=1}^{n_2}
\mathbf 1\{\|X_i-Y_j\|_2^2\le t\}.
\end{equation*}
Then we have that 
\begin{equation*}
\sup_{t\ge 0}\bigl|\widehat F_{n_1,n_2}(t)-F(t)\bigr|
\prec
n_1^{-1/2}+n_2^{-1/2}.
\end{equation*}
\end{lem}

\begin{proof}
The proof follows the standard argument for maximal inequalities of two-sample $U$-processes; see,
for example, \cite{huang2023distributed,NolanPollard1987,vdVWellner1996,NEUMEYER200473}. In the present setting, since the kernel
$h_t$ is uniformly bounded, the corresponding high-probability version extends straightforwardly,
and hence the same argument yields stochastic domination. For the convenience of the reader, we sketch the proof here. For each $t\ge 0$, define the first-order projections
\begin{equation*}
\phi_t(x):=\mathbb E[h_t(x,Y_1)]-F(t),
\qquad
\psi_t(y):=\mathbb E[h_t(X_1,y)]-F(t),
\end{equation*}
and the degenerate kernel
\begin{equation*}
g_t(x,y):=h_t(x,y)-F(t)-\phi_t(x)-\psi_t(y).
\end{equation*}
By the Hoeffding decomposition, we have that 
\begin{equation*}
\widehat F_{n_1,n_2}(t)-F(t)
=
\frac{1}{n_1}\sum_{i=1}^{n_1}\phi_t(X_i)
+
\frac{1}{n_2}\sum_{j=1}^{n_2}\psi_t(Y_j)
+
\frac{1}{n_1n_2}\sum_{i=1}^{n_1}\sum_{j=1}^{n_2} g_t(X_i,Y_j).
\end{equation*}
Hence, it suffices to control 
\begin{align}
\sup_{t\ge 0}|\widehat F_{n_1,n_2}(t)-F(t)|
&\le
\sup_{t\ge 0}\left|\frac{1}{n_1}\sum_{i=1}^{n_1}\phi_t(X_i)\right|
+
\sup_{t\ge 0}\left|\frac{1}{n_2}\sum_{j=1}^{n_2}\psi_t(Y_j)\right| \notag\\
&\quad+
\sup_{t\ge 0}\left|
\frac{1}{n_1n_2}\sum_{i=1}^{n_1}\sum_{j=1}^{n_2} g_t(X_i,Y_j)
\right|.
\label{eq:two_sample_decomposition_prec}
\end{align}

We now control the three terms on the right-hand side. Since $\mathcal H=\{h_t:t\ge 0\}$ is a measurable VC-subgraph class with bounded envelope,
the projection classes $\mathcal{F}_1=\{\phi_t:t\ge 0\}, \ \mathcal{F}_2:=\{\psi_t:t\ge 0\},$ remain measurable VC-subgraph classes by the standard permanence properties of VC-subgraph
classes; \cite[Section 2.6]{vdVWellner1996}. Therefore, the
maximal inequalities for bounded VC-subgraph classes \cite[Theorem 2.14.1 and Section 2.6]{vdVWellner1996} imply
\begin{equation*}
\mathbb{E}\sup_{t\ge 0}\left|\frac{1}{n_1}\sum_{i=1}^{n_1}\phi_t(X_i)\right|
\prec n_1^{-1/2}, \ \ \mathbb{E}\sup_{t\ge 0}\left|\frac{1}{n_2}\sum_{j=1}^{n_2}\psi_t(Y_j)\right|
\prec n_2^{-1/2}.
\end{equation*}

Next, by construction,
\begin{equation*}
\mathbb E[g_t(x,Y_1)]=0\quad\text{for every fixed }x, \ \text{and} \
\mathbb E[g_t(X_1,y)]=0\quad\text{for every fixed }y,
\end{equation*}
so $\{g_t:t\ge 0\}$ is a degenerate two-sample $U$-process class; see \cite[Chapter 5]{Serfling1980} or \cite[Chapter 3]{Lee1990}. Since this class is also bounded
and measurable, the maximal inequalities for bounded degenerate two-sample
$U$-processes yield (\cite[Section 4, especially Theorem 6]{NolanPollard1987})
\begin{equation*}
\mathbb{E}\sup_{t\ge 0}\left|
\frac{1}{n_1n_2}\sum_{i=1}^{n_1}\sum_{j=1}^{n_2} g_t(X_i,Y_j)
\right|
\prec (n_1n_2)^{-1/2}.
\end{equation*}
Substituting these bounds into \eqref{eq:two_sample_decomposition_prec}, we obtain
\begin{equation*}
\mathbb{E}\sup_{t\ge 0}|\widehat F_{n_1,n_2}(t)-F(t)|
\prec n_1^{-1/2}+n_2^{-1/2}.
\end{equation*}
Finally, $S:=\sup_{t\ge0}|\widehat F_{n_1,n_2}(t)-F(t)|$ is a function of the independent variables $X_1,\ldots,X_{n_1},Y_1,\ldots,Y_{n_2}$, and changing one $X_i$ (resp.\ one $Y_j$) changes $S$ by at most $1/n_1$ (resp.\ $1/n_2$). By McDiarmid's inequality,
\[
\mathbb{P}\big(S-\mathbb{E}S\ge t\big)\le\exp\Big(-\frac{2t^2}{n_1^{-1}+n_2^{-1}}\Big),\qquad t>0.
\]
Taking $t=(n_1^{-1}+n_2^{-1})^{1/2}\log n$ with $n:=\min\{n_1,n_2\}$,  gives $\mathbb{P}(S-\mathbb{E}S\ge t)\le e^{-2\log^2n}$, hence $S\prec n_1^{-1/2}+n_2^{-1/2}$.
This completes the proof.
\end{proof}

\section{Technical proofs for Section \ref{sec_clean}}

In this section, we present the detailed proofs of the main results in Section \ref{sec_clean}. {Throughout the proofs in this section, we fix $1\le i\le\sK$ and $z\in\mathcal{M}$. For notational simplicity, for $j\neq i$ we write $\epsilon_j:=\epsilon_{ij}$, $\|\widetilde{\fb}\|_{C^r}:=\max_{1\le k\le\sK}\|\widetilde f_k\|_{C^r(\mathcal{M})}$ and $\|\widetilde{\fb}\|_{\infty}:=\max_{1\le k\le\sK}\|\widetilde f_k\|_{\infty}$, and we denote the normalized kernel integrals
\begin{equation}\label{eq_C_integrals}
\mathcal{I}^{\mathrm{num}}_j:=\int_{\mathcal{M}}\epsilon_j^{-d/2}\widetilde K^{ij}(z,z')\widetilde f_j(z')\varrho_j(z')\,\mathrm{d}V(z'),\qquad
\mathcal{I}^{\mathrm{den}}_j:=\int_{\mathcal{M}}\epsilon_j^{-d/2}\widetilde K^{ij}(z,z')\varrho_j(z')\,\mathrm{d}V(z').
\end{equation}
Recall Definition \ref{defn_HCDM} and \eqref{eq_piijdefinition}. Since $\mathrm{d}\mathbb{P}_j=\varrho_j\,\mathrm{d}V$ by Assumption \ref{assu_density}, we can write
\begin{equation}\label{eq_C_ratio}
[\Pi\widetilde{\fb}]_i(z)=\sum_{j\neq i}[\pi_{ij}\widetilde f_j](z)=\frac{\sum_{j\neq i}\epsilon_j^{d/2}\,\mathcal{I}^{\mathrm{num}}_j}{\sum_{k\neq i}\epsilon_k^{d/2}\,\mathcal{I}^{\mathrm{den}}_k}.
\end{equation}
Based on Assumption \ref{assum_main} and the fact that the right-hand side of \eqref{eq_C_ratio} is an average of the values of $\widetilde f_1,\ldots,\widetilde f_\sK,$ we have that 
\begin{equation}\label{eq_C_average}
\big|[\Pi\widetilde{\fb}]_i(z)\big|\le\|\widetilde{\fb}\|_\infty.
\end{equation}
The proofs of Theorems \ref{thm_bias_hmvl} and \ref{thm_bias_hmvl2} basically expand $\mathcal{I}^{\mathrm{num}}_j$ and $\mathcal{I}^{\mathrm{den}}_j$ using Lemma \ref{lemma:A3p}, and then expand the ratio in \eqref{eq_C_ratio} using the following identity
\begin{equation}\label{eq_C_identity}
\frac{\mathsf{f}+y}{1+x}=\mathsf{f}+(y-\mathsf{f}x)-\frac{(y-\mathsf{f}x)\,x}{1+x},\qquad x\neq-1,
\end{equation}
which holds for all real numbers $\mathsf f$ and $y.$ 

\subsection{Proof of Theorem \ref{thm_bias_hmvl}}\label{sec_proof_bias_weak}

We now prove Theorem \ref{thm_bias_hmvl}. Recall $\varpi_{ij}$ and $\overline{\widetilde f_i}$ in \eqref{eq_barwidetildefi} and $\mathfrak{p}_{ij}$ in \eqref{eq:np-z-offset}. For notational simplicity, we write $\varpi_j:=\varpi_{ij}(z)$, $\mathfrak{p}_j:=\mathfrak{p}_{ij}(z)$, $\overline f:=\overline{\widetilde f_i}(z)$, and all functions below are evaluated at $z$. By part (1) of Lemma \ref{lemma:A3p}, applied with $f=\widetilde f_j$, we have that
\begin{equation}\label{eq_C1_expansion}
\mathcal{I}^{\mathrm{num}}_j=\theta_j\widetilde f_j+\epsilon_jb_j+r^{\mathrm{num}}_j,\qquad\mathcal{I}^{\mathrm{den}}_j=\theta_j+\epsilon_ja_j+r^{\mathrm{den}}_j,
\end{equation}
where
\[
a_j:=\frac{\mu}{2d}\big(\Delta_j\theta_j-w_j\theta_j\big),\qquad b_j:=\frac{\mu}{2d}\Big[\theta_j\Delta_j\widetilde f_j+2\langle\nabla_j\widetilde f_j,\nabla_j\theta_j\rangle_j+\widetilde f_j\big(\Delta_j\theta_j-w_j\theta_j\big)\Big],
\]
and, for some constant $C>0$ independent of $i,j,z$ and the bandwidths,
\begin{equation}\label{eq_C1_remainders}
|r^{\mathrm{num}}_j|\le C\|\widetilde{\fb}\|_{C^4}\big(\epsilon_j^2+\mathfrak{p}_j\big),\qquad|r^{\mathrm{den}}_j|\le C\big(\epsilon_j^2+\mathfrak{p}_j\big).
\end{equation}
By \eqref{eq_a2_induced_metric_bounds} and \eqref{eq_densityproperty}, we have $\theta_j\ge\theta_{\min}:=\delta_0C_\iota^{-d}$. Moreover, $\mathrm{J}_j$, $w_j$ and $\varrho_j$ have bounded derivatives up to order two by the smoothness of $\iota_j$ and \eqref{eq_gs_regular_densities}. Hence $|a_j|\le C$ and $|b_j|\le C\|\widetilde{\fb}\|_{C^2}$.

Let $Z:=\sum_{k\neq i}\epsilon_k^{d/2}\theta_k$ and $\gamma_j:=\epsilon_j^{d/2}/Z$. By \eqref{eq_barwidetildefi}, $\gamma_j\theta_j=\varpi_j$; in particular $\gamma_j\le\varpi_j/\theta_{\min}$. Dividing the numerator and the denominator of \eqref{eq_C_ratio} by $Z$ and inserting \eqref{eq_C1_expansion}, we obtain that
\[
[\Pi\widetilde{\fb}]_i(z)=\frac{\overline f+y}{1+x},\qquad y:=\sum_{j\neq i}\gamma_j\big(\epsilon_jb_j+r^{\mathrm{num}}_j\big),\qquad x:=\sum_{j\neq i}\gamma_j\big(\epsilon_ja_j+r^{\mathrm{den}}_j\big),
\]
where we used $\sum_{j\neq i}\gamma_j\theta_j\widetilde f_j=\overline f$ and $\sum_{j\neq i}\gamma_j\theta_j=1$. Note that $1+x=Z^{-1}\sum_{k\neq i}\epsilon_k^{d/2}\mathcal{I}^{\mathrm{den}}_k>0$. Applying \eqref{eq_C_identity} with $\mathsf f=\overline f$, we find that
\begin{equation}\label{eq_C1_decomposition}
\begin{aligned}
&[\Pi\widetilde{\fb}]_i(z)=\overline f+\sum_{j\neq i}\gamma_j\epsilon_j\big(b_j-\overline fa_j\big)+\mathcal{E}_i(z),\\
&\mathcal{E}_i(z):=\sum_{j\neq i}\gamma_j\big(r^{\mathrm{num}}_j-\overline fr^{\mathrm{den}}_j\big)-\frac{(y-\overline fx)\,x}{1+x}.
\end{aligned}
\end{equation}
For the second term, since $\gamma_j=\varpi_j/\theta_j$ and $\langle\nabla_j\widetilde f_j,\nabla_j\theta_j\rangle_j/\theta_j=\langle\nabla_j\widetilde f_j,\nabla_j\log\theta_j\rangle_j$, a direct calculation gives
\[
\gamma_j\epsilon_j\big(b_j-\overline fa_j\big)=\frac{\mu}{2d}\varpi_j\epsilon_j\Big[\Delta_j\widetilde f_j+2\langle\nabla_j\widetilde f_j,\nabla_j\log\theta_j\rangle_j+\big(\widetilde f_j-\overline f\big)\Big(\frac{\Delta_j\theta_j}{\theta_j}-w_j\Big)\Big]=\frac{\mu}{2d}\varpi_j\epsilon_j\mathcal{B}_{ij}[\widetilde{\fb}](z),
\]
where $\mathcal{B}_{ij}$ is defined in \eqref{eq_BIJdefinition}. Hence, it remains to prove that
\begin{equation}\label{eq_C1_goal}
|\mathcal{E}_i(z)|\le C\|\widetilde{\fb}\|_{C^4}\mathfrak{S},\qquad \mathfrak{S}:=\sum_{j\neq i}\varpi_j\big(\epsilon_j^2+\mathfrak{p}_j\big).
\end{equation}

We first control the first sum in \eqref{eq_C1_decomposition}. Since $\overline f$ is a convex combination of the values $\widetilde f_j(z)$, we have $|\overline f|\le\|\widetilde{\fb}\|_\infty$. Together with $\gamma_j\le\varpi_j/\theta_{\min}$ and \eqref{eq_C1_remainders}, we obtain that
\[
\Big|\sum_{j\neq i}\gamma_j\big(r^{\mathrm{num}}_j-\overline fr^{\mathrm{den}}_j\big)\Big|\le\theta_{\min}^{-1}\sum_{j\neq i}\varpi_j\big(|r^{\mathrm{num}}_j|+\|\widetilde{\fb}\|_\infty|r^{\mathrm{den}}_j|\big)\le C\|\widetilde{\fb}\|_{C^4}\mathfrak{S}.
\]
For the second term in $\mathcal{E}_i(z)$, denote $T:=\sum_{j\neq i}\varpi_j(\epsilon_j+\mathfrak{p}_j)$. Since $\epsilon_j\le1$, the bounds below \eqref{eq_C1_remainders} yield that, for some constant $C_x>0$,
\[
|x|\le C_xT,\qquad|y-\overline fx|\le C\|\widetilde{\fb}\|_{C^4}T.
\]

We consider two cases. When  $|x|\le1/2$, we have that $|(y-\overline fx)x/(1+x)|\le2|y-\overline fx||x|\le C\|\widetilde{\fb}\|_{C^4}T^2$. Since $\sum_{j\neq i}\varpi_j=1$, by Jensen's inequality and $\mathfrak{p}_j\le1,$ we have that 
\[
T^2\le\sum_{j\neq i}\varpi_j\big(\epsilon_j+\mathfrak{p}_j\big)^2\le2\sum_{j\neq i}\varpi_j\big(\epsilon_j^2+\mathfrak{p}_j^2\big)\le2\mathfrak{S},
\]
which proves \eqref{eq_C1_goal}. On the other hand, when  $|x|>1/2$, such a case can only occur when the distortion is large. Indeed, $C_xT>1/2$, and if the bandwidths are sufficiently small that $C_x\max_{j\neq i}\epsilon_j\le1/4$, then $C_x\sum_{j\neq i}\varpi_j\mathfrak{p}_j>1/4$, so that $\mathfrak{S}>1/(4C_x)$. In this case we bound $\mathcal{E}_i(z)$ directly from \eqref{eq_C1_decomposition}. By \eqref{eq_C_average}, the convexity bound $|\overline f|\le\|\widetilde{\fb}\|_\infty$, and $|\mathcal{B}_{ij}[\widetilde{\fb}](z)|\le C\|\widetilde{\fb}\|_{C^2}$, we can obtain that 
\[
|\mathcal{E}_i(z)|\le\big|[\Pi\widetilde{\fb}]_i(z)\big|+|\overline f|+\frac{\mu}{2d}\sum_{j\neq i}\varpi_j\epsilon_j\big|\mathcal{B}_{ij}[\widetilde{\fb}](z)\big|\le C\|\widetilde{\fb}\|_{C^2}\le4C_xC\|\widetilde{\fb}\|_{C^2} \mathfrak{S}.
\]

Combining the two cases, we obtain \eqref{eq_C1_goal}, and therefore \eqref{biashmvl} by (\ref{eq_C1_decomposition}). We point out that the bandwidths $\{\epsilon_{ij}\}_{j\neq i}$ need not be comparable, since all remainders are collected with the weights $\varpi_{ij}(z)$. This completes the proof of Theorem \ref{thm_bias_hmvl}. \qed

\subsection{Proof of Theorem \ref{thm_bias_hmvl2}}\label{sec_proof_bias_general}

Recall $\varpi^{\mathrm{near}}_{ij}$ in (\ref{eq_omeganear}) and $\widetilde f^{\mathrm{near}}_i$ in \eqref{eq_barwidetildefi2}, and $t_{ij}$ in part (2) of Lemma \ref{lemma:A3p}. For notational simplicity, we write $\bar z_j:=\bar z^{ij}(z)$, $\alpha_j:=\alpha_{ij}(z)$, $t_j:=t_{ij}(z)$, $\varpi^{\mathrm{near}}_j:=\varpi^{\mathrm{near}}_{ij}(z)$ and $\mathsf f:=\widetilde f^{\mathrm{near}}_i(z)$; note that $\mathsf f$ is a number. By part (2) of Lemma \ref{lemma:A3p}, applied with $f=\widetilde f_j$, we have that
\begin{equation}\label{eq_C2_expansion}
\mathcal{I}^{\mathrm{num}}_j=\alpha_j\varrho_j(\bar z_j)\big[\widetilde f_j(\bar z_j)+t_jB^{\mathrm{num}}_j+r^{\mathrm{num}}_j\big],\qquad\mathcal{I}^{\mathrm{den}}_j=\alpha_j\varrho_j(\bar z_j)\big[1+t_jB^{\mathrm{den}}_j+r^{\mathrm{den}}_j\big],
\end{equation}
where all functions in the following brackets are evaluated at $\bar z_j$,
\[
B^{\mathrm{num}}_j:=\mathcal{L}^{ij}_{z}\widetilde f_j+2\langle\nabla\widetilde f_j,Q\nabla\log\varrho_j\rangle_{\mathrm g}+\widetilde f_j\Big(\frac{\mathcal{L}^{ij}_{z}\varrho_j}{\varrho_j}+V^{ij}(z)\Big),\qquad B^{\mathrm{den}}_j:=\frac{\mathcal{L}^{ij}_{z}\varrho_j}{\varrho_j}+V^{ij}(z),
\]
with $Q=H^{ij}(z)^{-1}$, and
\[
|r^{\mathrm{num}}_j|\le C\|\widetilde{\fb}\|_{C^4}\epsilon_j^2,\qquad|r^{\mathrm{den}}_j|\le C\epsilon_j^2.
\]
We emphasize that, by Lemma \ref{lemma:A3p}, the constant $C$ is independent of the shift $\sks_{ij}(z)$. Moreover, by \eqref{eq_a2_uniform_geometric_bounds}, \eqref{eq_gs_regular_densities} and $\varrho_j\ge\delta_0$, we have $|B^{\mathrm{den}}_j|\le C$ and $|B^{\mathrm{num}}_j|\le C\|\widetilde{\fb}\|_{C^2}$, and by \eqref{eq_a2_time_bound}, $0<t_j\le C\epsilon_j$.

Let $Z:=\sum_{k\neq i}\epsilon_k^{d/2}\alpha_k\varrho_k(\bar z_k)$, so that $\epsilon_j^{d/2}\alpha_j\varrho_j(\bar z_j)/Z=\varpi^{\mathrm{near}}_j$ by \eqref{eq_omeganear}. Dividing the numerator and the denominator of \eqref{eq_C_ratio} by $Z$ and inserting \eqref{eq_C2_expansion}, we obtain that
\[
[\Pi\widetilde{\fb}]_i(z)=\frac{\mathsf f+y}{1+x},\qquad y:=\sum_{j\neq i}\varpi^{\mathrm{near}}_j\big(t_jB^{\mathrm{num}}_j+r^{\mathrm{num}}_j\big),\qquad x:=\sum_{j\neq i}\varpi^{\mathrm{near}}_j\big(t_jB^{\mathrm{den}}_j+r^{\mathrm{den}}_j\big),
\]
where we used $\sum_{j\neq i}\varpi^{\mathrm{near}}_j\widetilde f_j(\bar z_j)=\mathsf f$ and $\sum_{j\neq i}\varpi^{\mathrm{near}}_j=1$. Applying \eqref{eq_C_identity}, we find that
\begin{equation}\label{eq_C2_decomposition}
\begin{aligned}
&[\Pi\widetilde{\fb}]_i(z)=\mathsf f+\sum_{j\neq i}\varpi^{\mathrm{near}}_jt_j\big(B^{\mathrm{num}}_j-\mathsf fB^{\mathrm{den}}_j\big)+\mathcal{E}^{\mathrm{near}}_i(z),\\
&\mathcal{E}^{\mathrm{near}}_i(z):=\sum_{j\neq i}\varpi^{\mathrm{near}}_j\big(r^{\mathrm{num}}_j-\mathsf fr^{\mathrm{den}}_j\big)-\frac{(y-\mathsf fx)\,x}{1+x}.
\end{aligned}
\end{equation}
By the definition \eqref{eq_BIJdefinition2}, $B^{\mathrm{num}}_j-\mathsf fB^{\mathrm{den}}_j=\mathcal{B}^{\mathrm{near}}_{ij}[\widetilde{\fb}](z)$, and by the definition of $t_j$,
\[
\varpi^{\mathrm{near}}_jt_j=\frac1{2d}\varpi^{\mathrm{near}}_j\epsilon_j\frac{m_2(\sks_{ij}(z))}{m_0(\sks_{ij}(z))}.
\]
Hence the second term in \eqref{eq_C2_decomposition} is exactly the first-order term in \eqref{eq:np-bias-theorem}.

It remains to bound $\mathcal{E}^{\mathrm{near}}_i(z)$. By the bounds below \eqref{eq_C2_expansion}, there exists a constant $C_x>0$ such that
\[
|x|\le C_x\sum_{j\neq i}\varpi^{\mathrm{near}}_j\big(\epsilon_j+\epsilon_j^2\big)\le2C_x\max_{j\neq i}\epsilon_j.
\]
Consequently, if the bandwidths are sufficiently small that $2C_x\max_{j\neq i}\epsilon_j\le1/2$, then $|x|\le1/2$, whatever the geometric distortion is. Using $|\mathsf f|\le\|\widetilde{\fb}\|_\infty$ and Jensen's inequality, we conclude that
\[
\begin{aligned}
|\mathcal{E}^{\mathrm{near}}_i(z)|&\le C\|\widetilde{\fb}\|_{C^4}\sum_{j\neq i}\varpi^{\mathrm{near}}_j\epsilon_j^2+2|y-\mathsf fx|\,|x|\le C\|\widetilde{\fb}\|_{C^4}\bigg[\sum_{j\neq i}\varpi^{\mathrm{near}}_j\epsilon_j^2+\Big(\sum_{j\neq i}\varpi^{\mathrm{near}}_j\epsilon_j\Big)^2\bigg]\\
&\le C\|\widetilde{\fb}\|_{C^4}\sum_{j\neq i}\varpi^{\mathrm{near}}_{ij}(z)\epsilon_{ij}^2.
\end{aligned}
\]
This proves \eqref{eq:np-bias-theorem}. We point out that, in contrast to the proof of Theorem~\ref{thm_bias_hmvl}, only one case is needed here. The relative remainder estimates in part~(2) of Lemma~\ref{lemma:A3p} give $|x|\le C\max_{j\ne i}\epsilon_{ij}$ uniformly in the shifts $\sks_{ij}(z)$. Hence, sufficiently small bandwidths ensure $|x|\le 1/2$, regardless of the magnitude of the leading kernel masses. This completes the proof of Theorem \ref{thm_bias_hmvl2}. \qed

\subsection{Proof of Theorem \ref{thm_varianceanalysis}}\label{sec_proof_variance}

Fix $1\le s\le\sn$. By \eqref{eq_sl}, the $s$-th row corresponds to the $s'$-th sample of batch $\ell$. Let $z:=\iota_\ell^{-1}(\xb^\ell_{s'})=x^\ell_{s'}\in\mathcal{M}$ be its latent point. For $k\neq\ell$, recall the latent samples $x^k_1,\ldots,x^k_{n_k}$ of batch $k$ in Assumption \ref{assu_sampling}, so that $\xb^k_j=\iota_k(x^k_j)$ and $\bm f_k(j)=\widetilde f_k(x^k_j)$ by \eqref{eq_reduceiotatoM}. For notational simplicity, we write
\[
\epsilon_k:=\epsilon_{\ell k}=\epsilon_{k\ell},\qquad\mathsf m_k:=m_0(\sks_{\ell k}(z)),\qquad\|\widetilde{\fb}\|_\infty:=\max_{k}\|\widetilde f_k\|_\infty,
\]
where $\sks_{\ell k}(z)$ is the shift in \eqref{eq_sijnotation}, not to be confused with the row index $s$. 

We first rewrite the $s$-th entry of $\mathcal{A}^{\clean}\bm f$ as a ratio of empirical kernel averages. Recall (\ref{eq_C_integrals}) and (\ref{eq_C_ratio}). Since the diagonal blocks of $\mathcal{K}^{\clean}_0$ vanish and $\mathcal{K}^{\clean}=\mathcal{K}^{\clean}_0\mathcal{S}$, by \eqref{eq_Atitle}, we have that
\begin{equation}\label{eq_C3_empirical}
[\mathcal{A}^{\clean}\bm f](s)=\frac{\sum_{k\neq\ell}n_k^{-1}\sum_{j=1}^{n_k}\widetilde K^{\ell k}(z,x^k_j)\widetilde f_k(x^k_j)}{\sum_{k\neq\ell}n_k^{-1}\sum_{j=1}^{n_k}\widetilde K^{\ell k}(z,x^k_j)}=\frac{\sum_{k\neq\ell}\nu_k\widehat{\mathcal{I}}^{\mathrm{num}}_k}{\sum_{k\neq\ell}\nu_k\widehat{\mathcal{I}}^{\mathrm{den}}_k},
\end{equation}
where $\nu_k:=\epsilon_k^{d/2}/\sum_{m\neq\ell}\epsilon_m^{d/2}$ and
\[
\widehat{\mathcal{I}}^{\mathrm{num}}_k:=\frac1{n_k}\sum_{j=1}^{n_k}\epsilon_k^{-d/2}\widetilde K^{\ell k}(z,x^k_j)\widetilde f_k(x^k_j),\qquad\widehat{\mathcal{I}}^{\mathrm{den}}_k:=\frac1{n_k}\sum_{j=1}^{n_k}\epsilon_k^{-d/2}\widetilde K^{\ell k}(z,x^k_j).
\]
By Assumptions \ref{assu_model} and \ref{assu_sampling}, the batches are independent and the samples are i.i.d.\ within each batch. Hence, conditionally on $z$, the points $x^k_1,\ldots,x^k_{n_k}$ are i.i.d.\ with law $\mathbb{P}_k$ for every $k\neq\ell$, and
\[
\mathbb{E}\big[\widehat{\mathcal{I}}^{\mathrm{num}}_k\,\big|\,z\big]=\mathcal{I}^{\mathrm{num}}_k,\qquad\mathbb{E}\big[\widehat{\mathcal{I}}^{\mathrm{den}}_k\,\big|\,z\big]=\mathcal{I}^{\mathrm{den}}_k,
\]
where $\mathcal{I}^{\mathrm{num}}_k,\mathcal{I}^{\mathrm{den}}_k$ are defined in \eqref{eq_C_integrals} with $(i,j)$ replaced by $(\ell,k)$. Denote $\mathcal{I}^{\mathrm{num}}:=\sum_{k\neq\ell}\nu_k\mathcal{I}^{\mathrm{num}}_k$, $\mathcal{I}^{\mathrm{den}}:=\sum_{k\neq\ell}\nu_k\mathcal{I}^{\mathrm{den}}_k$, and similarly $\widehat{\mathcal{I}}^{\mathrm{num}},\widehat{\mathcal{I}}^{\mathrm{den}}$. By \eqref{eq_C_ratio}, after cancelling the common factor $\sum_{m\neq\ell}\epsilon_m^{d/2}$, we have that 
\[
\frac{\mathcal{I}^{\mathrm{num}}}{\mathcal{I}^{\mathrm{den}}}=[\Pi\widetilde{\fb}]_\ell(z)=[\Pi\widetilde{\fb}](s),\qquad\bigg|\frac{\mathcal{I}^{\mathrm{num}}}{\mathcal{I}^{\mathrm{den}}}\bigg|\le\|\widetilde{\fb}\|_\infty,
\]
where the inequality follows from \eqref{eq_C_average}.

Next, we collect the deterministic inputs. By \eqref{eq_A3p_mass} in Lemma \ref{lemma:A3p}, for sufficiently small bandwidths, we obtain that 
\begin{equation}\label{eq_C3_mass}
c_{\mathrm{den}}\,\mathsf m_k\le\mathcal{I}^{\mathrm{den}}_k\le C_{\mathrm{den}}\,\mathsf m_k,\qquad c_{\mathrm{den}}:=\frac12\delta_0\mathsf{c}_2^{-d/2},\quad C_{\mathrm{den}}:=2\delta_0^{-1}\mathsf{c}_1^{-d/2}.
\end{equation}
In particular, $\mathcal{I}^{\mathrm{den}}\ge c_{\mathrm{den}}\mathsf M$ with $\mathsf M:=\sum_{k\neq\ell}\nu_k\mathsf m_k$. We point out that \eqref{eq_C3_mass} holds for every geometric distortion and every shift $\sks_{\ell k}(z)$; this two-sided bound is the only geometric input of the proof. Moreover, by part (4) of Lemma \ref{lem_momentproperty} and \eqref{eq_additional}, for all $z'\in\mathcal{M}$,
\begin{equation}\label{eq_C3_envelope}
\widetilde K^{\ell k}(z,z')\le C_KK(\sks_{\ell k}(z))\le C_K\mathsf C^{-1}\mathsf m_k.
\end{equation}

We now bound a single summand. Fix $k\neq\ell$ and let $X:=\epsilon_k^{-d/2}\widetilde K^{\ell k}(z,Y)\widetilde f_k(Y)$ with $Y\sim\mathbb{P}_k$, conditionally on $z$. By \eqref{eq_C3_envelope}, $|X|\le c_k:=C_K\mathsf C^{-1}\|\widetilde{\fb}\|_\infty\epsilon_k^{-d/2}\mathsf m_k$. Moreover, using $(\widetilde K^{\ell k})^2\le C_KK(\sks_{\ell k}(z))\widetilde K^{\ell k}$, \eqref{eq_C3_envelope} and \eqref{eq_C3_mass}, we have that
\[
\mathbb{E}\big[X^2\,\big|\,z\big]\le\|\widetilde{\fb}\|_\infty^2\epsilon_k^{-d}C_KK(\sks_{\ell k}(z))\int_{\mathcal{M}}\widetilde K^{\ell k}(z,z')\varrho_k(z')\,\mathrm{d}V(z')\le\sigma_k^2:=C_KC_{\mathrm{den}}\mathsf C^{-1}\|\widetilde{\fb}\|_\infty^2\epsilon_k^{-d/2}\mathsf m_k^2.
\]
The same bounds hold for the summands of $\widehat{\mathcal{I}}^{\mathrm{den}}_k$ with $\|\widetilde{\fb}\|_\infty$ replaced by $1$. We emphasize that both bounds are proportional to $\mathsf m_k$ and $\mathsf m_k^2$, i.e., to the mean $\mathcal{I}^{\mathrm{den}}_k$ and its square. This relative concentration is the role of the condition \eqref{eq_additional}.

Let $\Gamma>1$ and $\mathsf L:=\Gamma\log\sn$. By Lemma \ref{lem_bernsteininequality}, applied to $X$ and to $-X$, conditionally on $z$ we have that for all $t>0$,
\[
\mathbb{P}\Big(\big|\widehat{\mathcal{I}}^{\mathrm{num}}_k-\mathcal{I}^{\mathrm{num}}_k\big|\ge t\,\Big|\,z\Big)\le2\exp\Big(-\frac{n_kt^2}{2(\sigma_k^2+c_kt/3)}\Big).
\]
Choose $t_k:=\sqrt{4\sigma_k^2\mathsf L/n_k}+\frac43c_k\mathsf L/n_k$. If $\sigma_k^2\ge c_kt_k/3$, the exponent is at least $n_kt_k^2/(4\sigma_k^2)\ge\mathsf L$; otherwise, it is at least $3n_kt_k/(4c_k)\ge\mathsf L$. Hence the above probability is at most $2\sn^{-\Gamma}$. Denote $\mathsf a_k:=\mathsf L/(n_k\epsilon_k^{d/2})$ and $C_1:=\max\{2\sqrt{C_KC_{\mathrm{den}}/\mathsf C},\,\frac43C_K/\mathsf C\}$. Then
\[
t_k\le C_1\|\widetilde{\fb}\|_\infty\,\mathsf m_k\big(\sqrt{\mathsf a_k}+\mathsf a_k\big),
\]
and the same holds for $\widehat{\mathcal{I}}^{\mathrm{den}}_k$ with $\|\widetilde{\fb}\|_\infty$ replaced by $1$. Let $\Omega_s$ be the event that all these $2(\sK-1)$ deviations are below their thresholds. By a union bound, $\mathbb{P}(\Omega_s\,|\,z)\ge1-4(\sK-1)\sn^{-\Gamma}$.

We now perturb the ratio \eqref{eq_C3_empirical}. Denote $\bar{\mathsf a}:=\max_{k\neq\ell}\mathsf a_k$. On $\Omega_s$, summing over $k$ with the weights $\nu_k$, we obtain that
\[
\big|\widehat{\mathcal{I}}^{\mathrm{num}}-\mathcal{I}^{\mathrm{num}}\big|\le C_1\|\widetilde{\fb}\|_\infty\,\mathsf M\big(\sqrt{\bar{\mathsf a}}+\bar{\mathsf a}\big),\qquad\big|\widehat{\mathcal{I}}^{\mathrm{den}}-\mathcal{I}^{\mathrm{den}}\big|\le C_1\mathsf M\big(\sqrt{\bar{\mathsf a}}+\bar{\mathsf a}\big).
\]
Suppose that $\bar{\mathsf a}\le1$ and $C_1(\sqrt{\bar{\mathsf a}}+\bar{\mathsf a})\le c_{\mathrm{den}}/2$. Then $\widehat{\mathcal{I}}^{\mathrm{den}}\ge\mathcal{I}^{\mathrm{den}}-c_{\mathrm{den}}\mathsf M/2\ge\mathcal{I}^{\mathrm{den}}/2\ge c_{\mathrm{den}}\mathsf M/2$. Using the identity
\[
\frac{\widehat{\mathcal{I}}^{\mathrm{num}}}{\widehat{\mathcal{I}}^{\mathrm{den}}}-\frac{\mathcal{I}^{\mathrm{num}}}{\mathcal{I}^{\mathrm{den}}}=\frac1{\widehat{\mathcal{I}}^{\mathrm{den}}}\bigg[\big(\widehat{\mathcal{I}}^{\mathrm{num}}-\mathcal{I}^{\mathrm{num}}\big)-\frac{\mathcal{I}^{\mathrm{num}}}{\mathcal{I}^{\mathrm{den}}}\big(\widehat{\mathcal{I}}^{\mathrm{den}}-\mathcal{I}^{\mathrm{den}}\big)\bigg],
\]
we conclude that on $\Omega_s$
\begin{equation}\label{eq_C3_final}
\big|[\mathcal{A}^{\clean}\bm f](s)-[\Pi\widetilde{\fb}](s)\big|\le\frac{2}{c_{\mathrm{den}}\mathsf M}\cdot2C_1\|\widetilde{\fb}\|_\infty\,\mathsf M\big(\sqrt{\bar{\mathsf a}}+\bar{\mathsf a}\big)\le\frac{8C_1}{c_{\mathrm{den}}}\|\widetilde{\fb}\|_\infty\sqrt{\bar{\mathsf a}}.
\end{equation}
We point out that the total kernel mass $\mathsf M$ cancels in \eqref{eq_C3_final}, so that there is no inverse-kernel-mass penalty, even if $\mathsf M$ is exponentially small.

Finally, we take a union bound over all rows. Since \eqref{eq_C3_final} holds conditionally on every $z$, it holds unconditionally, and it holds simultaneously for all $1\le s\le\sn$ with probability at least $1-4(\sK-1)\sn^{1-\Gamma}$, provided that $\bar{\mathsf a}\le1$, $C_1(\sqrt{\bar{\mathsf a}}+\bar{\mathsf a})\le c_{\mathrm{den}}/2$ and the bandwidths are sufficiently small for every $\ell$. These conditions hold for all large $\sn$ by \eqref{eq_bandwidthbound}. Indeed, \eqref{eq_bandwidthbound} is required for all ordered pairs $k\neq\ell$, and $\epsilon_{k\ell}=\epsilon_{\ell k}$, so that $\mathsf a_k=\Gamma\log\sn/(n_k\epsilon_{\ell k}^{d/2})=\oo(1)$ for every fixed $\Gamma$. Moreover,
\[
\sqrt{\bar{\mathsf a}}=\sqrt{\Gamma\log\sn}\,\max_{k\neq\ell}\frac1{n_k^{1/2}\epsilon_{k\ell}^{d/4}}\le\sqrt{\Gamma\log\sn}\sum_{k\neq\ell}\frac1{n_k^{1/2}\epsilon_{k\ell}^{d/4}}.
\]
Given any small $\upsilon>0$ and large $D>0$, we choose $\Gamma=D+2$. Then $8C_1c_{\mathrm{den}}^{-1}\|\widetilde{\fb}\|_\infty\sqrt{\Gamma\log\sn}\le\sn^\upsilon$ and $4(\sK-1)\sn^{1-\Gamma}\le\sn^{-D}$ for all large $\sn$. This proves the claim of Theorem \ref{thm_varianceanalysis} with stochastic domination taken with respect to $\sn$; it is the same with respect to $\min_kn_k$ if the batch sizes are polynomially comparable.

This completes the proof of Theorem \ref{thm_varianceanalysis}. \qed

}

\section{Technical proofs for Section \ref{sec_noisy}}\label{sec_technicalproofs5}
In this section, we prove Theorems \ref{thm_robustnesshmvl} and \ref{thm_bandwidth}. We first collect the notation and three auxiliary lemmas in Section \ref{sec_D_prelim}. Then Theorem \ref{thm_robustnesshmvl} is proved in Section \ref{sec_D_proof51} and Theorem \ref{thm_bandwidth} in Section \ref{sec_D_proof54}.

\subsection{A representation of cross-batch differences}
\label{sec_cross_representation}



To facilitate the proofs of Theorems~\ref{thm_robustnesshmvl}
and~\ref{thm_bandwidth}, we introduce an equivalent representation
of the cross-batch differences. For $1\leq \ell_1\neq\ell_2\leq\sK$, we write
\[
\bm{w}_{i,j}^{\ell_1,\ell_2}
=
\underbrace{\big(\mathbf{x}_i^{\ell_1}
-\mathbf{x}_j^{\ell_2}\big)}_{:=\bm{x}_{i,j}^{\ell_1,\ell_2}}
+
\underbrace{\big(\bm{\zeta}_i^{\ell_1}
-\bm{\zeta}_j^{\ell_2}\big)}_{:=\bm{z}_{i,j}^{\ell_1,\ell_2}}.
\]
We next explain how the analysis of our algorithm under (\ref{eq_datamodel}) can be reduced to that of the spiked covariance matrix model \cite{johnstone2001distribution}, following the discussion in Section A.1 of \cite{9927456} with some necessary modifications.
We choose an orthogonal matrix
$\mathrm{R}_{\ell_1,\ell_2}\in\mathbb{R}^{p\times p}$
such that
\vspace*{-3pt}
\begin{equation}\label{eq_rotationzeros}
\small \mathrm{R}_{\ell_1, \ell_2} \bm{x}_{i,j}^{\ell_1, \ell_2}=(\bm{s}_{i,j}^{\ell_1, \ell_2},\mathbf{0}_{p-r_{\ell_1, \ell_2}}), \ \  \bm{s}_{i,j}^{\ell_1, \ell_2} \in \mathbb{R}^{r_{\ell_1, \ell_2}},  \vspace*{-3pt}
\end{equation}
where $r_{\ell_1,\ell_2}$ is the dimension of the smallest
linear subspace supporting $\bm{x}_{i,j}^{\ell_1,\ell_2}$,
and
\vspace*{-3pt}
\begin{equation*}
\small \operatorname{Cov}(\bm{s}_{i,j}^{\ell_1, \ell_2})=\operatorname{diag} \left(\lambda^{\ell_1, \ell_2}_{1}, \cdots, \lambda^{\ell_1, \ell_2}_{r_{\ell_1, \ell_2}} \right), \ \ \mathbb{E} (\bm{s}_{i,j}^{\ell_1, \ell_2})= \bm{\mu}^{\ell_1, \ell_2} \in \mathbb{R}^{r_{\ell_1, \ell_2}}. \vspace*{-3pt}
\end{equation*} 

Since orthogonal transformations preserve Euclidean distances,
we have
\begin{align}\label{eq_D_m}
M_{\ell_1,\ell_2}
&=\mathbb{E}\|\bm{x}_{i,j}^{\ell_1,\ell_2}\|_2^2
=\mathbb{E}\|\bm{s}_{i,j}^{\ell_1,\ell_2}\|_2^2=\sum_{k=1}^{r_{\ell_1,\ell_2}}
\lambda_k^{\ell_1,\ell_2}
+\|\bm{\mu}^{\ell_1,\ell_2}\|_2^2.
\end{align}
Recall (\ref{eq_matrixdefinition}). Under Assumption \ref{assu_noiseassumption}, we can see that \vspace*{-3pt}
\begin{equation}\label{eq_afterrationmean}
\small \mathbb{E}(\mathrm{R}_{\ell_1, \ell_2} \bm{w}_{i,j}^{\ell_1, \ell_2})=(\bm{\mu}^{\ell_1, \ell_2}, \mathbf{0}_{p-r_{\ell_1, \ell_2}}), \vspace*{-3pt}
\end{equation}
and \vspace*{-3pt}
\begin{equation}\label{eq_afterrationvariance}
\small \operatorname{Cov}(\mathrm{R}_{\ell_1, \ell_2} \bm{w}_{i,j}^{\ell_1, \ell_2})=\operatorname{diag}\{\lambda_1^{\ell_1, \ell_2},\cdots, \lambda_{r_{\ell_1, \ell_2}}^{\ell_1, \ell_2}, 0, \cdots, 0\}+\mathrm{R}_{\ell_1, \ell_2} C_{\ell_1, \ell_2} \mathrm{R}_{\ell_1, \ell_2}^\top. \vspace*{-3pt}
\end{equation}

Due to the rotational invariance of the distance that  
$\|\mathrm{R}_{\ell_1, \ell_2} \bm{w}_{i,j}^{\ell_1, \ell_2}\|=\|\bm{w}_{i,j}^{\ell_1, \ell_2} \|,$ we can instead work with $\mathrm{R}_{\ell_1, \ell_2} \bm{w}_{i,j}^{\ell_1, \ell_2}$ satisfying (\ref{eq_afterrationmean}) and (\ref{eq_afterrationvariance}). Our proposed algorithm focuses on extracting information across batches, and its robustness can therefore be characterized by the \emph{signal-to-noise ratio} (SNR) between batches. More specifically, for $1 \leq \ell_1, \ell_2 \leq \sK,$  \vspace*{-3pt}
\begin{equation}\label{eq_NSRdefinition}
\small \SNR_{\ell_1, \ell_2}:=\frac{\sum_{i=1}^{r_{\ell_1, \ell_2}} \lambda_i^{\ell_1, \ell_2}+\|\bm{\mu}^{\ell_1, \ell_2}\|_2^2}{\operatorname{tr}( \sigma^2_{\ell_1} \Sigma_{\ell_1}+ \sigma^2_{\ell_2} \Sigma_{\ell_2})}, \vspace*{-3pt} 
\end{equation} 
{Note that to properly model geometric distortion from batch to batch, we do not assume $\bm{\mu}^{\ell_1, \ell_2}=0$. Instead, it is viewed as part of the signal, as is defined in \eqref{eq_NSRdefinition}.}

We use this representation throughout the subsequent proofs.

\subsection{Notation and preliminary lemmas}\label{sec_D_prelim}

Throughout this section, $C,c>0$ denote constants that may change from line to line. They do not depend on $n$, on the batch indices, or on the sample indices. Recall $n=\min_{1\le\ell\le\sK}n_\ell$ in (\ref{eq_dimensionone}) and the total sample size $\sn$ in \eqref{eq_defnn}. By the assumption of \eqref{eq_dimensionone}, $\sn$ and $p$ are bounded by a power of $n$.

We first fix some notation. Recall (\ref{eq_D_m}) and (\ref{eq_cross_signal_strength}). We have that
%
%
%
\begin{equation}\label{eq_D_mmean}
M_{\ell,\ell'}= M_{\ell',\ell}.
\end{equation}
 By \eqref{eq_hahahahha}, there are constants $0<c_1\le c_2$ such that
\begin{equation}\label{eq_D_epsilon}
c_1\sfc\, M_{\ell,\ell'}\le\epsilon_{\ell,\ell'}\le c_2\sfc\, M_{\ell,\ell'},\qquad 1\le\ell\neq\ell'\le\sK.
\end{equation}
Recall that the bandwidths in Theorem \ref{thm_robustnesshmvl} are deterministic; this is used only in the proof of \eqref{eq_D_degreelower}.

Next, for $1\le\ell\neq\ell'\le\sK$, recall $C_{\ell,\ell'}$ in \eqref{eq_matrixdefinition} and $L_{\ell,\ell'}$ in \eqref{eq_Ldefinition}, and set
\begin{equation}\label{eq_D_psi}
\psi_{\ell,\ell'}:=\frac{1}{\SNR_{\ell,\ell'}}+\frac{\sqrt{\|C_{\ell,\ell'}\|\,(L_{\ell,\ell'}+L_{\ell',\ell})}}{ M_{\ell,\ell'}},\qquad\text{so that}\qquad\Psi=\max_{\ell}\sum_{\ell'\neq\ell}\psi_{\ell,\ell'}.
\end{equation}
Since $C_{\ell,\ell'}=C_{\ell',\ell}$, $\operatorname{tr}(C_{\ell,\ell'})= M_{\ell,\ell'}/\SNR_{\ell,\ell'}$ by \eqref{eq_NSRdefinition}, and \eqref{eq_D_mmean} holds, we have $\psi_{\ell,\ell'}=\psi_{\ell',\ell}$.

Moreover, for $1\le\ell\neq\ell'\le\sK$, $1\le i\le n_\ell$ and $1\le j\le n_{\ell'}$, we write
\[
\bm x_{i,j}:=\xb_i^{\ell}-\xb_j^{\ell'},\qquad\bm z_{i,j}:=\bm\zeta_i^{\ell}-\bm\zeta_j^{\ell'},\qquad\yb_i^{\ell}-\yb_j^{\ell'}=\bm x_{i,j}+\bm z_{i,j}.
\]
These are the vectors $\bm x_{i,j}^{\ell,\ell'}$ (clean difference) and $\bm z_{i,j}^{\ell,\ell'}$ (noise difference) of Section \ref{sec_cross_representation}, with the batch indices suppressed.

Finally, recall from the introduction that an event holds \emph{with high probability} if, for every $D>0$, its probability is at least $1-n^{-D}$ for all $n\ge n_0(D)$. If each of at most $n^{C}$ events holds with probability at least $1-n^{-D}$ for all $n\ge n_0(D)$, with $n_0(D)$ not depending on the event, then by a union bound their intersection again holds with high probability. If $X\le C(\log n)^{1/2}Y$ with high probability, then $X\prec Y$, since $(\log n)^{1/2}\le n^{\upsilon}$ for every fixed $\upsilon>0$ and large $n$.

The first lemma restates the noise bounds of Remark \ref{rem_generalization} with an explicit logarithmic factor in place of $\prec$. The factor $(\log n)^{1/2}$ in (2) below is the source of the factor $\sqrt{\log n}$ in the second condition of \eqref{eq_conditionone}.

\begin{lem}\label{lem_D_noise}
Suppose Assumption \ref{assu_noiseassumption} and \eqref{eq_dimensionone} hold. Then the following statements hold with high probability.
\begin{enumerate}
\item[(1).] For all $1\le\ell\le\sK$ and $1\le i\le n_\ell$, $\|\bm\zeta_i^\ell\|_2^2\le C\sigma_\ell^2\operatorname{tr}(\Sigma_\ell)$.
\item[(2).] Let $\mathcal V$ be a set of at most $n^{C_0}$ vectors in $\mathbb{R}^p$, for a fixed $C_0>0$, that is independent of the noise. Then for all $1\le\ell\le\sK$, $1\le i\le n_\ell$ and $\mathbf v\in\mathcal V$,
\[
|\mathbf v^\top\bm\zeta_i^\ell|\le C\sigma_\ell\big(\mathbf v^\top\Sigma_\ell\mathbf v\big)^{1/2}(\log n)^{1/2}.
\]
\end{enumerate}
\end{lem}
\begin{proof}
Fix $\ell$ and $i$, and write $\bm\zeta=\bm\zeta_i^\ell$, $\sigma=\sigma_\ell$, $\Sigma=\Sigma_\ell$. By Assumption \ref{assu_noiseassumption}, $\bm\zeta=\sigma\Sigma^{1/2}\mathbf w$, where $\mathbf w:=\bm\xi_i^\ell/\sigma$ has independent, centered coordinates with unit variance and sub-Gaussian norm at most a constant $B_\xi$. Moreover, the eigenvalues of $\Sigma$ lie in $[c_\Sigma,C_\Sigma]$ for constants $0<c_\Sigma\le C_\Sigma$, so that
\begin{equation}\label{eq_D_sigma}
\operatorname{tr}(\Sigma)\ge c_\Sigma p,\qquad\|\Sigma\|_{\mathrm F}\le C_\Sigma p^{1/2},\qquad\|\Sigma\|\le C_\Sigma.
\end{equation}
Fix $D>0$. For (1), we have $\|\bm\zeta\|_2^2=\sigma^2\mathbf w^\top\Sigma\mathbf w$ and $\mathbb{E}\,\mathbf w^\top\Sigma\mathbf w=\operatorname{tr}(\Sigma)$. By the Hanson--Wright inequality \cite[Theorem 6.2.1]{Vershynin2018HighDimensionalProbability}, for all $t\ge0$,
\[
\mathbb{P}\big(|\mathbf w^\top\Sigma\mathbf w-\operatorname{tr}(\Sigma)|>t\big)\le2\exp\Big(-c\min\Big\{\frac{t^2}{B_\xi^4\|\Sigma\|_{\mathrm F}^2},\frac{t}{B_\xi^2\|\Sigma\|}\Big\}\Big).
\]
Taking $t=C(\|\Sigma\|_{\mathrm F}(\log n)^{1/2}+\|\Sigma\|\log n)$ with $C$ large, the right-hand side is at most $2n^{-D}$. By \eqref{eq_D_sigma}, $t\le C((p\log n)^{1/2}+\log n)$. Since $p\asymp n^{\gamma_0}$ by \eqref{eq_dimensionone}, we have $\log n\le p$ for large $n$, so $t\le Cp\le C\operatorname{tr}(\Sigma)$. Hence $\|\bm\zeta\|_2^2\le C\sigma^2\operatorname{tr}(\Sigma)$ with probability at least $1-2n^{-D}$.

For (2), first let $\mathbf v$ be deterministic. Then $\mathbf v^\top\bm\zeta=\sigma\mathbf a^\top\mathbf w$ with $\mathbf a:=\Sigma^{1/2}\mathbf v$. By \cite[Proposition 2.6.1]{Vershynin2018HighDimensionalProbability} (sums of independent sub-Gaussian variables), $\|\mathbf a^\top\mathbf w\|_{\psi_2}\le CB_\xi\|\mathbf a\|_2$; hence, by the general Hoeffding inequality \cite[Theorem 2.6.2]{Vershynin2018HighDimensionalProbability}, for all $t\ge0$,
\[
\mathbb{P}\big(|\mathbf v^\top\bm\zeta|>t\big)\le2\exp\Big(-\frac{ct^2}{B_\xi^2\sigma^2\,\mathbf v^\top\Sigma\mathbf v}\Big).
\]
Taking $t=C\sigma(\mathbf v^\top\Sigma\mathbf v)^{1/2}(\log n)^{1/2}$ with $C$ large, the right-hand side is at most $2n^{-D}$. If $\mathcal V$ is random but independent of the noise, we apply this bound conditionally on $\mathcal V$; the constant does not depend on $\mathbf v$, so the bound also holds unconditionally.

Finally, statement (1) involves $\sn$ events and statement (2) at most $\sn n^{C_0}$ events. By \eqref{eq_dimensionone}, both numbers are bounded by a power of $n$. Since $D$ is arbitrary, a union bound completes the proof.
\end{proof}

The second lemma bounds the clean differences deterministically through the scale $L$ in \eqref{eq_Ldefinition}.

\begin{lem}\label{lem_D_distance}
Suppose Assumptions \ref{assu_model} and \ref{assu_sampling} hold. For $1\le\ell\le\sK$, denote $\bar\xb_\ell:=\mathbb{E}\xb_1^\ell$ and $v_\ell:=\operatorname{Tr}\operatorname{Cov}(\xb_1^\ell)$. Then for all $1\le\ell\neq\ell'\le\sK$, the following statements hold.
\begin{enumerate}
\item[(1).] For every $\mathbf x\in\iota_\ell(\mathcal{M})$, $\mathbb{E}\|\mathbf x-\xb_1^{\ell'}\|_2^2=\|\mathbf x-\bar\xb_{\ell'}\|_2^2+v_{\ell'}\le L_{\ell,\ell'}$.
\item[(2).] For every $\mathbf x\in\iota_\ell(\mathcal{M})$ and $\mathbf x'\in\iota_{\ell'}(\mathcal{M})$, $\|\mathbf x-\mathbf x'\|_2^2\le8(L_{\ell,\ell'}+L_{\ell',\ell})$. In particular, $\|\bm x_{i,j}\|_2^2\le8(L_{\ell,\ell'}+L_{\ell',\ell})$ for all $i,j$.
\end{enumerate}
\end{lem}
\begin{proof}
For (1), expanding the square around $\bar\xb_{\ell'}$ gives the identity, and the inequality follows from \eqref{eq_Ldefinition}, since $\mathbf x=\iota_\ell(z)$ for some $z\in\mathcal{M}$.

For (2), by (1) and $v_{\ell'}\ge0$, we have $\|\mathbf x-\bar\xb_{\ell'}\|_2^2\le L_{\ell,\ell'}$, and similarly $\|\mathbf x'-\bar\xb_{\ell}\|_2^2\le L_{\ell',\ell}$. Moreover, since $\xb_1^\ell\in\iota_\ell(\mathcal{M})$, Jensen's inequality and (1) give
\[
\|\bar\xb_\ell-\bar\xb_{\ell'}\|_2^2=\|\mathbb{E}\xb_1^\ell-\bar\xb_{\ell'}\|_2^2\le\mathbb{E}\|\xb_1^\ell-\bar\xb_{\ell'}\|_2^2\le L_{\ell,\ell'}.
\]
By the triangle inequality,
\[
\|\mathbf x-\mathbf x'\|_2\le\|\mathbf x-\bar\xb_{\ell'}\|_2+\|\bar\xb_{\ell'}-\bar\xb_\ell\|_2+\|\bar\xb_\ell-\mathbf x'\|_2\le2L_{\ell,\ell'}^{1/2}+L_{\ell',\ell}^{1/2}.
\]
Squaring and using $(a+b)^2\le2a^2+2b^2$ yields $\|\mathbf x-\mathbf x'\|_2^2\le8L_{\ell,\ell'}+2L_{\ell',\ell}$, which implies (2). The last claim holds because $\xb_i^\ell\in\iota_\ell(\mathcal{M})$ and $\xb_j^{\ell'}\in\iota_{\ell'}(\mathcal{M})$.
\end{proof}

The third lemma compares the noisy and clean squared distances for all cross-batch pairs simultaneously.

\begin{lem}\label{lem_D_entry}
Suppose Assumptions \ref{assu_model}--\ref{assu_noiseassumption} and \eqref{eq_dimensionone} hold. Then with high probability, for all $1\le\ell\neq\ell'\le\sK$, $1\le i\le n_\ell$ and $1\le j\le n_{\ell'}$,
\begin{equation}\label{eq_D_entry}
\Big|\|\yb_i^\ell-\yb_j^{\ell'}\|_2^2-\|\xb_i^\ell-\xb_j^{\ell'}\|_2^2\Big|\le C\Big(\operatorname{tr}(C_{\ell,\ell'})+(\log n)^{1/2}\sqrt{\|C_{\ell,\ell'}\|(L_{\ell,\ell'}+L_{\ell',\ell})}\Big)\le C(\log n)^{1/2}\,\mathsf m_{\ell,\ell'}\,\psi_{\ell,\ell'}.
\end{equation}
\end{lem}
\begin{proof}
We work on the event of Lemma \ref{lem_D_noise}, applied with $\mathcal V:=\{\bm x_{i,j}\}$, the set of all clean cross-batch differences. This set has at most $\sn^2$ elements, a power of $n$ by \eqref{eq_dimensionone}, and it is independent of the noise by Assumption \ref{assu_noiseassumption}. Since $\yb_i^\ell-\yb_j^{\ell'}=\bm x_{i,j}+\bm z_{i,j}$,
\[
\|\yb_i^\ell-\yb_j^{\ell'}\|_2^2-\|\xb_i^\ell-\xb_j^{\ell'}\|_2^2=\|\bm z_{i,j}\|_2^2+2\bm x_{i,j}^\top\bm z_{i,j}.
\]
For the first term, $\|\bm z_{i,j}\|_2^2\le2\|\bm\zeta_i^\ell\|_2^2+2\|\bm\zeta_j^{\ell'}\|_2^2\le C\operatorname{tr}(C_{\ell,\ell'})$ by part (1) of Lemma \ref{lem_D_noise} and \eqref{eq_matrixdefinition}. For the second term, part (2) of Lemma \ref{lem_D_noise} with $\mathbf v=\bm x_{i,j}$, together with $\sqrt a+\sqrt b\le\sqrt{2(a+b)}$, gives
\[
|\bm x_{i,j}^\top\bm z_{i,j}|\le|\bm x_{i,j}^\top\bm\zeta_i^\ell|+|\bm x_{i,j}^\top\bm\zeta_j^{\ell'}|\le C(\log n)^{1/2}\big(\bm x_{i,j}^\top C_{\ell,\ell'}\bm x_{i,j}\big)^{1/2}\le C(\log n)^{1/2}\|C_{\ell,\ell'}\|^{1/2}\|\bm x_{i,j}\|_2.
\]
By part (2) of Lemma \ref{lem_D_distance}, $\|\bm x_{i,j}\|_2\le(8(L_{\ell,\ell'}+L_{\ell',\ell}))^{1/2}$. This proves the first inequality in \eqref{eq_D_entry}. The second follows from $\operatorname{tr}(C_{\ell,\ell'})= M_{\ell,\ell'}/\SNR_{\ell,\ell'}$ and \eqref{eq_D_psi}.
\end{proof}

\begin{rem}
Lemma \ref{lem_D_entry} uses the clean geometry only through the deterministic bound of Lemma \ref{lem_D_distance}. This is why the cross term in \eqref{eq_Psidefinition} involves $L_{\ell,\ell'}+L_{\ell',\ell}$ rather than the average scale $ M_{\ell,\ell'}$. Since a supremum dominates a mean that $L_{\ell,\ell'}\ge M_{\ell,\ell'},$  so the cross term is at least $\sqrt{2\|C_{\ell,\ell'}\|/M_{\ell,\ell'}}$. It is of this order if and only if $L_{\ell,\ell'}+L_{\ell',\ell}\le CM_{\ell,\ell'}$, i.e.\ no clean point is far from the other batch relative to the clean signal scale.
\end{rem}

\subsection{Proof of Theorem \ref{thm_robustnesshmvl}}\label{sec_D_proof51}

Recall $\mathcal{K}_0,\mathcal{S},\mathcal{K},\mathcal{D},\mathcal{A}$ in \eqref{eq_largekernelmatrix}--\eqref{eq_nomralizedsetting} and their clean counterparts $\mathcal{K}_0^{\clean},\mathcal{K}^{\clean},\mathcal{D}^{\clean},\mathcal{A}^{\clean}$ defined before \eqref{eq_Atitle}, all with the same kernel $K$ and the same bandwidths. Recall from \eqref{eq_sl} that a row index $1\le s\le\sn$ corresponds to a sample of a unique batch $\ell$; we say that row $s$ is in batch $\ell$, and use the same convention for columns.

We first reduce the problem to four norms. Since $\mathcal{A}^{\clean}-\mathcal{A}=(\mathcal{D}^{\clean})^{-1}\mathcal{K}^{\clean}-\mathcal{D}^{-1}\mathcal{K}$ and $(\mathcal{D}^{\clean})^{-1}-\mathcal{D}^{-1}=(\mathcal{D}^{\clean})^{-1}(\mathcal{D}-\mathcal{D}^{\clean})\mathcal{D}^{-1}$, we have
\[
\mathcal{A}^{\clean}-\mathcal{A}=(\mathcal{D}^{\clean})^{-1}\Big(\big[\mathcal{K}^{\clean}-\mathcal{K}\big]+\big[\mathcal{D}-\mathcal{D}^{\clean}\big]\mathcal{A}\Big).
\]
Hence
\begin{equation}\label{eq_D_reduction}
\|\mathcal{A}^{\clean}-\mathcal{A}\|\le\|(\mathcal{D}^{\clean})^{-1}\|\Big(\|\mathcal{K}^{\clean}-\mathcal{K}\|+\|\mathcal{D}^{\clean}-\mathcal{D}\|\,\|\mathcal{A}\|\Big).
\end{equation}
We bound these norms in turn. All statements below hold on the intersection of the events of Lemma \ref{lem_D_entry} and \eqref{eq_D_degreelower} below, which holds with high probability.

We start with the kernel perturbation. Let $s$ be a row in batch $\ell$ and $t$ a column in batch $\ell'\neq\ell$, corresponding to the samples $i$ and $j$. By the mean value theorem and $\|K'\|_\infty<\infty$, and then by \eqref{eq_D_entry} and \eqref{eq_D_epsilon},
\begin{equation}\label{eq_D_entrykernel}
\big|\mathcal{K}_0^{\clean}(s,t)-\mathcal{K}_0(s,t)\big|\le\|K'\|_\infty\frac{\big|\|\yb_i^\ell-\yb_j^{\ell'}\|_2^2-\|\xb_i^\ell-\xb_j^{\ell'}\|_2^2\big|}{\epsilon_{\ell,\ell'}}\le\frac{C(\log n)^{1/2}}{\sfc}\,\psi_{\ell,\ell'}.
\end{equation}
The diagonal blocks of $\mathcal{K}_0$ and $\mathcal{K}_0^{\clean}$ vanish. Summing \eqref{eq_D_entrykernel} along row $s$ with the weights $\mathcal{S}(t,t)=n_{\ell'}^{-1}$ gives
\[
\sum_{t}\big|\mathcal{K}^{\clean}(s,t)-\mathcal{K}(s,t)\big|=\sum_{\ell'\neq\ell}\frac{1}{n_{\ell'}}\sum_{t\in\text{batch }\ell'}\big|\mathcal{K}_0^{\clean}(s,t)-\mathcal{K}_0(s,t)\big|\le\frac{C(\log n)^{1/2}}{\sfc}\sum_{\ell'\neq\ell}\psi_{\ell,\ell'}\le\frac{C(\log n)^{1/2}}{\sfc}\Psi.
\]
Summing instead along a column $t$ in batch $\ell'$, the weight $n_{\ell'}^{-1}$ is common to the column, and batch $\ell$ contributes $n_\ell$ rows. Using $\psi_{\ell,\ell'}=\psi_{\ell',\ell}$, we obtain
\[
\sum_{s}\big|\mathcal{K}^{\clean}(s,t)-\mathcal{K}(s,t)\big|\le\sum_{\ell\neq\ell'}\frac{n_\ell}{n_{\ell'}}\frac{C(\log n)^{1/2}}{\sfc}\psi_{\ell',\ell}\le\frac{\max_\ell n_\ell}{\min_\ell n_\ell}\frac{C(\log n)^{1/2}}{\sfc}\Psi.
\]
Writing $\|\cdot\|_\infty$ and $\|\cdot\|_1$ for the maximal absolute row and column sums, and using $\|\mathbf M\|\le(\|\mathbf M\|_1\|\mathbf M\|_\infty)^{1/2}$, we conclude that
\begin{equation}\label{eq_D_Kdiff}
\|\mathcal{K}^{\clean}-\mathcal{K}\|_\infty\le\frac{C(\log n)^{1/2}}{\sfc}\Psi,\qquad\|\mathcal{K}^{\clean}-\mathcal{K}\|\le C(\log n)^{1/2}\sqrt{\frac{\max_\ell n_\ell}{\min_\ell n_\ell}}\,\frac{\Psi}{\sfc}.
\end{equation}
Since $\mathcal{D}^{\clean}-\mathcal{D}$ is diagonal with entries $\sum_t(\mathcal{K}^{\clean}(s,t)-\mathcal{K}(s,t))$, we also have
\begin{equation}\label{eq_D_Ddiff}
\|\mathcal{D}^{\clean}-\mathcal{D}\|\le\|\mathcal{K}^{\clean}-\mathcal{K}\|_\infty\le\frac{C(\log n)^{1/2}}{\sfc}\Psi.
\end{equation}

Next, we control the clean degrees from below. We show that with high probability,
\begin{equation}\label{eq_D_degreelower}
\min_{1\le s\le\sn}\mathcal{D}^{\clean}(s,s)\ge\frac{\sK-1}{2}\kappa_n.
\end{equation}
Fix a row $s$ in batch $\ell$, corresponding to the clean sample $\xb_i^\ell$. By \eqref{eq_largekernelmatrix}--\eqref{eq_diagonalffinity1},
\[
\mathcal{D}^{\clean}(s,s)=\sum_{\ell'\neq\ell}\frac{1}{n_{\ell'}}\sum_{j=1}^{n_{\ell'}}K\Big(\frac{\|\xb_i^\ell-\xb_j^{\ell'}\|_2^2}{\epsilon_{\ell,\ell'}}\Big).
\]
Fix $\ell'\neq\ell$. By Assumptions \ref{assu_model} and \ref{assu_sampling}, the batches are independent and the clean samples are i.i.d.\ within each batch; moreover, the bandwidths are deterministic. Hence, conditionally on $\xb_i^\ell$, the summands $\Xi_j:=K(\|\xb_i^\ell-\xb_j^{\ell'}\|_2^2/\epsilon_{\ell,\ell'})$, $1\le j\le n_{\ell'}$, are i.i.d.\ and take values in $[0,\|K\|_\infty]$. Their conditional mean is
\[
g(\xb_i^\ell):=\mathbb{E}\big[\Xi_1\,\big|\,\xb_i^\ell\big]=\mathbb{E}\Big[K\Big(\frac{\|\mathbf x-\xb_1^{\ell'}\|_2^2}{\epsilon_{\ell,\ell'}}\Big)\Big]\Big|_{\mathbf x=\xb_i^\ell}.
\]
A convex function that is bounded on $[0,\infty)$ is nonincreasing: if $K'(t_0)>0$ for some $t_0$, then $K(t)\ge K(t_0)+K'(t_0)(t-t_0)\to\infty$. By Jensen's inequality for the convex function $K$, then part (1) of Lemma \ref{lem_D_distance} together with the monotonicity of $K$, and finally \eqref{eq_kappandefinition},
\[
g(\xb_i^\ell)\ge K\Big(\frac{\mathbb{E}\|\mathbf x-\xb_1^{\ell'}\|_2^2}{\epsilon_{\ell,\ell'}}\Big)\Big|_{\mathbf x=\xb_i^\ell}\ge K\Big(\frac{L_{\ell,\ell'}}{\epsilon_{\ell,\ell'}}\Big)\ge\kappa_n.
\]
Write $g:=g(\xb_i^\ell)$. We now apply Lemma \ref{lem_bernsteininequality}, conditionally on $\xb_i^\ell$, to $X_j:=-\Xi_j$. These satisfy $|X_j|\le\|K\|_\infty$ and $\mathbb{E}[X_j^2\,|\,\xb_i^\ell]\le\|K\|_\infty g$. With $t=g/2$, the lemma gives
\[
\mathbb{P}\Big(\frac{1}{n_{\ell'}}\sum_{j=1}^{n_{\ell'}}\Xi_j<\frac{g}{2}\,\Big|\,\xb_i^\ell\Big)\le\exp\Big(-\frac{n_{\ell'}\,g^2/4}{2(\|K\|_\infty g+\|K\|_\infty g/6)}\Big)=\exp\Big(-\frac{3n_{\ell'}\,g}{28\|K\|_\infty}\Big)\le\exp\Big(-\frac{3n\kappa_n}{28\|K\|_\infty}\Big).
\]
By the first condition in \eqref{eq_conditionone}, $n\kappa_n/\log n\to\infty$. Therefore, for every $D>0$, the right-hand side is at most $n^{-D}$ for large $n$. On the complement of this event, the inner average is at least $g(\xb_i^\ell)/2\ge\kappa_n/2$. A union bound over the $\sn$ rows and the $\sK-1$ batches $\ell'\neq\ell$ (a power of $n$ events, by \eqref{eq_dimensionone}) proves \eqref{eq_D_degreelower}.

We now bound $\|(\mathcal{D}^{\clean})^{-1}\|$ and $\|\mathcal{A}\|$. Since $\mathcal{D}^{\clean}$ is diagonal, \eqref{eq_D_degreelower} gives
\begin{equation}\label{eq_D_inverse}
\|(\mathcal{D}^{\clean})^{-1}\|\le\frac{2}{(\sK-1)\kappa_n}\le\frac{2}{\kappa_n}.
\end{equation}
By \eqref{eq_D_Ddiff} and the second condition in \eqref{eq_conditionone}, $\|\mathcal{D}^{\clean}-\mathcal{D}\|\le\kappa_n/4$ for large $n$. Together with \eqref{eq_D_degreelower} and $\sK\ge2$, this gives $\min_s\mathcal{D}(s,s)\ge(\frac{\sK-1}{2}-\frac14)\kappa_n\ge\kappa_n/4$. The matrix $\mathcal{A}$ is nonnegative and row-stochastic, so $\|\mathcal{A}\|_\infty=1$. For its column sums, $\mathcal{A}(s,t)=\mathcal{K}_0(s,t)\mathcal{S}(t,t)/\mathcal{D}(s,s)$, $\mathcal{K}_0(s,t)\le\|K\|_\infty$ and $\mathcal{S}(t,t)\le(\min_\ell n_\ell)^{-1}$, so
\[
\sum_s\mathcal{A}(s,t)\le\frac{\sn\,\|K\|_\infty}{\min_\ell n_\ell\cdot\min_s\mathcal{D}(s,s)}\le\frac{4\sK\|K\|_\infty}{\kappa_n}\frac{\max_\ell n_\ell}{\min_\ell n_\ell},
\]
where we used $\sn\le\sK\max_\ell n_\ell$. Hence
\begin{equation}\label{eq_D_Anorm}
\|\mathcal{A}\|\le\big(\|\mathcal{A}\|_1\|\mathcal{A}\|_\infty\big)^{1/2}\le C\kappa_n^{-1/2}\sqrt{\frac{\max_\ell n_\ell}{\min_\ell n_\ell}}.
\end{equation}

Finally, inserting \eqref{eq_D_Kdiff}, \eqref{eq_D_Ddiff}, \eqref{eq_D_inverse} and \eqref{eq_D_Anorm} into \eqref{eq_D_reduction}, and using $1\le\|K\|_\infty^{1/2}\kappa_n^{-1/2}$ (since $\kappa_n\le\|K\|_\infty$), we obtain with high probability
\[
\|\mathcal{A}^{\clean}-\mathcal{A}\|\le\frac{2}{\kappa_n}\cdot C(\log n)^{1/2}\frac{\Psi}{\sfc}\sqrt{\frac{\max_\ell n_\ell}{\min_\ell n_\ell}}\big(1+C\kappa_n^{-1/2}\big)\le C(\log n)^{1/2}\frac{\Psi}{\kappa_n^{3/2}\sfc}\sqrt{\frac{\max_\ell n_\ell}{\min_\ell n_\ell}}.
\]
Since $(\log n)^{1/2}\le n^{\upsilon}$ for every fixed $\upsilon>0$ and large $n$, this proves \eqref{eq_parttwo}.

\begin{rem}
The two conditions in \eqref{eq_conditionone} enter the proof at exactly two places. The first, $\log n/(n\kappa_n)=\oo(1)$, makes the Bernstein bound in the proof of \eqref{eq_D_degreelower} polynomially small, uniformly over all rows. The second, $\sqrt{\log n}\,\Psi/(\sfc\kappa_n)=\oo(1)$, makes the degree perturbation \eqref{eq_D_Ddiff} smaller than $\kappa_n/4$, so that the noisy degrees remain of order $\kappa_n$. A bound of the form $\OO_\prec(\Psi/\sfc)$ alone would not suffice for this step, since $\prec$ allows a factor $n^{\upsilon}$; this is why the explicit-tail bounds of Lemma \ref{lem_D_noise} are used.
\end{rem}

\begin{rem}
The same argument also controls the maximal absolute row sum. Since $\mathcal{D}^{\clean}$ and $\mathcal{D}^{\clean}-\mathcal{D}$ are diagonal and $\|\mathcal{A}\|_\infty=1$, the reduction \eqref{eq_D_reduction} holds with $\|\cdot\|$ replaced by $\|\cdot\|_\infty$. Then \eqref{eq_D_Kdiff}, \eqref{eq_D_Ddiff} and \eqref{eq_D_inverse} give, with high probability,
\[
\|\mathcal{A}^{\clean}-\mathcal{A}\|_\infty\le C(\log n)^{1/2}\frac{\Psi}{\sfc\,\kappa_n}.
\]
This bound uses only the first condition in \eqref{eq_conditionone}. The factors $\kappa_n^{-1/2}$ and $(\max_\ell n_\ell/\min_\ell n_\ell)^{1/2}$ in \eqref{eq_parttwo} enter only through the column sums of $\mathcal{A}$ in \eqref{eq_D_Anorm}, that is, through the choice of the Euclidean operator norm.
\end{rem}

\subsection{Proof of Theorem \ref{thm_bandwidth}}\label{sec_D_proof54}

Fix $1\le\ell_1\neq\ell_2\le\sK$ and $\omega:=\omega_{\ell_1,\ell_2}\in(0,1)$. Write $\mathsf m:=M_{\ell_1,\ell_2}$, $\mathsf q:=\mathsf q(\omega)$, $\rho:=\rho_{\ell_1,\ell_2}$, and let $W:=\|\xb_1^{\ell_1}-\xb_1^{\ell_2}\|_2^2$ be the squared distance between two independent clean samples, so that $\rho$ is the density of $W$ and $F(t):=\mathbb{P}(W\le t)$ is its distribution function. By \eqref{eq_D_m}, $\mathbb{E}W=\mathsf m$. The first hypothesis of the theorem means that there are constants $C_\rho,c_0>0$ with
\begin{equation}\label{eq_D_upperdensity}
\rho(x)\le\frac{C_\rho}{\mathsf m},\qquad x\in[0,c_0\mathsf m],
\end{equation}
and the second that there are constants $c_\rho,\delta>0$ with $\rho\ge c_\rho$ on $[\mathsf q-\delta,\mathsf q+\delta]$. In particular $\mathsf q\ge\delta$: since $W\ge0$, $\rho$ vanishes on $(-\infty,0)$, so $\mathsf q-\delta\ge0$. Since $F$ is continuous, $F(\mathsf q)=\omega$.

We first prove \eqref{eq_oneoneonebandwidth}. For the upper bound, let $C_\omega:=(1-\omega)^{-1}$. By Markov's inequality, $\mathbb{P}(W>C_\omega\mathsf m)\le\mathbb{E}W/(C_\omega\mathsf m)=1-\omega$, so $F(C_\omega\mathsf m)\ge\omega$. Since $\mathsf q$ is the smallest solution of $F(t)=\omega$ and $F$ is continuous and nondecreasing, $\mathsf q\le C_\omega\mathsf m$. For the lower bound, let $c_\omega:=\min\{c_0,\omega/(2C_\rho)\}$. By \eqref{eq_D_upperdensity}, $F(c_\omega\mathsf m)=\int_0^{c_\omega\mathsf m}\rho(x)\,\mathrm{d}x\le C_\rho c_\omega\le\omega/2<\omega=F(\mathsf q)$. Since $F$ is nondecreasing, $\mathsf q>c_\omega\mathsf m$. Hence $c_\omega\mathsf m\le\mathsf q\le C_\omega\mathsf m$.

To prove \eqref{eq_conclusiontwo}, we first compare the clean empirical quantile with $\mathsf q$. Let $N:=n_{\ell_1}n_{\ell_2}$, let $X_{(1)}\le\cdots\le X_{(N)}$ be the order statistics of the clean squared distances $\{\|\xb_i^{\ell_1}-\xb_j^{\ell_2}\|_2^2\}_{i,j}$, and let $\widehat F$ be their empirical distribution function. Denote by $\hclean:=\hclean_{\ell_1,\ell_2}$ the smallest $t$ with $\widehat F(t)\ge\omega$, which is the clean analogue of \eqref{VMVL_bandwidth}. Then $\hclean=X_{(k)}$ with $k:=\lceil\omega N\rceil$. By Lemma \ref{lem:two_sample_u_process}, applied to the two independent clean samples of batches $\ell_1$ and $\ell_2$ (stochastic domination with respect to $\min\{n_{\ell_1},n_{\ell_2}\}\ge n$ implies it with respect to $n$, since $n_{\ell_1},n_{\ell_2}$ are polynomial in $n$ by \eqref{eq_dimensionone}),
\[
S:=\sup_{t\ge0}|\widehat F(t)-F(t)|\prec n_{\ell_1}^{-1/2}+n_{\ell_2}^{-1/2}.
\]
Fix $\upsilon\in(0,1/2)$ and let $u:=2c_\rho^{-1}n^{\upsilon}(n_{\ell_1}^{-1/2}+n_{\ell_2}^{-1/2})$. Then $u\le\delta$ for large $n$, and with high probability $S\le n^{\upsilon}(n_{\ell_1}^{-1/2}+n_{\ell_2}^{-1/2})<c_\rho u$. Since $\rho\ge c_\rho$ on $[\mathsf q-\delta,\mathsf q+\delta]$, we have $F(\mathsf q-u)\le\omega-c_\rho u$ and $F(\mathsf q+u)\ge\omega+c_\rho u$. Hence, on the event $\{S<c_\rho u\}$,
\[
\widehat F(\mathsf q-u)\le F(\mathsf q-u)+S<\omega,\qquad\widehat F(\mathsf q+u)\ge F(\mathsf q+u)-S>\omega.
\]
Since $\widehat F$ is nondecreasing, the first inequality gives $\hclean>\mathsf q-u$, and the second gives $\hclean\le\mathsf q+u$. As $\upsilon\in(0,1/2)$ is arbitrary,
\begin{equation}\label{eq_D_hclean}
|\hclean-\mathsf q|\prec n_{\ell_1}^{-1/2}+n_{\ell_2}^{-1/2}.
\end{equation}

It remains to compare $h_{\ell_1,\ell_2}$ with $\hclean$. Let $Y_{(1)}\le\cdots\le Y_{(N)}$ be the order statistics of the noisy squared distances $\{\|\yb_i^{\ell_1}-\yb_j^{\ell_2}\|_2^2\}_{i,j}$ over the same $N$ pairs. By \eqref{VMVL_bandwidth}, $h_{\ell_1,\ell_2}=Y_{(k)}$ with the same $k$. Order statistics are $1$-Lipschitz in the maximum norm: if two families $\{a_m\}_{m=1}^N$ and $\{b_m\}_{m=1}^N$ satisfy $|a_m-b_m|\le\Delta$ for all $m$, then $|a_{(k)}-b_{(k)}|\le\Delta$ for all $k$. Indeed, at least $k$ of the $b_m$ are at most $a_{(k)}+\Delta$, so $b_{(k)}\le a_{(k)}+\Delta$, and the other inequality follows by symmetry. Applying this with Lemma \ref{lem_D_entry}, which holds simultaneously for all pairs, we obtain with high probability
\begin{equation}\label{eq_D_hnoisy}
|h_{\ell_1,\ell_2}-\hclean|\le C\Big(\operatorname{Tr}(C_{\ell_1,\ell_2})+(\log n)^{1/2}\sqrt{\|C_{\ell_1,\ell_2}\|(L_{\ell_1,\ell_2}+L_{\ell_2,\ell_1})}\Big).
\end{equation}

Finally, by \eqref{eq_D_hclean} and \eqref{eq_D_hnoisy},
\[
|h_{\ell_1,\ell_2}-\mathsf q|\le|h_{\ell_1,\ell_2}-\hclean|+|\hclean-\mathsf q|\prec\operatorname{Tr}(C_{\ell_1,\ell_2})+\sqrt{\|C_{\ell_1,\ell_2}\|(L_{\ell_1,\ell_2}+L_{\ell_2,\ell_1})}+n_{\ell_1}^{-1/2}+n_{\ell_2}^{-1/2}.
\]
By the proof of \eqref{eq_oneoneonebandwidth}, $\mathsf q\ge c_\omega\mathsf m$, and $\mathsf q$ is deterministic. Dividing by $\mathsf q$ and using $\operatorname{Tr}(C_{\ell_1,\ell_2})/\mathsf m=1/\SNR_{\ell_1,\ell_2}$ gives \eqref{eq_conclusiontwo}. This completes the proof.

\begin{rem}
The proof of Theorem \ref{thm_bandwidth} uses Assumptions \ref{assu_model}--\ref{assu_noiseassumption}, \eqref{eq_dimensionone} and the two density conditions, but no condition on the kernel or the bandwidths. The noise enters only through Lemma \ref{lem_D_entry}, the same entrywise bound that drives Theorem \ref{thm_robustnesshmvl}.
\end{rem}

\section{Automated tuning parameter selection}\label{appendix_cchosen}

In this appendix, we describe the practical choices of the embedding
dimension $m$, the percentile parameters $\omega_{\ell_1,\ell_2}$,
and the threshold $\delta$ used in our numerical experiments. We first discuss the choice of the embedding dimension $m$. Let $1=\lambda_1 \geq \lambda_2 \geq \cdots \geq \lambda_{\sn} $
be the eigenvalues of the selected transition matrix. Since the leading eigenvector is trivial, the embedding is constructed from the nontrivial eigenvectors. In the numerical experiments, when the purpose is visualization, we set $m=2$ so that the learned representation can be displayed in two dimensions. When the purpose is clustering, we choose $m$ according to the number of latent clusters whenever this number is known. For example, in a $K$-cluster spectral clustering problem, one may use the first $K$ nontrivial eigenvectors and then apply $k$-means to the resulting embedding. 

When $m$ is not specified by the downstream task, we choose it from the decay of the nontrivial eigenvalues. Given a threshold $e>0$, we define
\[
m
:=
\min_{2\leq i\leq \sn-1}
\left\{
\frac{\lambda_i}{\lambda_{i+1}} \geq e
\right\}-1.
\]
That is, we choose the embedding dimension so that the leading nontrivial eigenvalues, which correspond to the dominant signal directions, are separated from the remaining eigenvalues, which are treated as noise. This choice ensures that the selected eigenvectors capture the main information in the learned cross-batch Markov operator, while discarding unstable higher-order components. In our numerical experiments, for practical purposes, following \cite{ding2026generalized}, we set
\[
e
=
\frac{1}{2}
\left(
\max_{2\leq i\leq \sn-1}
\frac{\lambda_i}{\lambda_{i+1}}
-1
\right).
\]

We next discuss the choice of the percentile parameters $\omega_{\ell_1,\ell_2}$. For each pair of batches $\ell_1\neq \ell_2$, the base bandwidth $h_{\ell_1,\ell_2}$ is chosen as the empirical $\omega_{\ell_1,\ell_2}$-quantile of the cross-batch squared distances
\[
\left\{
\|\yb_i^{\ell_1}-\yb_j^{\ell_2}\|_2^2:
1\leq i\leq n_{\ell_1},\;
1\leq j\leq n_{\ell_2}
\right\}.
\]
The role of $\omega_{\ell_1,\ell_2}$ is to determine the locality of the cross-batch affinity. A smaller value uses a more local scale and emphasizes nearby cross-batch correspondences, while a larger value produces a smoother and more global kernel. For practical use, following \cite{9927456}, one may select $\omega_{\ell_1,\ell_2}$ from a small candidate set, such as
\[
\Omega=\{0.05,0.1,0.15,0.2,0.3, 0.5, 0.7, 0.9\}.
\]
For each candidate value, one constructs the corresponding cross-batch kernel and transition matrix, computes the leading nontrivial eigenvalues, and selects the value that gives a stable leading eigenspace over neighboring choices of $\omega_{\ell_1, \ell_2}$. This provides a data-driven way to avoid bandwidths that are either too local, leading to unstable affinities, or too global, leading to over-smoothed embeddings.

Finally, we discuss the choice of $\delta$ in Step 3 of Algorithm~\ref{al_bandwidthselection}.
In our numerical experiments,  we set $\delta$ to the empirical
20th percentile of the strictly positive pairwise distances
$d_{a,a'}$ defined in (\ref{eq_spectraldistance}), with $\delta=0$ if all distances
vanish. This choice allows the threshold to adapt to the observed
variation in the spectra across candidate bandwidths.

%
%

\bibliographystyle{plain}
\bibliography{ev}

\end{document}